\documentclass[pdflatex,iicol,sn-apa]{sn-jnl}

\usepackage{graphicx}

\usepackage{stfloats}
\usepackage{capt-of}
\usepackage{multirow}
\usepackage{amsmath,amssymb,amsfonts}
\usepackage{amsthm}
\usepackage{colortbl}
\usepackage{xcolor}
\usepackage{textcomp}
\usepackage{manyfoot}
\usepackage{booktabs}
\usepackage{adjustbox}
\usepackage{tabularx}
\usepackage{array}
\usepackage{xurl}
\usepackage{CJKutf8}
\newcolumntype{Y}{>{\raggedright\arraybackslash}X}
\newcommand{\sref}[1]{Section~\ref{#1}}
\newcommand{\fref}[1]{Fig.~\ref{#1}}
\newcommand{\tref}[1]{Table~\ref{#1}}
\hypersetup{bookmarksnumbered=true,bookmarksdepth=3}

\newcommand{\nacc}{\mathrm{Acc.}\,(\%)}

\providecommand{\best}[1]{\textbf{#1}}

\begin{document}

\title[When Can You Read Me?]{When Can You Read Me? Predicting Self-Reported Personality from Multimodal Cues Across Elicitation Tasks}

\author[1]{\fnm{Jia} \sur{Li}}\email{jiali@hfut.edu.cn}
\author[1]{\fnm{Xinyu} \sur{Li}}\email{lixinyu@mail.hfut.edu.cn}
\author[1]{\fnm{Junhao} \sur{Li}}
\author[1]{\fnm{Wei} \sur{Wang}}\email{2024218391@mail.hfut.edu.cn}
\author*[1]{\fnm{Zhenzhen} \sur{Hu}}\email{huzhen.ice@gmail.com}
\author[2]{\fnm{Yan} \sur{Zhang}}\email{zhangyan@ahu.edu.cn}
\author[3,4]{\fnm{Shiguang} \sur{Shan}}\email{sgshan@ict.ac.cn}
\author[5,6]{\fnm{Erik} \sur{Cambria}}\email{cambria@ntu.edu.sg}
\author*[1]{\fnm{Meng} \sur{Wang}}\email{eric.mengwang@gmail.com}

\affil*[1]{\orgdiv{School of Computer Science and Information Engineering},
  \orgname{Hefei University of Technology},
  \orgaddress{\city{Hefei}, \postcode{230601}, \country{China}}}

\affil[2]{\orgdiv{State Key Laboratory of Opto-Electronic Information Acquisition and Protection Technology, School of Electronic Information Engineering},
  \orgname{Anhui University},
  \orgaddress{\city{Hefei}, \country{China}}}

\affil[3]{\orgdiv{Key Laboratory of Intelligent Information Processing},
  \orgname{Institute of Computing Technology, Chinese Academy of Sciences},
  \orgaddress{\city{Beijing}, \postcode{100190}, \country{China}}}

\affil[4]{\orgname{University of Chinese Academy of Sciences},
  \orgaddress{\city{Beijing}, \postcode{100049}, \country{China}}}

\affil[5]{\orgdiv{College of Computing and Data Science},
  \orgname{Nanyang Technological University},
  \orgaddress{\country{Singapore}}}

\affil[6]{\orgname{MIT Media Lab},
  \orgaddress{\city{Cambridge}, \state{MA}, \country{USA}}}

\abstract{
How predictable is self-reported personality from observable behavior without explicitly asking people to evaluate their own traits? We introduce CampusTraits-2K, a multimodal dataset of 2,140 participants, predominantly undergraduates. Each participant completes three tasks—Trait-Contrasting Video Viewing (Module~1), Open-Ended Self-Reflection (Module~2), and Ambiguous Image Interpretation (Module~3)—using shared stimuli or prompts that enable within-cohort comparisons. The dataset links over 900 hours of webcam recordings, including 21,400 spoken responses, to Big Five Inventory-2 self-reports covering five domains and 15 facets. Our participant-disjoint benchmark uses over 700 hours of active recordings and compares unimodal and multimodal representations and fusion architectures. Across the two spoken tasks, transcripts are the strongest unimodal input, and adding audio to text and video gives the largest gain for Extraversion. Video-viewing reactions are weakly predictive. Across eight methods, Self-Reflection is more predictive on average, Image Interpretation better predicts Openness in seven methods, and combining both tasks improves mean correlation over either alone. Symmetric Multimodal Cross-Attention achieves a mean Pearson correlation of 0.298 across the five domains; retrospective trait-wise oracle selection on the test set yields 0.352. These results highlight elicitation design in computational personality assessment. We plan to release facial features and code at \url{https://github.com/MSA-LMC/CampusTraits-2K}.
}


\maketitle

\section{Introduction}\label{sec1}

Personality traits capture enduring individual differences in emotion, cognition, and social behavior, supporting human-centered applications such as video interview analysis~\citep{zhang2026personalityllm} and adaptive conversational agents~\citep{inoue2025personatab}. In traditional psychological assessment, researchers measure these traits through standardized self-report questionnaires such as the Big Five Inventory--2 (BFI-2), which covers five broad domains and 15 narrower facets~\citep{soto2017bfi2}. Because questionnaires ask respondents to rate themselves explicitly, they impose response burden and can trigger measurement awareness, social desirability bias, or strategic self-presentation~\citep{ashton2025self}. By contrast, automatic personality estimation infers trait scores from observable cues, including spoken language, vocal delivery, and facial behavior, allowing researchers to estimate traits without asking people to
rate themselves during the task~\citep{hickman2022automated,liao2024open}.

Within automatic personality estimation, existing multimodal studies divide along three annotation targets: apparent personality judged by crowd observers from brief clips~\citep{ponce2016chalearn}, expert-rated personality scored by trained clinicians or counselors~\citep{cui2026persomoni}, and self-reported personality anchored to participants' own questionnaires~\citep{palmero2021udiva,liao2024open}. Deep audiovisual models combine visual and acoustic cues for personality prediction~\citep{liao2024open,li2025mprnet}. More recent studies adopt large language models (LLMs) to extract semantic representations~\citep{li2025traits,li2026traitsdeeper} or score open-ended narratives through zero-shot prompting~\citep{wright2026assessing}. Despite these modeling advances, prior work largely focuses on
improving predictors over fixed recordings, leaving underexplored how behavioral elicitation strategies and multimodal modeling jointly shape personality predictability.

Evidence from trait activation theory shows that situational affordances govern which traits surface in behavior, and even interview prompt wording shifts prediction accuracy~\citep{tett2021trait,koutsoumpis2024beyond}. Yet differences in cohorts, recording protocols, task formats, personality inventories, and modeling approaches across studies make it difficult to disentangle the contributions of elicitation and modeling. Addressing this gap raises three core questions: \emph{when} specific elicitation conditions favor particular traits, \emph{what} visual, acoustic, and linguistic cues carry predictive information across different representations and fusion strategies, and \emph{how complementary} distinct tasks are across modeling approaches.

\begin{figure}[!t]
    \centering
    \includegraphics[width=\columnwidth]{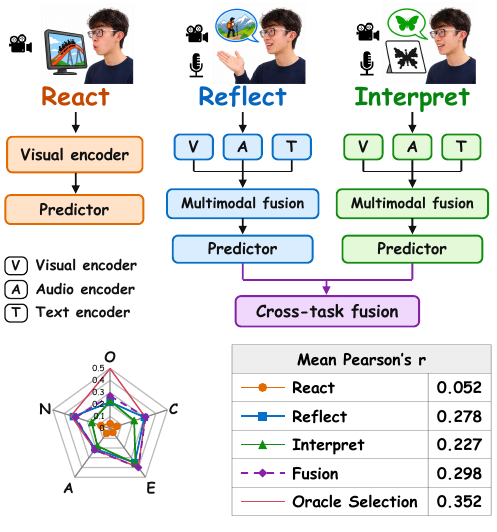}
    \vspace{-10pt}
    \caption{\textbf{Elicitation tasks and benchmark overview for CampusTraits-2K.}
    React denotes Video Viewing (M1), Reflect denotes Self-Reflection (M2),
    and Interpret denotes Image Interpretation (M3). M1 uses visual input (V).
    M2 and M3 use visual, acoustic (A), and text (T) inputs.
    Cross-task fusion combines M2 and M3 (M2+M3). The radar plot shows test Pearson's $r$
    by Big Five domain, and the table reports the mean across domains}
    \label{fig:campustraits_overview}
\end{figure}

\begin{figure*}[!t]
\centering
\includegraphics[width=0.97\textwidth]{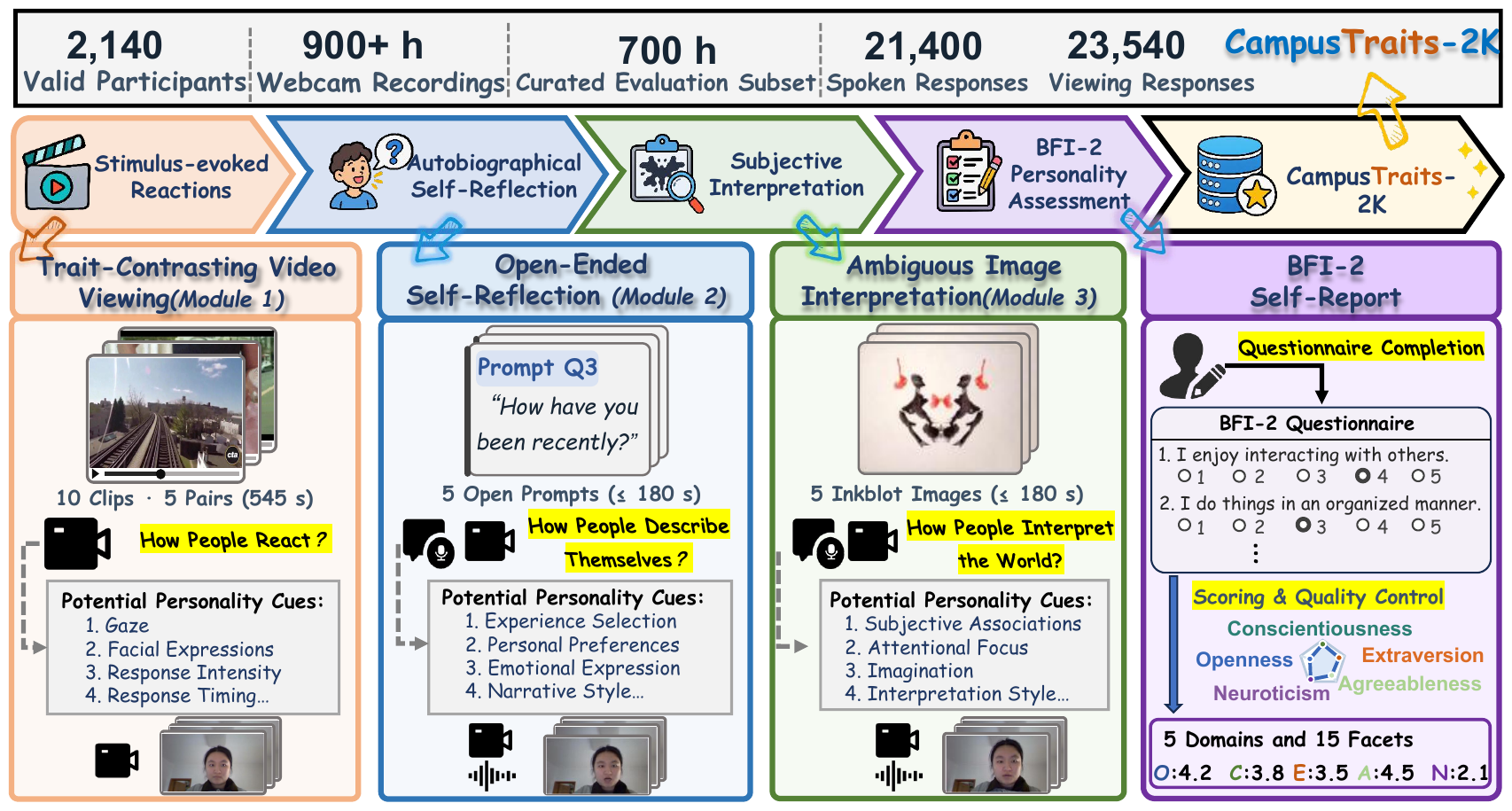}
\caption{Overview of \textit{CampusTraits-2K}. Each participant completes Trait-Contrasting Video Viewing, Open-Ended Self-Reflection, and Ambiguous Image Interpretation without explicit self-description. All three modules link to one self-reported BFI-2 profile for cross-task, cross-modality benchmarking under a participant-disjoint split}
\label{fig:campustraits_procedure}
\end{figure*}

To answer these questions under controlled conditions, we introduce a multi-task protocol in which every participant completes three standardized tasks without explicit personality self-description. Under standardized stimuli and instructions, each participant watches trait-contrasting videos (Video Viewing), answers open-ended questions (Self-Reflection), and describes what they see in ambiguous images (Image Interpretation). Figure~\ref{fig:campustraits_overview} summarizes the three
tasks, the modality inputs used for prediction, and the performance
of individual tasks and cross-task fusion. From 2,458 volunteers recruited over two years, strict quality control retains 2,140 participants to form \textit{CampusTraits-2K}. For every retained participant, recordings across all three tasks link to one BFI-2 self-report profile and demographic metadata. As summarized in Figure~\ref{fig:campustraits_procedure}, full sessions span over 900 hours with instructions and preparation, yielding 21,400 spoken responses and over 700 hours of active benchmark recordings.

Building on CampusTraits-2K, we establish a unified benchmark to examine how elicitation strategies and multimodal modeling jointly shape personality predictability. Under a shared participant-disjoint split, we systematically compare unimodal feature representations, multimodal fusion architectures,
pretrained foundation models, and cross-task combinations. We further examine the predictive value of profile metadata and extend the analysis to individual personality facets.

Our results reveal consistent patterns across modeling approaches. Models using multimodal spoken responses outperform those using facial video from passive viewing (\emph{when}). Linguistic and acoustic representations are generally more predictive than facial video, with audio contributing particularly to Extraversion prediction (\emph{what}). Although Self-Reflection yields higher overall correlations, Ambiguous Image Interpretation better predicts Openness in most fusion models. Combining both spoken tasks improves mean correlation across all four matched-feature fusion architectures (\emph{how complementary}).

Our main contributions are as follows.

\begin{itemize}
    \item \textbf{Controlled Elicitation Paradigms and Dataset.}
    We design three contrasting, non-explicit behavioral elicitation tasks under shared stimuli and pair them within one large cohort linked to hierarchical BFI-2 self-reports and profile metadata.
    We plan to release baseline code and regularly updated
    facial features publicly. Access to raw recordings will
    be restricted to research institutions that sign a privacy
    agreement and use the data solely for research.

    \item \textbf{Unified Benchmark for Elicitation and Multimodal Modeling.}
    We establish the CampusTraits-2K benchmark to systematically investigate how elicitation strategies and multimodal modeling jointly shape personality predictability. Under a fixed participant-disjoint split, we compare frozen unimodal encoders, matched-feature fusion architectures, pretrained foundation models, and cross-task combinations.

    \item \textbf{Empirical Findings on Personality Predictability.}
    We show how personality predictability varies across tasks, traits, and modalities.
    Text is the strongest unimodal predictor for Self-Reflection, while audio is strongest for Image Interpretation.
    Trait-wise oracle selection achieves a mean Pearson's $r$ of 0.3522 across the five domains, while profile metadata alone yields a Pearson's $r$ of 0.4973 for Openness.
\end{itemize}

\section{Related Work}
\label{sec:related_work}

\subsection{Automatic Personality Assessment}
\label{sec:rw_personality_assessment}

The BFI-2 measures five broad personality domains and 15 narrower facets~\citep{soto2017bfi2}. Self-reports, observer impressions, and professional ratings can differ across traits because raters have access to different information~\citep{vazire2010knows,ashton2025self}. In computational assessment, this distinction separates three prediction targets: apparent personality inferred from crowd impressions~\citep{ponce2016chalearn,junior2022first}, expert-rated personality scored by trained counselors~\citep{cui2026persomoni}, and self-reported personality derived from standardized questionnaires~\citep{liao2024open}.

CampusTraits-2K uses standardized audiovisual and verbal tasks to examine how observable behavior relates to self-reported BFI-2 domain and facet scores.

\subsection{Behavioral Elicitation and Personality Datasets}
\label{sec:rw_elicitation}

\begin{table*}[t]
\caption{Comparison of personality datasets and behavioral elicitation protocols.}
\label{tab:elicitation_datasets}
\centering
\footnotesize
\setlength{\tabcolsep}{3pt}
\renewcommand{\arraystretch}{1.15}
\renewcommand{\tabularxcolumn}[1]{m{#1}}

\begin{tabularx}{\textwidth}{@{}
    >{\raggedright\arraybackslash}m{0.185\textwidth}
    r@{\hspace{10pt}}
    >{\raggedright\arraybackslash}m{0.16\textwidth}
    >{\raggedright\arraybackslash}X
    >{\raggedright\arraybackslash}m{0.14\textwidth}
    >{\raggedright\arraybackslash}X
@{}}
\toprule
\textbf{Dataset or study} & \textbf{$N$} & \textbf{Recording scale} & \textbf{Elicitation} & \textbf{Signals} & \textbf{Personality target} \\
\midrule
First Impressions V2~\citep{ponce2016chalearn}
& \textemdash
& 10{,}000 clips, $\sim$42\,h
& Unconstrained YouTube vlogs
& Audio, video
& Big Five impressions (crowd) \\
\addlinespace[2pt]
\citet{gloor2021your}
& 85
& \textemdash
& Viewing 15 shared movie excerpts
& Facial expressions
& NEO-FFI domains (self) \\
\addlinespace[2pt]
UDIVA~\citep{palmero2021udiva}
& 147
& 188 sessions, 90.5\,h
& Five standardized dyadic activities
& Audio, video, physiology
& Age-specific measures (self, peer) \\
\addlinespace[2pt]
MuPTA~\citep{ryumina2023mupta}
& 30
& $\sim$7.5\,h
& Self-introduction, picture description, reading (paired)
& Audio, multiview video
& Big Five domains (self) \\
\addlinespace[2pt]
AVI-Personality~\citep{zhang2026avi}
& 646
& 3{,}876 videos
& Six structured interview questions
& Audio, video, text
& HEXACO domains (self, observer) \\
\addlinespace[2pt]
PersoMoni~\citep{cui2026persomoni}
& 168
& $>$20{,}000 segments
& Semistructured counselor interviews
& Facial video
& BFI-2 domains and facets (expert) \\
\addlinespace[2pt]
\citet{wright2026assessing}
& 60 / 108
& \textemdash
& Thought narratives or video diaries (unpaired)
& Text
& Big Five domains (self) \\
\addlinespace[2pt]
\citet{yang2026direct}
& 374
& 5 responses/person
& Five prompts on one shared scene
& Speech (text modeled)
& BFI-2 domains (self) \\
\addlinespace[2pt]
\textbf{CampusTraits-2K}
& \textbf{2{,}140}
& 23{,}540 clips, $>$700\,h ($>$900\,h total)
& \textbf{Paired} viewing, Self-Reflection, and Image Interpretation; shared stimuli
& Aligned text, audio, video
& BFI-2 domains and facets (self) \\
\bottomrule
\end{tabularx}

\smallskip
\begin{minipage}{\textwidth}
\footnotesize
\textit{Note.} First Impressions V2 duration is estimated. CampusTraits-2K counts cover 11 active recordings per participant (one 545~s viewing video plus five Self-Reflection and five Image Interpretation responses; $>$700~h active out of $>$900~h total).
\end{minipage}
\end{table*}

Personality corpora differ in how behavior is elicited, which modalities are captured, and how traits are annotated (Table~\ref{tab:elicitation_datasets}). Along the stimulus-response spectrum, passive viewing studies record facial reactions to shared movie clips~\citep{gloor2021your}, whereas unconstrained vlog benchmarks capture brief camera-facing speech for impression ratings~\citep{ponce2016chalearn}. To elicit richer verbal cues, open-ended narration studies collect spontaneous thought streams or daily video diaries across separate samples~\citep{wright2026assessing}, while picture- and scene-based protocols anchor speech to fixed visual prompts~\citep{ryumina2023mupta,yang2026direct}.

A complementary line embeds elicitation in social interaction or structured questioning. Dyadic corpora such as UDIVA record collaborative and competitive tasks between interlocutors~\citep{palmero2021udiva}, whereas asynchronous and virtual interview protocols elicit verbal and nonverbal behavior across trait-relevant questions~\citep{koutsoumpis2024beyond,tang2025pose,zhang2026avi} or counselor interviews~\citep{cui2026persomoni}. Although several datasets include multiple prompts or activities, varying questions within a single interview format differs from contrasting distinct behavioral elicitation paradigms, and multi-task speech corpora such as MuPTA remain limited in sample size.

Overall, existing datasets rarely pair distinct elicitation paradigms within one large cohort under shared stimuli, aligned audiovisual-text channels, and fine-grained self-report targets, preventing controlled comparisons of paradigm effectiveness and complementarity. CampusTraits-2K addresses this gap by pairing passive viewing, Self-Reflection, and Ambiguous Image Interpretation within one cohort under shared stimuli and a unified BFI-2 protocol (Sec.~\ref{sec:dataset}).

\subsection{Multimodal Personality Prediction}
\label{sec:rw_multimodal_prediction}

Automatic personality models draw on complementary visual, acoustic, and linguistic cues. Early visual and acoustic studies extract handcrafted facial dynamics, gaze, and prosodic statistics from vlogs and spoken interactions~\citep{biel2011you,mohammadi2012automatic}. Subsequent visual approaches model person-specific facial reactions with deep temporal and graph networks~\citep{junior2022first,song2023personality}, while speech models adopt self-supervised acoustic encoders for conversational trait inference~\citep{inoue2025personatab}. In parallel, linguistic methods range from psycholinguistic lexicons~\citep{mairesse2007using} to LLMs that assess personality from asynchronous video interview transcripts~\citep{zhang2026personalityllm,zhang2026mixture}.

To combine cues across channels, early deep audiovisual networks fuse frame and speech embeddings for apparent personality~\citep{zhang2016deep,guccluturk2016deep}, and open benchmarks compare deep audiovisual architectures across apparent and self-reported targets~\citep{liao2024open}. Later studies introduce dyadic Transformers~\citep{palmero2021udiva}, cross-modal attention for unaligned multimodal sequences~\citep{tsai2019multimodal,li2025mprnet}, and psychology-guided LLM fusion frameworks that integrate semantic representations with audiovisual behavior~\citep{li2025traits,li2026traitsdeeper}. However, because these approaches are evaluated on disparate datasets, task protocols, and feature pipelines, architectural gains remain confounded with differences in behavioral elicitation. Our benchmark removes this confound by comparing unimodal probes, matched-feature fusion architectures, and foundation-model baselines across elicitation tasks under one fixed split.

\section{CampusTraits-2K: Behavioral Elicitation and Dataset Construction}
\label{sec:dataset}

To enable controlled cross-paradigm comparisons within one cohort, CampusTraits-2K translates three complementary behavioral elicitation paradigms into a standardized multi-task protocol with uniform stimuli, synchronized multimodal capture, and verified BFI-2 self-reports.

\subsection{Design Rationale and Elicitation Paradigms}
\label{sec:dataset-design}

Our protocol combines three behavioral elicitation paradigms that vary stimulus structure and response mode along two controlled dimensions: \emph{Stimulus-evoked Reactions} captures silent nonverbal responses to external audiovisual events; \emph{Autobiographical Self-Reflection} elicits personal accounts of memories, experiences, and feelings; and \emph{Subjective Interpretation} elicits verbal descriptions of ambiguous visual patterns. Trait activation theory proposes that situational cues influence which traits people express~\citep{tett2000situation,tett2021trait}. Drawing on this contextual view of personality expression~\citep{li2025situated}, we sample each participant across tasks to test whether the tasks provide complementary information about self-reported traits.

Starting from passive observation, \emph{Stimulus-evoked Reactions} uses shared film clips to align all viewers to identical affective timelines for comparing nonverbal behavior~\citep{gross1995emotion,miranda2017amigos,saganowski2022emognition}. Facial-computing and neuroimaging studies show that shared movies, in particular trait-relevant scenes, evoke systematic inter-individual variation associated with self-reported traits~\citep{gloor2021your,popp2026traitmovies}.

By contrast, \emph{Autobiographical Self-Reflection} shifts from silent reception to active verbal expression. Personal narratives encode Big Five traits through themes, affective tone, and word choice~\citep{mcadams2004traits,hirsh2009selfnarratives}, and meta-analytic evidence confirms trait--language correlations moderated by prompt structure~\citep{koutsoumpis2022kernel}. Recent studies also infer self-reported traits from daily video diaries~\citep{wright2026assessing} and asynchronous interviews~\citep{koutsoumpis2024beyond,zhang2026avi}. Open-ended prompts fix the topic while letting speakers choose what to share and how to frame it~\citep{chou2026lifenarratives}.

Moving away from personal self-disclosure, \emph{Subjective Interpretation} anchors open-ended speech to an external visual stimulus. Ambiguous inkblots and fractal patterns admit multiple plausible percepts, and individual differences in organizing visual ambiguity relate to creative cognition and perceptual flexibility~\citep{taylor2017seeing,bellemarepepin2022pareidolia,bellemarepepin2025divergent}. Picture- and scene-based prompts also elicit spontaneous speech for personality prediction~\citep{ryumina2023mupta,yang2026direct}; holding the image constant isolates speaker variation in perceptual focus, associations, and verbal delivery.

We implement these three paradigms as \emph{Trait-Contrasting Video Viewing}, \emph{Open-Ended Self-Reflection}, and \emph{Ambiguous Image Interpretation}, denoted as Module~1, Module~2, and Module~3 throughout the dataset and benchmark (Secs.~\ref{sec:benchmark} and~\ref{sec:main_results}). Through two controlled contrasts, this three-module design operationalizes our three research questions. First, contrasting silent viewing in Module~1 with active speech in Module~2 and Module~3, and contrasting personal disclosure in Module~2 with external visual interpretation in Module~3 under matched five-prompt timing, tests \emph{when} self-reported traits become predictable. Second, isolating stimulus-aligned facial video in Module~1 alongside unified video, audio, and transcript pipelines in Module~2 and Module~3 tests \emph{what} behavioral cues carry signal in each task. Third, linking all modules to one BFI-2 profile tests \emph{how complementary} Module~2+3 and incremental Module~1 cues are~\citep{li2025situated,koutsoumpis2024beyond}.

\subsection{Participants and Data Collection Procedure}
\label{sec:data-clollection}

The protocol incorporates psychologists' input on selecting the trait-contrasting video clips, formulating the open-ended reflection prompts, and standardizing task instructions~\citep{palmero2021udiva,zhang2026avi}. The recruitment cohort comprises 2,458 consenting volunteers from four collection waves spanning more than two years. In line with remote audiovisual protocols from webcam corpora and asynchronous interviews~\citep{hickman2022automated,reece2023candor,zhang2024avi_taffc,zhang2026avi}, the recordings capture participants in a quiet indoor setting using a front-facing camera and microphone.

During each session, participants complete the tasks in a fixed sequence: Module~1, Module~2, Module~3, and then the BFI-2 questionnaire together with a demographic and interest profile. Standardized on-screen instructions precede each module. Administering the BFI-2 after recording prevents personality items from priming task responses~\citep{reece2023candor,tang2025pose}.

To align behavioral streams with task events, system timestamps index clip onset and offset in Module~1 alongside preparation and speaking windows per prompt in Module~2 and Module~3. This logging synchronizes facial video with stimulus timelines in Module~1 and aligns video, audio, and transcripts in Module~2 and Module~3. Following recent Chinese multimodal personality corpora~\citep{tang2025pose}, we extract 16~kHz mono audio per spoken response with FFmpeg and generate transcripts via FunASR~\citep{gao2023funasr}, followed by manual spot-checking to correct recognition errors. Anonymous participant and prompt identifiers link all recordings, transcripts, and questionnaire records.

\subsection{Elicitation Tasks}
\label{subsec:elicitation-tasks}

\subsubsection{Module~1: Trait-Contrasting Video Viewing}
\label{subsec:video-viewing}

Building on the trait-activation rationale~\citep{tett2021trait,popp2026traitmovies}, five pairs of film clips target the five Big Five domains. Within each pair, high (H) and low (L) labels denote contrasting situational content chosen during protocol design rather than assumed viewer trait polarity.

During recording, participants watch all ten clips (40--61~s each) as one continuous 545~s sequence, matching multi-excerpt viewing durations in affective computing~\citep{gloor2021your,saganowski2022emognition}. Timestamped video supports full-sequence (545~s) and clip-aligned modeling. Supplementary Section~\ref{sec:elicitation} lists clip boundaries and durations.

\subsubsection{Module~2: Open-Ended Self-Reflection}
\label{subsec:self-reflection}

Following Video Viewing, five shared prompts ask about a positive memory, a difficult memory, recent experiences and feelings, impressions of the current activity, and desired life changes. Combining positive and negative episodic memories with current-state and goal reflections draws on evidence that Big Five traits relate differently to positive and negative autobiographical affect~\citep{hoehne2026autobiographical} and that structured prompts elicit complementary narrative cues~\citep{mcadams2004traits,chou2026lifenarratives}. Within each topic, speakers choose which experiences to disclose.

To standardize response pacing, each prompt allows 30~s of preparation and up to 180~s of spoken response with optional early termination, aligning with asynchronous interview conventions~\citep{hickman2022automated,zhang2024avi_taffc,zhang2026avi}. Supplementary Section~\ref{sec:elicitation} provides English translations of the prompts.

\subsubsection{Module~3: Ambiguous Image Interpretation}
\label{subsec:image-interpretation}

In the final behavioral task, participants view five ambiguous inkblot images sequentially and describe aloud what they perceive, selecting which forms, scenes, or associations to report from identical stimuli~\citep{taylor2017seeing,bellemarepepin2022pareidolia,bellemarepepin2025divergent}. Rather than administering a clinical projective test, we use the inkblots as ambiguous prompts to elicit comparable speech across participants.

Under the same audiovisual pipeline as Module~2~\citep{ryumina2023mupta,yang2026direct}, each image allows 60~s of silent inspection followed by up to 180~s of spoken description with optional early termination. Supplementary Section~\ref{sec:elicitation} displays the five inkblots.

\subsection{Personality Measures and Quality Control}
\label{sec:data-annotation}

Self-reported personality is measured with the validated Chinese 60-item BFI-2~\citep{soto2017bfi2,zhang2022bfi2china} on a 1--5 Likert scale. After inverting reverse-keyed items per the official scoring key, we compute unweighted means over 12 items per domain and four per facet. We report Openness (O), Conscientiousness (C), Extraversion (E), Agreeableness (A), and Neuroticism (N), where O and N correspond to BFI-2 Open-Mindedness and Negative Emotionality. Domain scores serve as primary benchmark targets (Sec.~\ref{sec:benchmark}), while the 15 facets support fine-grained analysis of narrow variance missed at the domain level~\citep{stewart2022finer,cui2026persomoni}.

To ensure reliable behavioral and questionnaire records, we apply two-stage quality control following survey and remote audiovisual screening practices~\citep{ward2023careless,zhang2026avi}. At the session level, we screen the 2,458 volunteers to retain at most one valid session per person, removing duplicates, corrupted or black-screen videos, and incomplete questionnaires. Eligible sessions also require at least five of the ten prompts across Module~2 and Module~3 to have intelligible audio and a verified matching transcript, yielding 2,140 unique participants with complete BFI-2 domain and facet scores.

Within these 2,140 sessions, modality availability is tracked per prompt or recording (Table~\ref{tab:dataset-statistics}). In Module~2 and Module~3, text and audio share one prompt-level validity mask so both modalities average over identical spoken responses (Sec.~\ref{sec:feature-qr}), while visual availability depends on usable facial frames per response. In Module~1, full-sequence frame encoders cover all 2,140 participants, whereas face-window and facial-landmark pipelines exclude clips lacking sufficient face detections, retaining 2,133 and 2,138 participants, respectively (Secs.~\ref{sec:feature-w} and~\ref{sec:task_feature_selection}).

\subsection{Dataset Statistics}
\label{sec:dataset-statistics}

Measured from the start of Module~1 to the end of the final Module~3 response, full recorded sessions span over 900~h across the 2,140 participants, including on-screen rule instructions and per-prompt preparation intervals. Each session divides into 23 timestamped segments: ten Module~1 clips, five Module~2 and five Module~3 responses (21,400 spoken responses), and three instruction segments.

We exclude instructions and preparation intervals when computing active recording time. Across the three modules, we recorded 718.02~h of activity and retained 23,155 of 23,540 segments (Table~\ref{tab:dataset-statistics}). For benchmarking (Table~\ref{tab:elicitation_datasets} and Sec.~\ref{sec:benchmark}), these active recordings are organized into 11 recordings per participant (one continuous 545~s Module~1 video plus five Module~2 and five Module~3 responses, totaling 23,540 benchmark recordings).

\begin{table}[t]
\centering
\caption{Data collection statistics by elicitation module across the
2,140 retained participants (10 clips in Module~1; 5 prompts each
in Module~2 and Module~3). Clips and Usable denote recorded and quality-verified
segments; M.~S and Total report median per-subject and total active
durations excluding instructions and preparation.}
\label{tab:dataset-statistics}
\footnotesize
\setlength{\tabcolsep}{2.5pt}
\renewcommand{\arraystretch}{0.95}
\begin{tabular*}{\columnwidth}{
@{\extracolsep{\fill}\hspace{0.06\columnwidth}}
lcccc
@{\hspace{0.06\columnwidth}}}
\toprule
\textbf{Module} & \textbf{Clips} & \textbf{Usable}
& \textbf{M.~S (min)} & \textbf{Total (h)} \\
\midrule
Module~1 & 2,140  & 2,140  & 9.18 & 328.82 \\
Module~2 & 10,700 & 10,382 & 2.87 & 109.90 \\
Module~3 & 10,700 & 10,633 & 7.68 & 279.30 \\
\bottomrule
\end{tabular*}
\vspace{-12pt}
\end{table}

Across the 2,140 retained participants, the cohort comprises 2,001 students (93.5\%), 1,929 bachelor's-level participants (90.1\%), and 1,458 male (68.1\%) versus 682 female (31.9\%) participants. Among the 1,973 participants with valid age records, 1,813 (91.9\%) are aged 18--23 (72.1\% aged 18--20) and 91 (4.6\%) are aged 30--72. Participants report multiple leisure interests, led by gaming (59.1\%), music (51.4\%), and anime (44.3\%). We use demographic characteristics and leisure interests as inputs to the metadata-only baselines (Sec.~\ref{metadata}).

\begin{figure*}[!t]
\centering
\includegraphics[width=0.97\textwidth]{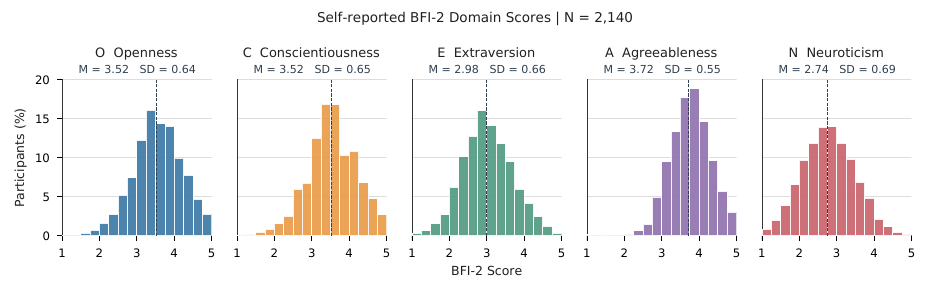}
\caption{Self-reported BFI-2 domain score distributions across all 2,140 retained participants in CampusTraits-2K. Dashed lines mark sample means ($M$), and SD denotes the sample standard deviation.}
\label{fig:personality-distributions}
\end{figure*}

Turning to personality targets, Figure~\ref{fig:personality-distributions} presents the self-reported BFI-2 domain distributions across all 2,140 participants. All five domains display unimodal, near-symmetric distributions across the 1--5 scale, with means ranging from 2.74 (Neuroticism) to 3.72 (Agreeableness) and standard deviations between 0.55 and 0.69. Supplementary Section~\ref{sec:statistics} lists demographic and interest breakdowns, facet histograms, trait correlations, and lexical summaries.

\section{Prediction Benchmark and Baseline Models}\label{sec:benchmark}

\subsection{Problem Formulation and Evaluation Protocol}\label{sec:benchmark-protocol}

\medskip
\noindent\textbf{Task definition.}~We formulate personality prediction as participant-level regression of self-reported trait scores. Let $\mathcal{K}=\{1,2,3\}$ denote the three elicitation modules: Module~1, Module~2, and Module~3, respectively. For participant $i$ and a task subset $\mathcal{S}\subseteq\mathcal{K}$, the input $\mathcal{X}_i^{\mathcal{S}}$ contains the active recordings of participant $i$ in the tasks of $\mathcal{S}$. Module~1 provides facial video only, whereas Module~2 and Module~3 each provide video, audio, and a transcript for every response. A model $f$ maps the input to a five-dimensional prediction,
\begin{equation}
    \hat{\mathbf{y}}_i = f\!\left(\mathcal{X}_i^{\mathcal{S}}\right)\in\mathbb{R}^5,
    \label{eq:task_definition}
\end{equation}
where the target $\mathbf{y}_i=(y_i^{O},y_i^{C},y_i^{E},y_i^{A},y_i^{N})\in[1,5]^5$ contains the participant's BFI-2 scores for Openness, Conscientiousness, Extraversion, Agreeableness, and Neuroticism (Sec.~\ref{sec:data-annotation}).

\medskip
\noindent\textbf{Data split.}~We partition the 2,140 participants into training ($n=1{,}560$, 72.9\%), validation ($n=190$, 8.9\%), and test ($n=390$, 18.2\%) sets. All tasks and responses from each participant remain in one set, with comparable trait-score distributions across sets. The CampusTraits-2K benchmark specifies this fixed participant-disjoint split for all experiments.

\medskip
\noindent\textbf{Evaluation metrics.}~Our primary metric is Pearson's correlation coefficient ($r$), reported per domain and averaged across the five domains. We also report Lin's concordance correlation coefficient (CCC)~\citep{lawrence1989concordance}, mean absolute error (MAE), mean squared error (MSE), and range-normalized accuracy ($\nacc$), with errors computed on the original 1--5 scale. Higher values of Pearson's $r$, CCC, and $\nacc$ indicate better performance, whereas lower values of MAE and MSE are preferred.

For all three research questions, we use Pearson's $r$ to compare the strength of the linear association between predicted and self-reported scores across tasks, modalities, and their combinations. CCC additionally assesses agreement in means and variances~\citep{lawrence1989concordance}. This matters because Pearson's $r$ can remain high even when a model systematically overestimates scores or understates differences between participants. We therefore use CCC on the validation set for model selection.

For $n$ test participants with targets $y_i$ and predictions $\hat{y}_i$,
\begin{equation}
\mathrm{CCC} = \frac{2\sigma_{y\hat{y}}}{\sigma_y^2+\sigma_{\hat{y}}^2+(\mu_y-\mu_{\hat{y}})^2},
\label{eq:ccc}
\end{equation}
where $\mu$, $\sigma$, and $\sigma_{y\hat{y}}$ denote mean, standard deviation, and covariance.

We adapt the range-normalized accuracy used in prior work~\citep{zhang2016deep,ryumina2023mupta} to our 1--5 scale as $\nacc=100(1-\mathrm{MAE}/4)$. When trait scores cluster near their mean, predictions near that mean incur small errors relative to the full four-point span. Acc can therefore remain high even when predictions track individual differences poorly, yielding low Pearson's $r$ and CCC.

\begin{figure*}[t]
\centering
\includegraphics[width=0.99\textwidth]{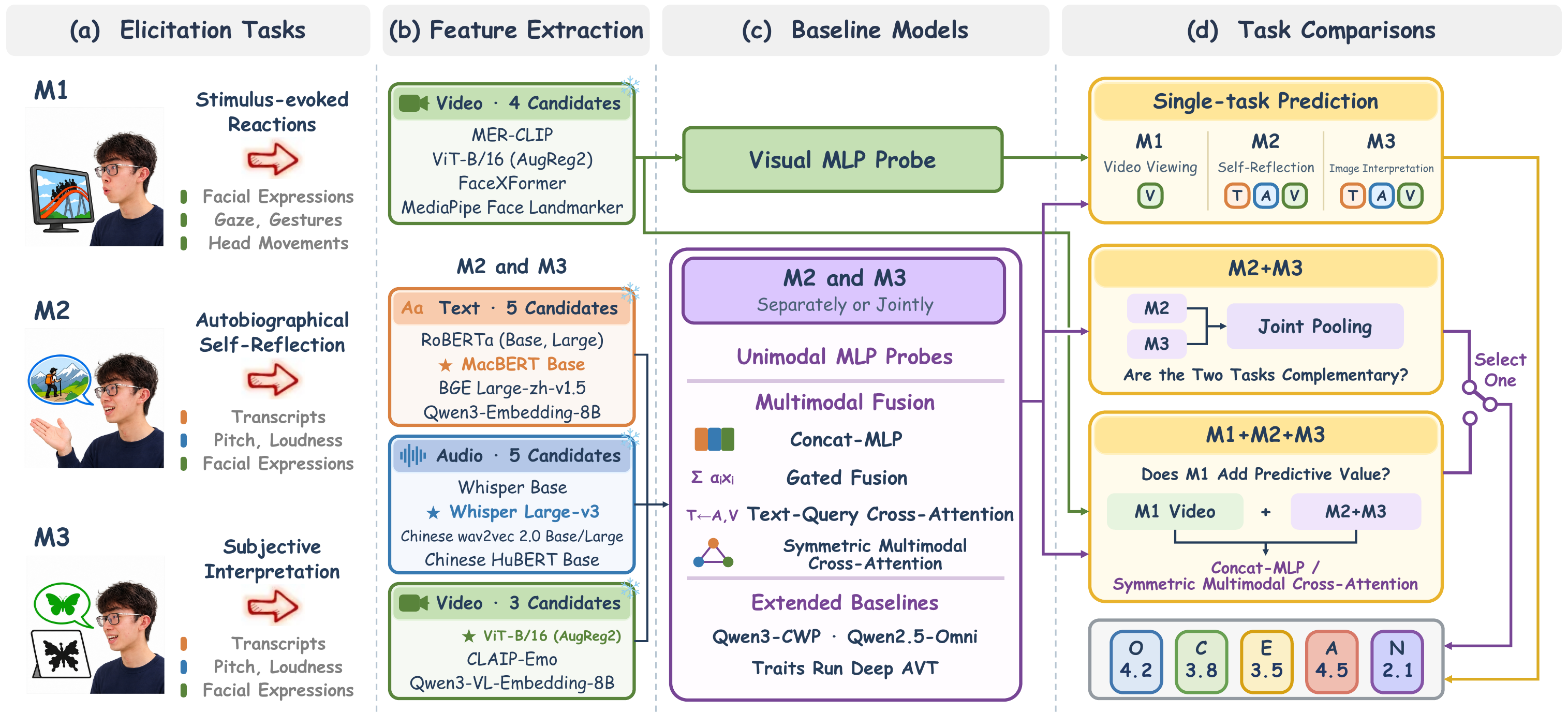}
\caption{Multimodal personality prediction framework of the CampusTraits-2K Benchmark.
\textbf{(a)} Elicitation tasks, see Sec.~\ref{subsec:elicitation-tasks}.
\textbf{(b)} Feature extraction (Sec.~\ref{sec:feature-extraction}) uses frozen pretrained encoders, with $\star$ marking the fixed encoders for matched multimodal comparisons.
\textbf{(c)} Baseline models (Sec.~\ref{subsec:baseline_models}) include unimodal MLP probes, four matched-feature fusion architectures, and extended baselines.
\textbf{(d)} Task comparisons (Secs.~\ref{sec:benchmark-protocol} and~\ref{sec:cross_task}) cover single-task prediction for Video Viewing (M1), Self-Reflection (M2), and Image Interpretation (M3), joint pooling of M2 and M3 (M2+M3), and the added value of M1 video}
\label{fig:prediction_framework}
\end{figure*}

\medskip
\noindent\textbf{Comparison design.}~Figure~\ref{fig:prediction_framework} summarizes the benchmark design.
\begin{enumerate}
    \item \emph{Representation comparison} (What). Within each task and modality, we compare pretrained encoders using the same unimodal regression architecture (Secs.~\ref{sec:feature-extraction} and~\ref{sec:unimodal}). We rank candidate representations by mean validation Pearson's $r$ across the five domains (Supplementary Section~\ref{sec:supp_feature_implementation}).
    \item \emph{Fusion comparison} (What). We compare fusion architectures on identical frozen features for M2, M3, and M2+M3, alongside baselines that vary representations or response aggregation (Secs.~\ref{sec:fusion}--\ref{sec:foundation}). We also compare modality subsets (Sec.~\ref{sec:trait-specific analysis}).
    \item \emph{Task comparison} (When). We compare each task using its available modalities. M2 and M3 share the same modalities and candidate encoders, whereas M1 provides only video (Secs.~\ref{sec:task_feature_selection}--\ref{sec:trait-specific analysis}).
    \item \emph{Cross-task complementarity} (How complementary). Within each architecture, we compare task combinations with their constituent tasks or subsets (Sec.~\ref{sec:cross_task}).
\end{enumerate}

\subsection{Task-Specific Feature Extraction}\label{sec:feature-extraction}

Given this evaluation protocol, we extract fixed-dimensional representations using frozen pretrained encoders tailored to each task's modality structure. Table~\ref{tab:feature_extractors} summarizes all candidate encoders, feature dimensions, and temporal or token pooling settings; full model versions and configuration parameters are provided in Supplementary Section~\ref{sec:supp_feature_implementation}.

\subsubsection{Feature Extraction for Video Viewing}\label{sec:feature-w}

For Video Viewing, we average frame-, clip-, or segment-level visual features across the full recording to obtain one vector per participant.

\subsubsection{Feature Extraction for Self-Reflection and Image Interpretation}\label{sec:feature-qr}

Module~2 and Module~3 share the same recording structure, so we apply one extraction pipeline to both. The unit of analysis is a single response: the response period of one prompt or inkblot, from which we take the FunASR transcript (Sec.~\ref{sec:data-clollection}), the audio track, and the video segment.

\medskip
\noindent\textbf{Visual, acoustic, and linguistic features.}~For video, ViT-B/16 (AugReg2)~\citep{dosovitskiy2020image} encodes sampled frames individually, whereas the visual branch of CLAIP-Emo~\citep{chen2026claip} and Qwen3-VL-Embedding-8B~\citep{li2026qwen3} encode short temporal windows; the frame or window embeddings are averaged over the response. For audio, Whisper~\citep{radford2023robust}, Chinese wav2vec~2.0~\citep{baevski2020wav2vec}, and Chinese HuBERT~\citep{hsu2021hubert} encode the full utterance without truncation, and their hidden states are averaged over valid frames. For text, BERT-style encoders such as Chinese RoBERTa-wwm-ext~\citep{cui2021wwm}, MacBERT~\citep{cui2020revisiting}, and BGE~\citep{bge_embedding} are mean-pooled over tokens, and Qwen3-Embedding-8B~\citep{zhang2025qwen3} uses the embedding of its last token.

\medskip
\noindent\textbf{Response aggregation.}~Let $\mathbf{x}^{(m)}_{i,k}$ be the feature of modality $m$ for the $k$-th response of participant $i$, and let $\mathcal{V}^{(m)}_i$ be the set of valid responses. When $\mathcal{V}^{(m)}_i$ is nonempty, the participant-level representation within a task is the mean over valid responses,
\begin{equation}
    \mathbf{z}^{(m)}_i = \frac{1}{|\mathcal{V}^{(m)}_i|}\sum_{k\in\mathcal{V}^{(m)}_i}\mathbf{x}^{(m)}_{i,k}.
    \label{eq:subject_pooling}
\end{equation}
Text and audio share a validity mask. For pooled Module~2+3 inputs, $\mathcal{V}^{(m)}_i$ includes all valid responses from both tasks for modality $m$. Each response receives equal weight, even when the numbers of valid responses differ between tasks. If a module has no valid responses for a modality, we represent it by a masked zero vector and exclude it from the pooled mean.

\begin{table*}[t]
\centering
\caption{Candidate frozen encoders by task and modality. $\star$ marks the shared encoders for task comparison and fusion. M2 and M3 features are pooled within each response. See Supplementary Section~\ref{sec:supp_feature_implementation} for extraction settings.}
\label{tab:feature_extractors}
\footnotesize
\setlength{\tabcolsep}{4pt}
\renewcommand{\arraystretch}{1.04}
\begin{tabularx}{\textwidth}{@{}ll>{\raggedright\arraybackslash}p{.34\textwidth}r>{\raggedright\arraybackslash}X@{}}
\toprule
\textbf{Module} & \textbf{Modality} & \textbf{Encoder} & \textbf{Dim.} & \textbf{Extraction and pooling} \\
\midrule
\multirow[t]{4}{*}{M1} & \multirow[t]{4}{*}{Video}
 & MER-CLIP~\citep{liu2025merclip} & 512 & Mean over valid clips \\
 & & ViT-B/16 (AugReg2)~\citep{dosovitskiy2020image} & 768 & Mean over sampled frames \\
 & & FaceXFormer~\citep{narayan2024facexformer} & 40 & Mean facial-attribute probabilities \\
 & & MediaPipe Face Landmarker~\citep{lugaresi2019mediapipe} & 18 & Landmark statistics averaged over segments \\
\midrule
\multirow[t]{13}{*}{M2, M3} & \multirow[t]{5}{*}{Text}
 & Chinese RoBERTa-wwm-ext Base~\citep{cui2021wwm} & 768 & Sum last 4 layers, token mean (average overlaps) \\
 & & Chinese RoBERTa-wwm-ext Large~\citep{cui2021wwm} & 1,024 & Sum last 4 layers, token mean (average overlaps) \\
 & & MacBERT Base$^\star$~\citep{cui2020revisiting} & 768 & Sum last 4 layers, token mean (average overlaps) \\
 & & BGE Large-zh-v1.5~\citep{bge_embedding} & 1,024 & Sum last 4 layers, token mean (first in overlaps) \\
 & & Qwen3-Embedding-8B~\citep{zhang2025qwen3} & 4,096 & Last valid token with $L_2$ normalization \\
\cmidrule(l){2-5}
 & \multirow[t]{5}{*}{Audio}
 & Whisper Base~\citep{radford2023robust} & 512 & Final encoder layer, mean over non-padding frames \\
 & & Whisper Large-v3$^\star$~\citep{radford2023robust} & 1,280 & Final encoder layer, mean over non-padding frames \\
 & & Chinese wav2vec~2.0 Base~\citep{baevski2020wav2vec} & 768 & Sum last 4 layers, mean over encoded frames \\
 & & Chinese wav2vec~2.0 Large~\citep{baevski2020wav2vec} & 1,024 & Sum last 4 layers, mean over encoded frames \\
 & & Chinese HuBERT Base~\citep{hsu2021hubert} & 768 & Sum last 4 layers, mean over encoded frames \\
\cmidrule(l){2-5}
 & \multirow[t]{3}{*}{Video}
 & ViT-B/16 (AugReg2)$^\star$~\citep{dosovitskiy2020image} & 768 & Mean over sampled frames \\
 & & CLAIP-Emo (visual branch)~\citep{chen2026claip} & 768 & Duration-weighted window mean \\
 & & Qwen3-VL-Embedding-8B~\citep{li2026qwen3} & 4,096 & Window mean with $L_2$ normalization \\
\bottomrule
\end{tabularx}
\end{table*}

\subsection{Baseline Models and Fusion Strategies}\label{subsec:baseline_models}

\medskip
\noindent\textbf{Feature standardization and common encoders.}~The four matched-feature architectures use the same frozen MacBERT Base, Whisper Large-v3, and ViT-B/16 features for M2, M3, and M2+M3.

For the participant-level probes and matched-feature models, we standardize each modality dimension-wise using training-set statistics,
\begin{equation}
    \widetilde{\mathbf{z}}^{(m)}_i =
    \frac{\mathbf{z}^{(m)}_i-\boldsymbol{\mu}^{(m)}_{\mathrm{tr}}}
         {\mathbf{s}^{(m)}_{\mathrm{tr}}},
    \label{eq:feature_standardization}
\end{equation}
where $\boldsymbol{\mu}^{(m)}_{\mathrm{tr}}$ is the vector of training-set means. We obtain $\mathbf{s}^{(m)}_{\mathrm{tr}}$ by replacing each training-set standard deviation below $10^{-8}$ with $1$.

\subsubsection{Unimodal Prediction}\label{sec:unimodal}

To standardize the regression architecture across candidate representations, all tasks and modalities share a single-hidden-layer MLP probe:
\begin{equation}
    \begin{aligned}
    \mathbf{h}_i &= \mathrm{Dropout}\!\left(\mathrm{ReLU}(\mathbf{W}_1\widetilde{\mathbf{z}}_i+\mathbf{b}_1)\right),\\
    \hat{\mathbf{y}}_i &= 1+4\,\sigma(\mathbf{W}_2\mathbf{h}_i+\mathbf{b}_2),
    \end{aligned}
    \label{eq:mlp_probe}
\end{equation}
where the logistic function $\sigma(\cdot)$ bounds outputs to the 1--5 BFI-2 range.

\subsubsection{Multimodal Fusion}\label{sec:fusion}

Concat-MLP concatenates modality features directly, while Gated Fusion forms a participant-specific weighted sum of modality tokens. Text-Query Cross-Attention lets the text token query audio and video through a Transformer decoder~\citep{NIPS2017_atten}. Symmetric Multimodal Cross-Attention lets each modality query the other two through a shared decoder and concatenates the outputs. Each architecture fits a separate regressor per trait.

\subsubsection{Alternative Representations and Response-Level Models}\label{sec:foundation}

Beyond the matched-feature comparisons above, we include four extended baselines across three model families that use high-dimensional foundation representations or response-level aggregation:

\medskip
\noindent\textbf{Qwen3-CWP Cross-Attention.}~
Text and video use 4,096-D Qwen3-Embedding-8B and Qwen3-VL-Embedding-8B features paired with Whisper Large-v3 audio. To control parameter count, chunk-wise projection (CWP) splits each vector into eight chunks, maps each chunk via a two-layer projector into a concatenated 128-D token, and fuses modalities with cross-attention.

\medskip
\noindent\textbf{Qwen2.5-Omni.}~
Frozen Qwen2.5-Omni-3B~\citep{xu2025qwen25omni} processes audio, video, and text jointly in non-overlapping $\leq$10~s windows, averaged within and across valid responses. We evaluate two readouts: a 32-D hidden-layer MLP (dropout 0.5) and an all-mean Ridge regressor tuned on the validation split.

\medskip
\noindent\textbf{Traits Run Deep AVT.}~
Adapting the approach of \citet{li2025traits}, this baseline preserves individual spoken responses as separate inputs. Within each response, chunk-wise projectors map modalities to 128-D for text-centered cross-modal enhancement, followed by prompt embeddings and mask-aware attention pooling across responses.

\subsubsection{Cross-Task Fusion}\label{sec:cross_task}

To assess task complementarity, we vary the inputs while keeping the architecture and participant split fixed within each comparison.

\medskip
\noindent\textbf{Combining spoken tasks.}~We report results for Module~2, Module~3, and Module~2+3 for the eight methods in Secs.~\ref{sec:fusion} and~\ref{sec:foundation}. For Module~2+3, the matched-feature models pool valid responses across both tasks within each modality (Eq.~\eqref{eq:subject_pooling}). The extended baselines use their respective aggregation procedures.

\medskip
\noindent\textbf{Incorporating reactions from Video Viewing.}~For Concat-MLP and Symmetric Multimodal Cross-Attention, we add two configurations: Module~1 alone and Module~1+2+3. We use ViT-B/16 across all three tasks to keep the visual encoder fixed in this comparison. To assess what viewing reactions add to Module~2+3, we keep the Module~1 visual vector separate from the response video. Concat-MLP appends it to the three pooled feature vectors. Symmetric cross-attention treats it as a fourth token, so each token queries the other three. For Module~1 alone, the sole visual token serves as both query and memory.

\medskip
\noindent\textbf{Trait-specific task and modality ablations.}~We train Concat-MLP on all seven nonempty subsets of the three tasks. With Module~2+3 fixed, we also evaluate all seven nonempty subsets of text, audio, and response video. For each trait, we subtract test Pearson's $r$ without a given input from $r$ with that input, holding the other inputs fixed. We compute each difference within a seed before averaging across seeds.

Table~\ref{tab:baselines} summarizes the baseline models and their input configurations.

\begin{table*}[t]
\centering
\caption{Baseline models and input configurations in the CampusTraits-2K benchmark. T, A, and V denote text, audio, and video. M1, M2, and M3 abbreviate Module~1, Module~2, and Module~3, respectively.}
\label{tab:baselines}
\footnotesize
\setlength{\tabcolsep}{3.5pt}
\begin{adjustbox}{max width=\textwidth}
\begin{tabular}{@{}p{0.15\textwidth}p{0.25\textwidth}p{0.20\textwidth}p{0.34\textwidth}@{}}
\toprule
\textbf{Comparison} & \textbf{Model or configuration} & \textbf{Input} & \textbf{Core mechanism} \\
\midrule
Representation & Unimodal MLP & T, A, or V per module & Frozen encoder + shared bounded MLP probe \\
\midrule
Fusion
 & Concat-MLP & AVT (M2, M3, M2+M3) & Direct feature concatenation + trait-wise MLPs \\
 & Gated Fusion & AVT (M2, M3, M2+M3) & Shared softmax modality scorer + weighted sum \\
 & Text-Query Cross-Attention & AVT (M2, M3, M2+M3) & Text queries audio/video; retain text-query output \\
 & Symmetric Multimodal Cross-Attention & AVT (M2, M3, M2+M3) & All modalities query the other two; concatenate outputs \\
\midrule
Extended baselines
 & Qwen3-CWP Cross-Attention & AVT (M2, M3, M2+M3) & 4,096-D embeddings + chunk-wise projectors + cross-attention \\
 & Qwen2.5-Omni MLP & AVT (M2, M3, M2+M3) & Frozen omni-modal hidden states + MLP readout \\
 & Qwen2.5-Omni All-Mean Ridge & AVT (M2, M3, M2+M3) & Frozen omni-modal hidden states + Ridge readout \\
 & Traits Run Deep AVT & AVT per response & Text-centered connectors + prompt-aware pooling \\
\midrule
Cross-task
 & M2+3 & AVT (M2, M3) & Aggregate responses across both spoken tasks \\
 & M1+2+3 & V (M1) + AVT (M2, M3) & Concatenation or four-token cross-attention \\
\midrule
Ablation & Task subsets & Seven subsets of M1, M2, M3 & Concat-MLP with all available modalities per task \\
 & Modality subsets & Seven AVT subsets (M2+M3) & Concat-MLP with the selected modalities \\
\bottomrule
\end{tabular}
\end{adjustbox}
\end{table*}

\subsubsection{Hierarchical Facet Prediction}

For facet-level prediction, we extend Symmetric Multimodal Cross-Attention with auxiliary supervision. We train a separate model for each Big Five domain. Each model uses pooled text, audio, and video representations from M2+M3 to jointly predict the domain score and its three BFI-2 facet scores. We minimize a weighted sum of the domain and facet losses and select checkpoints by validation CCC for the parent domain. Supplementary Section~\ref{sec:supp_additional_results} details the loss and the schedule for increasing the facet weight.

\subsection{Implementation Details}\label{sec:implementation}

We combine MSE, which penalizes participant-level prediction errors, with a CCC term that rewards correlation and agreement in means and variances.

For each trait $t$, we define $Z_t(u)=(u-\mu_{t,\mathrm{tr}})/\sigma_{t,\mathrm{tr}}$ using the mean and standard deviation of the training labels for that trait. The standardized target is $y_t^{(z)}=Z_t(y_t)$. For the unimodal MLP in Eq.~\eqref{eq:mlp_probe} and Concat-MLP, we apply the same transformation to the bounded predictions, $\hat y_t^{(z)}=Z_t(\hat y_t)$. The three token-based models predict $\hat y_t^{(z)}$ directly. The resulting mini-batch loss is
\begin{equation}
\begin{aligned}
    \mathcal{L} &= 0.5\,\mathrm{MSE}\!\left(\hat{\mathbf{y}}^{(z)},\mathbf{y}^{(z)}\right) \\
    &\quad + 0.5\left(1-\mathrm{CCC}\!\left(\hat{\mathbf{y}}^{(z)},\mathbf{y}^{(z)}\right)\right).
\end{aligned}
\label{eq:loss}
\end{equation}
For the joint unimodal probe, we compute CCC across participants for each trait and average the five coefficients. Each fusion regressor computes the loss for its own trait.

We select checkpoints by validation CCC, averaged across the five domains for the joint unimodal probe and evaluated per domain for the four matched-feature fusion models. Supplementary Section~\ref{sec:supp_feature_implementation} gives the AdamW~\citep{loshchilov2019decoupled} training settings and baseline-specific selection rules.

\section{Main Results and Analysis}
\label{sec:main_results}

We report results under the fixed participant-disjoint split defined in Section~\ref{sec:benchmark-protocol}, with 390 participants assigned to the test set. Any reductions in effective sample size due to feature availability are specified for the corresponding experiments.
Our primary metric is mean Pearson's \(r\) across the Big Five domains. We first compare unimodal representations within each elicitation task and then evaluate multimodal fusion strategies. We subsequently compare personality prediction performance across individual tasks and task combinations and examine how the contribution of each modality varies across the Big Five traits.

\subsection{Unimodal Representation Comparison}
\label{sec:task_feature_selection}

We compare frozen unimodal representations using a common MLP head architecture to assess whether modality and encoder rankings vary across elicitation modules. Module~2 and Module~3 share the same participant split and candidate encoder pool. In Module~1, participant counts vary across visual representations due to feature availability. Table~\ref{tab:unimodal_repr} reports held-out test results for all candidate encoders.

\begin{table*}[t]
\centering
\small
\caption{Held-out test performance of unimodal feature representations
for self-reported personality prediction across Video Viewing (M1),
Self-Reflection (M2), and Image Interpretation (M3).
Boldface marks the best value for each metric within each
module--modality block.}
\label{tab:unimodal_repr}
\setlength{\tabcolsep}{3pt}
\begin{adjustbox}{max width=\textwidth}
\begin{tabular}{@{}llcccccccccc@{}}
\toprule
& & \multicolumn{6}{c}{Pearson's $r$} & \multicolumn{4}{c}{Macro averages} \\
\cmidrule(lr){3-8}\cmidrule(lr){9-12}
Module & Modality / Feature extractor
  & O & C & E & A & N & Mean $r$
  & CCC & MSE & MAE & Acc. (\%) \\
\midrule
M1 & Visual / ViT-B/16 (AugReg2)
  & \best{0.102} & 0.0166 & 0.0531 & -0.0434 & \best{0.0704}
  & 0.0396 & 0.0327 & 0.463 & 0.539 & 86.5 \\
  & Visual / MER-CLIP
  & 0.0813 & 0.0463 & \best{0.0700} & -0.0343 & 0.0591
  & \best{0.0445} & \best{0.0365} & 0.451 & 0.531 & 86.7 \\
  & Visual / FaceXFormer
  & -0.0320 & \best{0.0665} & 0.0389 & \best{0.0140} & 0.0693
  & 0.0314 & 0.00820 & \best{0.416} & \best{0.513} & \best{87.2} \\
  & Visual / MediaPipe Face Landmarker
  & -0.0161 & 0.0483 & 0.0225 & -0.00310 & 0.0120
  & 0.0127 & 0.00520 & 0.429 & 0.519 & 87.0 \\
\midrule
M2 & Linguistic / Chinese RoBERTa-wwm-ext Base
  & 0.142 & 0.146 & 0.212 & 0.0748 & 0.245
  & 0.164 & 0.148 & 0.421 & 0.515 & 87.1 \\
& Linguistic / Chinese RoBERTa-wwm-ext Large
  & 0.141 & 0.159 & 0.203 & 0.0987 & 0.206
  & 0.161 & 0.147 & 0.431 & 0.522 & 87.0 \\
& Linguistic / MacBERT Base
  & \best{0.162} & \best{0.208} & \best{0.224} & \best{0.125} & \best{0.252}
  & \best{0.194} & \best{0.166} & \best{0.389} & \best{0.493} & \best{87.7} \\
& Linguistic / BGE Large-zh-v1.5
  & 0.152 & 0.132 & 0.206 & 0.0836 & 0.163
  & 0.147 & 0.131 & 0.431 & 0.519 & 87.0 \\
& Linguistic / Qwen3-Embedding-8B
  & 0.134 & 0.195 & 0.154 & 0.0897 & 0.226
  & 0.160 & 0.149 & 0.435 & 0.527 & 86.8 \\
\addlinespace
& Acoustic / Whisper Base
  & 0.105 & 0.0659 & 0.161 & -0.0247 & 0.115
  & 0.0843 & 0.0729 & 0.443 & 0.526 & 86.9 \\
& Acoustic / Whisper Large-v3
  & \best{0.134} & 0.128 & \best{0.270} & -0.00130 & \best{0.169}
  & \best{0.140} & \best{0.125} & 0.440 & \best{0.523} & \best{86.9} \\
& Acoustic / Chinese wav2vec~2.0 Base
  & 0.0948 & 0.111 & 0.161 & 0.0375 & 0.0700
  & 0.0948 & 0.0830 & \best{0.439} & 0.525 & 86.9 \\
& Acoustic / Chinese wav2vec~2.0 Large
  & 0.0708 & 0.0672 & 0.140 & 0.0177 & 0.0466
  & 0.0684 & 0.0641 & 0.496 & 0.562 & 86.0 \\
& Acoustic / Chinese HuBERT Base
  & 0.113 & \best{0.144} & 0.229 & \best{0.0814} & 0.0988
  & 0.133 & 0.123 & 0.446 & 0.532 & 86.7 \\
\addlinespace
& Visual / ViT-B/16 (AugReg2)
  & \best{0.114} & 0.0999 & 0.0523 & -0.00370 & 0.101
  & 0.0726 & 0.0559 & \best{0.408} & \best{0.507} & \best{87.3} \\
& Visual / CLAIP-Emo (visual branch)
  & 0.0512 & \best{0.103} & 0.0125 & -0.0109 & 0.101
  & 0.0513 & 0.0397 & 0.439 & 0.527 & 86.8 \\
& Visual / Qwen3-VL-Embedding-8B
  & 0.00480 & 0.0675 & \best{0.0867} & \best{0.0721} & \best{0.146}
  & \best{0.0755} & \best{0.0711} & 0.517 & 0.566 & 85.9 \\
\midrule
M3 & Linguistic / Chinese RoBERTa-wwm-ext Base
  & 0.206 & 0.137 & 0.198 & 0.0226 & 0.0900
  & 0.131 & 0.121 & 0.457 & 0.537 & 86.6 \\
& Linguistic / Chinese RoBERTa-wwm-ext Large
  & 0.243 & 0.158 & \best{0.199} & 0.0236 & 0.0757
  & 0.140 & 0.131 & 0.458 & 0.536 & 86.6 \\
& Linguistic / MacBERT Base
  & \best{0.246} & \best{0.161} & 0.165 & 0.0570 & \best{0.0949}
  & \best{0.145} & \best{0.135} & \best{0.449} & \best{0.535} & \best{86.6} \\
& Linguistic / BGE Large-zh-v1.5
  & 0.211 & 0.114 & 0.157 & \best{0.0656} & 0.0728
  & 0.124 & 0.112 & 0.457 & 0.537 & 86.6 \\
& Linguistic / Qwen3-Embedding-8B
  & 0.232 & 0.0545 & 0.113 & -0.0146 & 0.0201
  & 0.0810 & 0.0746 & 0.475 & 0.550 & 86.3 \\
\addlinespace
& Acoustic / Whisper Base
  & 0.184 & 0.167 & \best{0.291} & 0.0321 & \best{0.127}
  & 0.160 & 0.134 & \best{0.388} & \best{0.493} & \best{87.7} \\
& Acoustic / Whisper Large-v3
  & \best{0.258} & \best{0.193} & 0.277 & \best{0.0780} & 0.0906
  & \best{0.179} & \best{0.168} & 0.438 & 0.524 & 86.9 \\
& Acoustic / Chinese wav2vec~2.0 Base
  & 0.171 & 0.130 & 0.235 & -0.00480 & 0.0550
  & 0.117 & 0.102 & 0.427 & 0.518 & 87.0 \\
& Acoustic / Chinese wav2vec~2.0 Large
  & 0.145 & 0.104 & 0.222 & -0.000400 & 0.0205
  & 0.0981 & 0.0922 & 0.477 & 0.547 & 86.3 \\
& Acoustic / Chinese HuBERT Base
  & 0.222 & 0.161 & 0.260 & 0.0581 & 0.0333
  & 0.147 & 0.130 & 0.418 & 0.513 & 87.2 \\
\addlinespace
& Visual / ViT-B/16 (AugReg2)
  & \best{0.152} & \best{0.0783} & 0.0443 & -0.0230 & \best{0.107}
  & \best{0.0716} & 0.0548 & \best{0.406} & \best{0.507} & \best{87.3} \\
& Visual / CLAIP-Emo (visual branch)
  & 0.0566 & 0.0422 & 0.0751 & -0.0452 & 0.0552
  & 0.0368 & 0.0327 & 0.475 & 0.547 & 86.3 \\
& Visual / Qwen3-VL-Embedding-8B
  & 0.0438 & 0.0669 & \best{0.102} & \best{-0.00590} & 0.0982
  & 0.0610 & \best{0.0566} & 0.506 & 0.562 & 86.0 \\
\bottomrule
\end{tabular}
\end{adjustbox}
\begin{minipage}{0.98\textwidth}\footnotesize
\smallskip
\textit{Note.} Columns O/C/E/A/N report per-trait Pearson's $r$ (primary evaluation metric); the remaining columns report OCEAN macro averages. For Module~1, the train/validation/test participant counts are 1,560/190/390 for ViT-B/16 and FaceXFormer, 1,554/189/390 for MER-CLIP, and 1,559/190/389 for facial landmarks. The lower counts for MER-CLIP and facial landmarks reflect exclusions due to data quality issues.
\end{minipage}
\end{table*}

In passive viewing (Module~1), all four visual representations yield a mean test $r$ below $0.05$. MER-CLIP achieves the highest mean $r$ ($0.0445$) and macro CCC ($0.0365$).

The strongest unimodal representation differs between the two
response modules. In Module~2, MacBERT Base achieves a mean $r$ of
$0.1941$, ahead of the best acoustic ($0.1397$) and visual ($0.0755$)
results. In Module~3, Whisper Large-v3 achieves the highest mean $r$
($0.1793$), and Whisper Base also exceeds the strongest linguistic
representation, MacBERT Base ($0.1601$ versus $0.1446$). The best
visual result is lower than the best linguistic and acoustic
results in both modules.

MacBERT Base leads the linguistic candidates in mean $r$ and CCC
in both response modules, and Whisper Large-v3 leads the acoustic
candidates on both metrics. In Module~3, Whisper Base nevertheless
yields lower MSE and MAE than Whisper Large-v3. Among the visual
representations, Qwen3-VL-Embedding-8B has a small mean-$r$ advantage
over ViT-B/16 in Module~2 ($0.0755$ versus $0.0726$). ViT-B/16 leads
in mean $r$ in Module~3 ($0.0716$) and achieves the lowest visual
MSE and MAE in both modules.

The response modules also differ in which traits they predict most effectively. With MacBERT Base, Neuroticism is better predicted in Module~2 ($0.2523$ versus $0.0949$), whereas Openness is better predicted in Module~3 ($0.2460$ versus $0.1623$). Whisper Large-v3 shows the same pattern for both traits. Acoustic representations
achieve the highest Extraversion correlations in both response modules, while Agreeableness has the lowest peak correlation across the five traits in each of the three modules.

For the matched-feature comparisons, we fix the encoders to MacBERT Base,
Whisper Large-v3, and ViT-B/16 (AugReg2), as described in
Section~\ref{subsec:baseline_models}. ViT-B/16 also encodes the
Video Viewing recordings. With these representations held fixed, we
first compare fusion architectures (Sec.~\ref{sec:modality_ablation})
and then examine what each elicitation task adds to prediction
(Sec.~\ref{sec:task_ablation}).

\subsection{Comparison of Multimodal Fusion Strategies}
\label{sec:modality_ablation}

\begin{table*}[t]
\centering
\caption{Multimodal personality prediction across Module~2,
Module~3, and Module~2+3, abbreviated as M2, M3, and M2+M3, respectively. The upper block uses the same
frozen features within each module setting. The lower block uses
alternative multimodal representations. O/C/E/A/N report per-trait
Pearson's $r$, and the remaining columns report macro averages.
Boldface marks the best module setting within each method before rounding.}
\label{tab:main_qr}
\footnotesize
\setlength{\tabcolsep}{3.5pt}
\begin{adjustbox}{max width=0.95\textwidth}
\begin{tabular}{@{}cc*{10}{c}@{}}
\toprule[0.8pt]
Method & Setting & O & C & E & A & N
& Mean $r$ & CCC & MSE & MAE & $\nacc$ \\
\midrule[0.5pt]
\multirow{3}{*}{Concat-MLP}
& M2    & 0.190 & \best{0.182} & 0.293 & \best{0.148} & \best{0.302}
        & 0.223 & 0.198 & 0.402 & 0.503 & 87.4 \\
& M3    & 0.244 & 0.142 & 0.293 & -0.009 & 0.108
        & 0.155 & 0.135 & 0.420 & 0.517 & 87.1 \\
& M2+M3 & \best{0.258} & 0.173 & \best{0.355} & 0.116 & 0.279
        & \best{0.236} & \best{0.212} & \best{0.393}
        & \best{0.498} & \best{87.5} \\
\arrayrulecolor{black!30}
\midrule[0.2pt]
\arrayrulecolor{black}
\multirow{3}{*}{Gated Fusion}
& M2    & 0.227 & 0.265 & 0.298 & \best{0.135} & 0.266
        & 0.238 & 0.208 & 0.373 & 0.484 & 87.9 \\
& M3    & 0.239 & 0.194 & 0.293 & 0.0792 & 0.162
        & 0.193 & 0.154 & 0.371 & \best{0.480} & \best{88.0} \\
& M2+M3 & \best{0.259} & \best{0.278} & \best{0.349} & 0.105 & \best{0.267}
        & \best{0.252} & \best{0.222} & \best{0.364} & 0.481 & 88.0 \\
\arrayrulecolor{black!30}
\midrule[0.2pt]
\arrayrulecolor{black}
\multirow{3}{*}{\shortstack[c]{Text-Query\\Cross-Attention}}
& M2    & 0.184 & 0.245 & 0.314 & 0.174 & \best{0.306}
        & 0.245 & 0.239 & 0.446 & 0.530 & 86.7 \\
& M3    & 0.276 & 0.198 & 0.359 & 0.115 & 0.134
        & 0.216 & 0.205 & 0.434 & 0.527 & 86.8 \\
& M2+M3 & \best{0.300} & \best{0.303} & \best{0.369} & \best{0.192} & 0.292
        & \best{0.291} & \best{0.285} & \best{0.426} & \best{0.521} & \best{87.0} \\
\arrayrulecolor{black!30}
\midrule[0.2pt]
\arrayrulecolor{black}
\multirow{3}{*}{\shortstack[c]{Symmetric Multimodal\\Cross-Attention}}
& M2    & 0.216 & 0.296 & 0.350 & 0.207 & \best{0.319}
        & 0.278 & 0.269 & 0.424 & \best{0.513} & \best{87.2} \\
& M3    & 0.227 & 0.210 & 0.363 & 0.179 & 0.155
        & 0.227 & 0.218 & 0.441 & 0.530 & 86.8 \\
& M2+M3 & \best{0.269} & \best{0.307} & \best{0.398} & \best{0.217} & 0.299
        & \best{0.298} & \best{0.289} & \best{0.418} & 0.518 & 87.1 \\
\midrule[0.65pt]
\multirow{3}{*}{\shortstack[c]{Traits Run Deep\\
AVT~\citep{li2025traits}\textsuperscript{\(\ddagger\)}}}
& M2
& 0.207 & \best{0.203} & 0.251 & \best{0.188} & 0.276
& 0.225 & 0.204 & \best{0.422}
& \best{0.512} & \best{87.2} \\
& M3
& 0.227 & 0.136 & \best{0.287} & 0.0401 & 0.145
& 0.167 & 0.156 & 0.448 & 0.532 & 86.7 \\
& M2+M3
& \best{0.242} & 0.191 & 0.271 & 0.147 & \best{0.284}
& \best{0.227} & \best{0.210} & 0.444 & 0.527 & 86.8 \\
\arrayrulecolor{black!30}
\midrule[0.2pt]
\arrayrulecolor{black}
\multirow{3}{*}{\shortstack[c]{Qwen3-CWP\\
Cross-Attention\textsuperscript{*}}}
& M2
& 0.0902 & 0.155 & \best{0.263} & \best{0.134} & 0.202
& 0.169 & 0.0539 & \best{0.340} & \best{0.460} & \best{88.5} \\
& M3
& \best{0.103} & 0.129 & 0.189 & 0.0946 & 0.173
& 0.138 & 0.0427 & 0.344 & 0.463 & 88.4 \\
& M2+M3
& 0.0981 & \best{0.170} & 0.238 & 0.105 & \best{0.244}
& \best{0.171} & \best{0.0545} & 0.340 & 0.462 & 88.4 \\
\arrayrulecolor{black!30}
\midrule[0.2pt]
\arrayrulecolor{black}
\multirow{3}{*}{\shortstack[c]{Qwen2.5-Omni\\
MLP\textsuperscript{\(\dagger\)}}}
& M2    & 0.224 & 0.203 & 0.284 & \best{0.186} & \best{0.330}
        & 0.246 & 0.193 & 0.349 & 0.469 & 88.3 \\
& M3    & 0.223 & 0.210 & 0.293 & 0.138 & 0.179
        & 0.209 & 0.129 & 0.339 & 0.462 & 88.4 \\
& M2+M3 & \best{0.269} & \best{0.240} & \best{0.354} & 0.147 & 0.308
        & \best{0.264} & \best{0.198} & \best{0.335} & \best{0.458} & \best{88.5} \\
\arrayrulecolor{black!30}
\midrule[0.2pt]
\arrayrulecolor{black}
\multirow{3}{*}{\shortstack[c]{Qwen2.5-Omni\\
All-Mean Ridge\textsuperscript{\(\dagger\)}}}
& M2    & 0.180 & 0.227 & 0.276 & 0.157 & 0.296
        & 0.227 & \best{0.194} & 0.367 & 0.484 & 87.9 \\
& M3    & 0.212 & 0.177 & 0.280 & 0.123 & 0.198
        & 0.198 & 0.111 & 0.338 & 0.462 & 88.5 \\
& M2+M3 & \best{0.300} & \best{0.266} & \best{0.399} & \best{0.201} & \best{0.341}
        & \best{0.301} & 0.171 & \best{0.315} & \best{0.446} & \best{88.9} \\
\bottomrule[0.8pt]
\multicolumn{12}{@{}l@{}}{
\footnotesize
\textsuperscript{\(\ddagger\)}\,AVT denotes audio--video--text representations.} \\
\multicolumn{12}{@{}l@{}}{
\footnotesize
\textsuperscript{*}\,Cross-attention with Qwen3-CWP representations.} \\
\multicolumn{12}{@{}l@{}}{
\footnotesize
\textsuperscript{\(\dagger\)}\,Both methods use Qwen2.5-Omni hidden representations.} \\
\end{tabular}
\end{adjustbox}
\end{table*}

Table~\ref{tab:main_qr} compares four fusion architectures that use
the same frozen features within each module setting and four baselines
that use alternative multimodal representations.
Across all eight methods, Self-Reflection yields higher mean $r$
than Image Interpretation, and combining the two tasks further
improves mean $r$ over either task alone.
Among the matched-feature architectures, Symmetric Multimodal
Cross-Attention achieves the highest mean $r$ for Self-Reflection
($0.278$), Image Interpretation ($0.227$), and Module~2+3 ($0.298$).
It also achieves the highest CCC in the full comparison ($0.289$)
with Module~2+3.

With Module~2+3, Qwen2.5-Omni All-Mean Ridge achieves the highest
mean $r$ ($0.301$) and the lowest MSE ($0.315$) and MAE ($0.446$)
in Table~\ref{tab:main_qr}. Its mean $r$ is close to that of Symmetric
Multimodal Cross-Attention ($0.298$), but its CCC is lower ($0.171$
versus $0.289$). The two methods thus rank differently depending on
whether the evaluation emphasizes prediction error or concordance.

Qwen3-CWP produces substantially less variable predictions than the observed personality scores. For M2+M3, the mean within-domain standard deviation is 0.100 for predictions and 0.588 for targets. This restricted prediction variance helps explain its low CCC despite a positive Pearson correlation.

\subsection{Personality Prediction Across Elicitation Tasks}
\label{sec:task_ablation}

Across all eight methods in Table~\ref{tab:main_qr},
Self-Reflection yields a higher mean $r$ than Image
Interpretation, and combining the two tasks yields a
higher mean $r$ than either task alone.
Among the four architectures using the same frozen features,
Text-Query Cross-Attention shows the largest gain over
Self-Reflection ($0.245$ to $0.291$).
Among the other methods, gains range from $0.002$ for
Traits Run Deep AVT ($0.225$ to $0.227$) and Qwen3-CWP
Cross-Attention ($0.169$ to $0.171$) to $0.074$ for
Qwen2.5-Omni All-Mean Ridge ($0.227$ to $0.301$).

We extend this comparison to Video Viewing using Concat-MLP and
Symmetric Multimodal Cross-Attention.

\begin{table}[t]
\centering
\caption{Macro-averaged test performance across the five
personality traits under different task combinations.
M1, M2, and M3 denote Video Viewing, Self-Reflection, and Image Interpretation, respectively.
Video Viewing contributes visual features only, whereas Self-Reflection and Image Interpretation each
contribute text, audio, and visual features.
ViT-B/16 is used as the visual encoder across all three
tasks to ensure consistency across task combinations.
Boldface indicates the best result for each metric within
each architecture, based on unrounded scores.}
\label{tab:watch_fusion_ca_mlp}
\small
\setlength{\tabcolsep}{1.8pt}
\begin{tabular}{@{}lccccc@{}}
\toprule
Modules & Mean $r$ & CCC & MSE & MAE & Acc. (\%)  \\
\midrule
\multicolumn{6}{@{}l}{\textit{Concat-MLP}} \\
M1
& 0.0410 & 0.0371 & 0.480 & 0.551 & 86.2 \\
M2
& 0.223 & 0.198 & 0.402 & 0.503 & 87.4 \\
M3
& 0.155 & 0.135 & 0.420 & 0.517 & 87.1 \\
M2+M3
& \textbf{0.236} & \textbf{0.212} & \textbf{0.393}
& \textbf{0.498} & \textbf{87.5} \\
M1+M2+M3
& 0.216 & 0.198 & 0.406 & 0.507 & 87.3 \\
\midrule
\multicolumn{6}{@{}l}{\textit{Symmetric Multimodal Cross-Attention}} \\
M1     & 0.0524 & 0.0461 & 0.475 & 0.545 & 86.4 \\
M2     & 0.278 & 0.269 & 0.424 & \best{0.513} & \best{87.2} \\
M3     & 0.227 & 0.218 & 0.441 & 0.530 & 86.8 \\
M2+M3   & \best{0.298} & \best{0.289} & \best{0.418} & 0.518 & 87.1 \\
M1+M2+M3
& 0.257 & 0.252 & 0.456 & 0.536 & 86.6 \\
\bottomrule
\end{tabular}
\end{table}

Video Viewing yields the lowest standalone mean $r$ and CCC in both
architectures (Table~\ref{tab:watch_fusion_ca_mlp}). Combining the two
spoken tasks yields the highest mean $r$ and CCC in both architectures.
Module~2+3 increases mean $r$ by $0.0130$ over Self-Reflection and by $0.0808$
over Image Interpretation with Concat-MLP. The corresponding gains with
Symmetric Multimodal Cross-Attention are $0.020$ and $0.071$. These consistent
gains over Self-Reflection suggest that Image Interpretation provides complementary
predictive information despite its lower standalone
performance. Module~2+3 also achieves the lowest MSE in both
architectures, although Self-Reflection alone yields the lowest MAE
and highest range-normalized accuracy with Symmetric Multimodal Cross-Attention.

Adding Video Viewing to Module~2+3 reduces mean $r$ from $0.236$ to $0.216$
with Concat-MLP and from $0.298$ to $0.257$ with
Symmetric Multimodal Cross-Attention. CCC also decreases, while MSE and MAE
increase in both architectures.

\subsection{Trait-Specific Analysis of Multimodal Cues}
\label{sec:trait-specific analysis}

\begin{figure*}[!tp]
\centering
\includegraphics[width=0.97\textwidth,height=0.86\textheight,keepaspectratio]{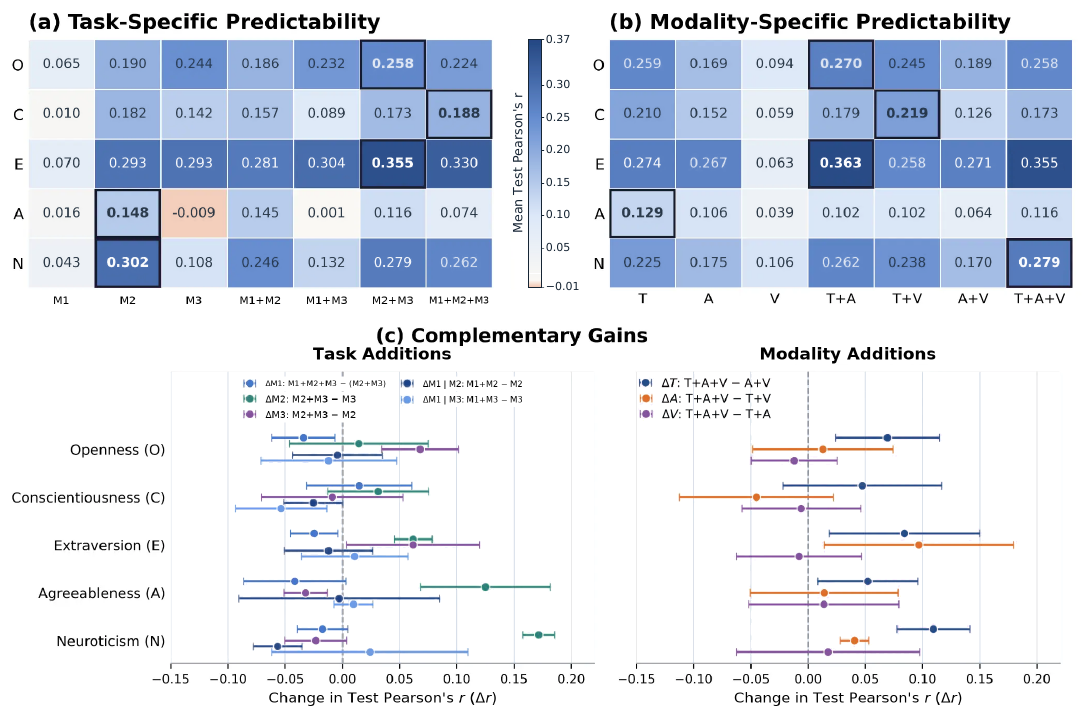}
\caption{Trait-specific predictability with Concat-MLP. All panels use
separate regressors for the five traits. (a) Seven combinations of Video
Viewing (M1), Self-Reflection (M2), and Image Interpretation (M3).
(b) Seven combinations of text (T), audio (A), and response video (V).
We pool responses across M2 and M3 within each modality, even when
using a single modality. The unimodal probes in
Section~\ref{sec:task_feature_selection} predict all five traits jointly
within one task at a time. In (a) and (b), cells show mean test Pearson's
$r$ across seeds. Outlines mark the highest mean for each trait in each
panel. (c) Changes in test Pearson's $r$ after adding the indicated task
or modality. We compute each difference within a seed. Points and
horizontal bars show the mean and $\pm 1$ standard deviation across seeds}
\label{fig:trait_specific}
\end{figure*}

\medskip
\noindent\textbf{Task-specific predictability.}~
Across all eight methods in Table~\ref{tab:main_qr}, Self-Reflection
outperforms Image Interpretation for Agreeableness and Neuroticism.
For Openness, Image Interpretation leads in seven of the eight methods.
For Extraversion, Image Interpretation also yields higher correlations
than Self-Reflection, though less consistently (five of eight methods).
The longer speaking time in Image Interpretation may give participants
more opportunities to elaborate spontaneously and vary their vocal
expression. This comparison cannot separate the effects of speaking
duration and task content.
Openness and Extraversion are the only traits for which combining the
two tasks outperforms either alone in all four matched-feature architectures.

Figure~\ref{fig:trait_specific}(a) illustrates these patterns for Concat-MLP.
For Extraversion, each spoken task alone yields $r=0.293$, and combining
them raises $r$ to $0.355$. For Openness, Image Interpretation alone
($r=0.244$) comes closer to the combined result ($r=0.258$) than
Self-Reflection alone ($r=0.190$). By contrast, Self-Reflection alone
yields the highest correlations for Agreeableness ($r=0.148$) and
Neuroticism ($r=0.302$) among the seven task combinations.

\medskip
\noindent\textbf{Modality-specific predictability.}~
When Concat-MLP uses features pooled across the two spoken tasks,
text alone outperforms audio alone and video alone for all five traits
(Fig.~\ref{fig:trait_specific}(b)). In Section~\ref{sec:task_feature_selection},
audio leads for Extraversion when we evaluate each spoken task separately
with a joint five-trait probe. Both the task inputs and the regression
head differ between these comparisons.

Adding text to audio and video also improves mean correlations across all traits
(Fig.~\ref{fig:trait_specific}(c)), highlighting the broad
predictive value of linguistic content. The contribution
of audio is more trait-specific. Although T+A performs best
for both Openness ($r=0.270$) and Extraversion ($r=0.363$),
the gain over text alone is substantially larger for
Extraversion ($0.089$ versus $0.011$). Adding audio to
T+V likewise yields the largest gain for Extraversion
($\Delta r=0.097$), suggesting that vocal delivery provides
complementary information beyond transcripts.

\medskip
\noindent\textbf{The role of visual information.}~
For Concat-MLP, adding Video Viewing to Module~2+3 increases mean $r$
only for Conscientiousness ($\Delta r=0.015$) and reduces it for the
other four traits (Fig.~\ref{fig:trait_specific}(c)).
Adding response video to T+A yields mean changes between
$-0.012$ and $0.018$, with the one-standard-deviation
bars spanning zero for all five traits. These findings
highlight two distinct roles of visual information.
Ambiguous images elicit spoken descriptions particularly
informative for Openness, whereas facial recordings during
passive viewing and spoken responses offer limited
additional predictive value.

\section{Empirical Insights into Trait Predictability}\label{sec:Empirical Insights}

\subsection{Personality Prediction from Metadata}
\label{metadata}

\begin{table*}[t]
\centering
\caption{Personality prediction using participant metadata on the test split ($n=390$).
Columns O, C, E, A, and N report Pearson's $r$ for Openness, Conscientiousness, Extraversion, Agreeableness, and Neuroticism, respectively.
The last two columns report mean Pearson's $r$ ($\bar r$) and mean absolute error (MAE) across the five domains.
Pearson's $r$ is undefined for constant predictions.}
\label{tab:metadata-prediction}
\small
\setlength{\tabcolsep}{5pt}
\begin{adjustbox}{max width=\textwidth}
\begin{tabular}{@{}lrrrrrrr@{}}
\toprule
Method & O & C & E & A & N & $\bar r$ & MAE \\
\midrule
Training mean & -- & -- & -- & -- & -- & -- & 0.4677 \\
One-Hot Ridge & 0.4320 & 0.1236 & 0.2559 & 0.0846 & 0.1574 & 0.2107 & \best{0.4552} \\
CatBoost & 0.4306 & 0.0908 & 0.2161 & 0.0814 & \best{0.1973} & 0.2032 & 0.4598 \\
RoBERTa Ridge & \best{0.4973} & \best{0.1584} & \best{0.2563} & 0.0823 & 0.1362 & \best{0.2261} & 0.4907 \\
BGE Ridge & 0.4683 & 0.1454 & 0.2137 & \best{0.1305} & 0.0498 & 0.2015 & 0.4750 \\
\bottomrule
\end{tabular}
\end{adjustbox}
\end{table*}

To provide a metadata-only reference for the behavioral benchmark, we predict self-reported BFI-2 scores from age at collection, gender, education, occupation, and hobbies.
We use all 2,140 participants under the fixed split in Sec.~\ref{sec:benchmark-protocol}, with 1,560 for training, 190 for validation, and 390 for testing.
The analysis includes 181 participants with missing age, nine of whom have all five fields missing.

The tabular representation combines numeric age, one-hot indicators for gender, education, and occupation, 35 multi-hot hobby indicators, and a hobby count.
We impute missing ages with the training-set median, add a missing-age indicator, and assign missing categorical values to a separate level.
The resulting vector has 53 features, with the hobby vocabulary drawn from the training set.

For the text representation, we use a fixed Chinese template that preserves the field order and omits missing values.
Profiles with all fields missing share the same placeholder sentence.
We average the non-padding token representations of frozen Chinese RoBERTa-wwm-ext Base (\texttt{chinese-roberta-wwm-ext})~\citep{cui2021wwm} to obtain a 768-dimensional vector.
For frozen BGE Large-zh-v1.5 (\texttt{bge-large-zh-v1.5})~\citep{bge_embedding}, we use the $\ell_2$-normalized \texttt{[CLS]} vector with 1,024 dimensions.

We use a separate Ridge regressor for each encoding $e$ and BFI-2 domain $t$.
Let $\mathbf m_i$ denote participant $i$'s metadata record and $\phi_e$ the tabular or pooled text encoding.
We write $\mathbf z_{i,e}=\operatorname{Std}_{\mathrm{tr}}\!\bigl(\phi_e(\mathbf m_i)\bigr)$, where $\operatorname{Std}_{\mathrm{tr}}$ uses training-set statistics.
The fitted Ridge model gives the score used for evaluation:
\begin{equation}
  \widehat y_{it}^{(e)}
  =
  \operatorname{clip}_{[1,5]}\!\left(
    \widehat{\mathbf w}_{e,t}^{\top}\mathbf z_{i,e}
    + \widehat b_{e,t}
  \right).
  \label{eq:metadata-forward}
\end{equation}
We obtain the fitted weights $\widehat{\mathbf w}_{e,t}$ and intercept $\widehat b_{e,t}$ by minimizing the ridge regression objective:
\begin{equation}
  \sum_{i\in\mathcal I_{\mathrm{tr}}}
  \bigl(y_{it}-\mathbf w^\top\mathbf z_{i,e}-b\bigr)^2
  + \lambda_{et}\lVert\mathbf w\rVert_2^2,
  \label{eq:metadata-ridge}
\end{equation}
where $\mathcal I_{\mathrm{tr}}$ indexes the training participants and $y_{it}$ is participant $i$'s self-reported score for domain $t$.
For each encoding and domain, we choose $\lambda_{et}$ by maximizing the concordance correlation coefficient (CCC) on the validation split.
The search uses 25 logarithmically spaced values from $10^{-2}$ to $10^4$.

We train CatBoost~\citep{prokhorenkova2018catboost} on the tabular fields with a root mean squared error objective.
We select the number of trees for each domain using validation CCC and clip predictions to $[1,5]$ before evaluation.
The constant baseline predicts the training-set mean score for each BFI-2 domain.

BGE Ridge achieves the highest validation macro CCC ($0.1468$)
among the metadata models. On the test set, RoBERTa Ridge yields the
highest mean $r$ ($0.2261$) and the highest Openness correlation
($r=0.4973$) among these models (Table~\ref{tab:metadata-prediction}).
One-Hot Ridge achieves $r=0.4320$ for Openness and the lowest MAE
($0.4552$).

\medskip
\noindent\textbf{Trait-wise test-set oracle.}~
For each BFI-2 domain, we compare all behavioral model and task
configurations in Table~\ref{tab:main_qr} with the four metadata models
for which test Pearson's $r$ is defined in Table~\ref{tab:metadata-prediction}.
RoBERTa Ridge yields the highest test $r$ for Openness, while behavioral
models using both spoken tasks lead for the other four domains
(Table~\ref{tab:oracle_selection}). The unweighted mean of the five
highest correlations is $0.3522$. Selection uses the test scores, so this mean is a retrospective
summary of the best observed results for each domain. It does not
estimate how a model selected before testing would perform.

\begin{table}[!htbp]
\centering
\caption{Trait-wise oracle results based on the highest test
Pearson's $r$ for each BFI-2 domain. Configs.~1--3 denote
RoBERTa Ridge (metadata), Symmetric Multimodal Cross-Attention
(M2+M3, T+A+V), and Qwen2.5-Omni All-Mean Ridge (M2+M3),
respectively.}
\label{tab:oracle_selection}
\small
\setlength{\tabcolsep}{3pt}
\renewcommand{\arraystretch}{0.95}
\begin{tabular*}{\columnwidth}{
@{\extracolsep{\fill}\hspace{0.08\columnwidth}}
cccc
@{\hspace{0.08\columnwidth}}}
\toprule
Domain & Config. & Source & Test $r$ \\
\midrule
O & Config~1 & Table~\ref{tab:metadata-prediction} & 0.497 \\
C & Config~2 & Table~\ref{tab:main_qr} & 0.307 \\
E & Config~3 & Table~\ref{tab:main_qr} & 0.399 \\
A & Config~2 & Table~\ref{tab:main_qr} & 0.217 \\
N & Config~3 & Table~\ref{tab:main_qr} & 0.341 \\
\midrule
\multicolumn{3}{@{\hspace{0.08\columnwidth}}l}
{\textbf{Macro average}} & \textbf{0.352} \\
\bottomrule
\end{tabular*}
\vspace{-10pt}
\end{table}

\subsection{Fine-Grained Personality Prediction at the Facet Level}
\label{15-facet-level}

\begin{figure*}[!tp]
\centering
\includegraphics[width=0.9\textwidth,height=0.86\textheight,keepaspectratio]{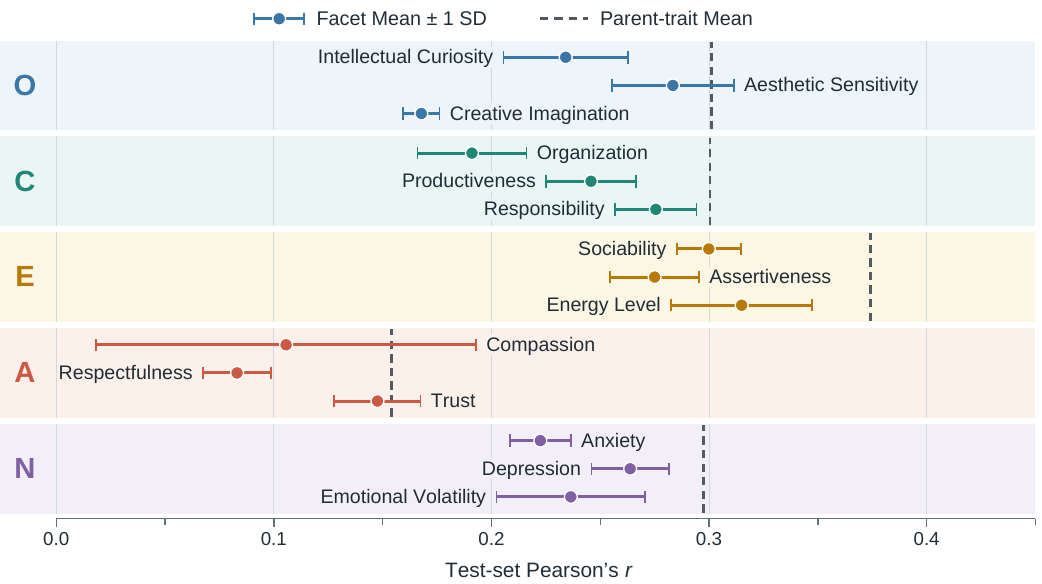}
\caption{Facet-level prediction on CampusTraits-2K. Dots show mean
Pearson's $r$ on the held-out test set (\(n=390\)) across seeds.
Horizontal bars show \(\pm 1\)
standard deviation across seeds. Each dashed line marks the test Pearson's $r$ averaged across seeds for the corresponding Big Five domain.
Facet predictions are auxiliary outputs of the trait-wise hierarchical
Symmetric Multimodal Cross-Attention models trained on combined
Self-Reflection and Image Interpretation responses using text, audio, and video.
Checkpoints are selected by validation CCC for the corresponding
domain}
\label{fig:15-facet-level}
\end{figure*}

Figure~\ref{fig:15-facet-level} shows that similar domain-level
correlations can mask substantial differences among facets.
Openness and Conscientiousness both achieve a test Pearson's $r$
of approximately \(0.30\). Openness has the
largest within-domain spread, with correlations ranging from \(0.1677\)
for Creative Imagination to \(0.2833\) for Aesthetic Sensitivity.
Within Conscientiousness, Organization (\(r=0.1912\)) is less
predictable than Productiveness (\(r=0.2457\)) and Responsibility
(\(r=0.2754\)). In this setting, all 15 facets have lower mean
correlations than their corresponding domains. Macro-average
Pearson's \(r\) is \(0.2231\) across the facets and \(0.2856\)
across the domains.

Extraversion has the highest mean correlation across its three
facets. Energy Level (\(r=0.3149\)) and Sociability (\(r=0.2998\))
rank first and second among the 15 facets. Agreeableness has the
lowest mean facet correlation. Within that domain, Respectfulness
has the lowest mean correlation of all 15 facets (\(r=0.0830\)),
while Compassion shows the greatest variation across seeds
(\(\mathrm{SD}=0.0872\)).

\section{Conclusion and Future Work}
\label{sec:conclusion}

Through systematic comparisons of unimodal encoders, multimodal fusion architectures, and pretrained foundation models on CampusTraits-2K, we examine how elicitation strategies and multimodal modeling jointly shape the predictability of self-reported personality.

Predictability varies across elicitation tasks, target traits, and modality combinations. Models using multimodal spoken responses outperform those using facial reactions during passive Video Viewing, and Self-Reflection yields higher mean correlations than Ambiguous Image Interpretation across all eight methods evaluated on the two spoken tasks. The relative predictive value of different modalities also varies across tasks. Text is the strongest unimodal predictor for Self-Reflection, while audio is strongest for Image Interpretation. At the trait level, Image Interpretation yields higher correlations for Openness in seven of the eight methods, illustrating that visual stimuli can elicit informative spoken responses even when facial recordings are weak predictors on their own. With the two spoken tasks combined, transcripts are the strongest unimodal input on average, and adding audio to text and video yields the largest gain for Extraversion. Combining Self-Reflection and Image Interpretation improves mean correlation over either task alone across all eight methods, demonstrating consistent cross-task complementarity across different representations and fusion architectures. Together, these findings highlight the importance of jointly considering elicitation strategies, modality selection, and multimodal fusion when predicting individual personality traits.

Future work should test whether brief, natural prompts can retain the gains from combining tasks under counterbalanced task orders and matched preparation and response times. Such comparisons could inform adaptive prompt selection for individual traits. Response-level fusion and alignment of facial dynamics with stimulus events could identify which answers and brief reactions account for gains across tasks and modalities. Independent ratings from people who know the participants well would enable joint modeling of self- and observer-reported personality and help identify which cues predict both perspectives. Evaluation across age groups, cultural backgrounds, and recording settings would establish how well these findings transfer beyond the campus cohort.

\clearpage
\setcounter{section}{0}
\setcounter{figure}{0}
\setcounter{table}{0}
\setcounter{equation}{0}
\renewcommand{\thesection}{S\arabic{section}}
\renewcommand{\thesubsection}{\thesection.\arabic{subsection}}
\renewcommand{\thefigure}{S\arabic{figure}}
\renewcommand{\thetable}{S\arabic{table}}
\renewcommand{\theequation}{S\arabic{equation}}
\renewcommand{\theHsection}{supp.\arabic{section}}
\renewcommand{\theHsubsection}{\theHsection.\arabic{subsection}}
\renewcommand{\theHsubsubsection}{\theHsubsection.\arabic{subsubsection}}
\renewcommand{\theHfigure}{supp.\arabic{figure}}
\renewcommand{\theHtable}{supp.\arabic{table}}
\renewcommand{\theHequation}{supp.\arabic{equation}}
\setcounter{dbltopnumber}{3}
\renewcommand{\dbltopfraction}{.92}
\renewcommand{\dblfloatpagefraction}{.84}
\setlength{\intextsep}{6pt plus 2pt minus 2pt}
\twocolumn[{
  \phantomsection
  \pdfbookmark[0]{Supplementary Information}{supplement}
  \centering
  {\Large\bfseries Supplementary Information\par}
  \vspace{10pt}
}]

\section{Detailed Data Collection Procedure}
\label{sec:collection}

\subsection{Session Overview}
\label{sec:session}

In all four waves, participants watched a sequence of clips,
answered questions about their lives, and described inkblots,
in that order. Recording began with the first
video clip and ended after the final inkblot description.
Participants then completed the Chinese version of the
60-item Big Five Inventory--2 (BFI-2)~\citep{soto2017bfi2,zhang2022bfi2china}
and reported their demographic characteristics and interests. A single identifier
links each participant's recordings across tasks to their
self-reported BFI-2 scores.

Each session comprised 23 timestamped segments
(\tref{tab:s12-session}). For the benchmark, we grouped
the ten clips into one continuous viewing sequence and
kept each spoken response as a separate recording.
We excluded the three segments that introduced the two
spoken tasks.

\smallskip
\noindent\begin{minipage}{\columnwidth}
\captionof{table}{From session segments to benchmark recordings
for one participant. Counts precede modality-specific quality checks.}
\label{tab:s12-session}
\small
\setlength{\tabcolsep}{3pt}
\renewcommand{\arraystretch}{1.05}
\begin{tabularx}{\linewidth}{@{}Yrr@{}}
\toprule
Session component & Segments & Recordings \\
\midrule
Video viewing & 10 & 1 \\
Self-reflection & 5 & 5 \\
Image interpretation & 5 & 5 \\
Task instructions & 3 & 0 \\
\midrule
Total & 23 & 11 \\
\bottomrule
\end{tabularx}
\end{minipage}\par
\smallskip

Across the 2,140 retained participants, the 23,540 recordings
comprise 2,140 viewing sequences, 10,700 answers to personal
questions, and 10,700 inkblot descriptions. Within these sessions,
we checked which responses had usable audio, video, and transcripts.

\subsection{Recording Environment and Equipment}
\label{sec:equipment}

\begin{figure*}[!t]
\centering
\includegraphics[width=\textwidth]{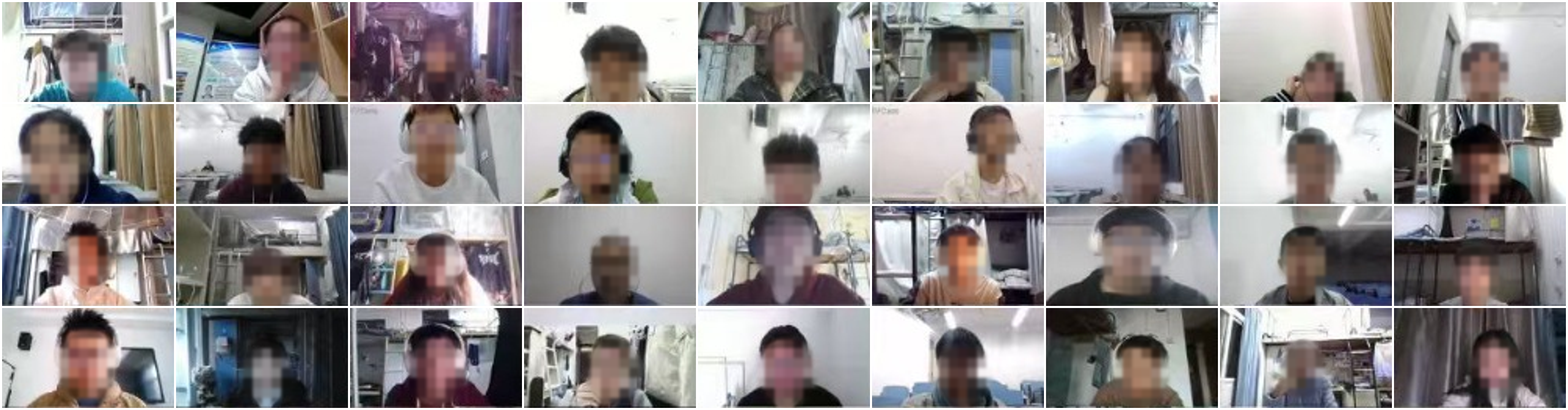}
\caption{Representative webcam frames from 36 participants recorded in
self-selected indoor workspaces, including dormitories, study rooms,
classrooms, and home desks. Across participants, sessions maintain
front-facing head-and-shoulders framing while capturing real-world
variation in background, lighting, and headset use. We pixelate all
faces to protect participant privacy}
\label{fig:recording-environments}
\end{figure*}

Participants chose a quiet indoor workspace suited to viewing and
responding, including dormitories, study rooms, classrooms, and home
desks. Recording in self-selected settings supports natural behavior
and captures real-world variation in background, lighting, and camera
framing (\fref{fig:recording-environments})~\citep{reece2023candor,zhang2024avi_taffc}. We asked each participant
to sit alone at a stationary laptop, face the webcam, and keep head
and shoulders centered in the frame.

The recording setup required a headset with a microphone and a webcam
supporting $1280\times720$ pixels at 30 frames per second. The browser
requested this setting while accepting resolutions down to
$640\times480$ pixels across standard laptops.

\subsection{Experimental Interface and Procedure}
\label{sec:interface}

After giving consent, participants checked the camera and
microphone. During video viewing, the camera captured facial
behavior as the clips played in sequence.
The task required no spoken response. The clip boundaries
in \tref{tab:viewing-stimulus-timings} locate each scene
within the shared sequence.

The two spoken tasks followed the same procedure. Each trial
began with a question or an inkblot on screen. Participants
silently considered the question or inspected the image
before responding aloud. The prompt remained visible
throughout the response.

\smallskip
\noindent\textbf{Response segmentation and transcription.}~Each
response interval began when the interface switched
from the preparation screen to the response screen and
ended when the response screen closed. We used these
boundaries to extract both audio and video. The resulting
segments include any silence before the first word as well
as pauses during speech.

We converted each audio segment to 16~kHz mono with FFmpeg
and transcribed it with the FunASR speech recognition toolkit~\citep{gao2023funasr}.
We manually reviewed a sample of transcripts and corrected
recognition errors. The participant identifier and prompt code
together link each transcript to its audio and video.

\section{Elicitation Materials and Instructions}
\label{sec:elicitation}

Participants received the instructions and questions in Chinese.
We summarize the instructions for each task and provide English
translations of the five questions and the example shown before
the inkblot task.

\begin{table*}[!t]
\centering
\caption{Video clips in presentation order. Start and end times
are relative to video onset. The ten annotated intervals cover 545~s.
We identified the domain and L/H label for each clip by matching scenes
in the video to labeled thumbnails in the study materials.}
\label{tab:viewing-stimulus-timings}
\small
\setlength{\tabcolsep}{3.2pt}
\renewcommand{\arraystretch}{0.98}
\begin{tabularx}{\linewidth}{@{}lrrrlcY@{}}
\toprule
Clip & Start (s) & End (s) & Length (s) & Domain & Label &
Scene description \\
\midrule
W01 & 0 & 50 & 50 & Openness & L &
A view along railway tracks from a moving train. \\
W02 & 50 & 109 & 59 & Openness & H &
Animated characters encounter a brick wall and other obstacles. \\
W03 & 109 & 157 & 48 & Neuroticism & L &
Speakers take turns around a conference table. \\
W04 & 157 & 217 & 60 & Neuroticism & H &
Close-ups of a man frowning and a man laughing. \\
W05 & 217 & 278 & 61 & Extraversion & L &
Street scenes and a person sitting by a window. \\
W06 & 278 & 337 & 59 & Extraversion & H &
People gather and dance under colored lights. \\
W07 & 337 & 395 & 58 & Conscientiousness & L &
A woman in a kitchen and a close-up of a decorated cake. \\
W08 & 395 & 449 & 54 & Conscientiousness & H &
People run outdoors and train in a gym. \\
W09 & 449 & 489 & 40 & Agreeableness & L &
A woman gestures toward a man in a yellow helmet. \\
W10 & 489 & 545 & 56 & Agreeableness & H &
A passerby helps a person who has fallen near a bus. \\
\bottomrule
\end{tabularx}
\end{table*}

\begin{figure*}[!t]
\centering
\setlength{\tabcolsep}{0pt}
\begin{tabular*}{\textwidth}{@{\extracolsep{\fill}}ccccc@{}}
\includegraphics[height=46pt,width=.19\textwidth,keepaspectratio]{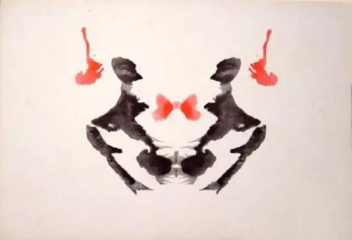} &
\includegraphics[height=46pt,width=.19\textwidth,keepaspectratio]{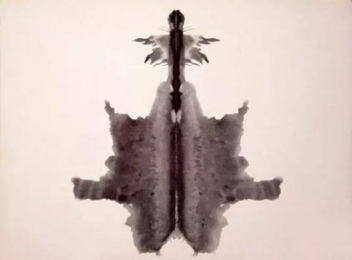} &
\includegraphics[height=46pt,width=.19\textwidth,keepaspectratio]{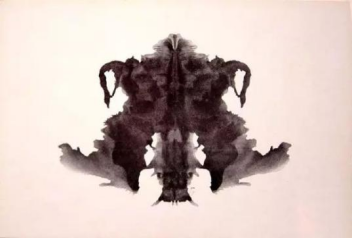} &
\includegraphics[height=46pt,width=.19\textwidth,keepaspectratio]{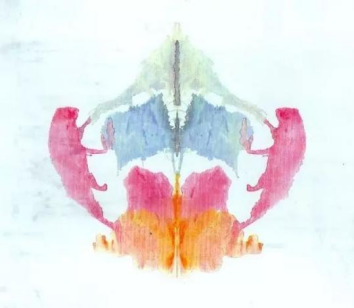} &
\includegraphics[height=46pt,width=.19\textwidth,keepaspectratio]{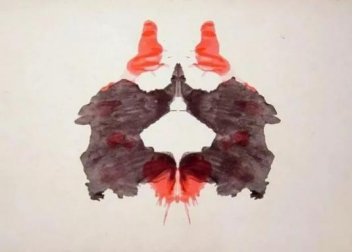} \\[2pt]
\textbf{R1} & \textbf{R2} & \textbf{R3} & \textbf{R4} & \textbf{R5} \\
\end{tabular*}
\vspace{-4pt}
\caption{The five inkblots used in the recorded trials, shown from
left to right in presentation order}
\label{fig:inkblot-stimuli}
\end{figure*}

\subsection{Module 1. Trait-Contrasting Video Viewing}
\label{sec:viewing}

With input from psychologists, we selected two clips for each
Big Five domain to elicit spontaneous responses to contrasting
situations~\citep{tett2021trait,miranda2017amigos,popp2026traitmovies}. For example, the Extraversion pair shows a person
sitting alone by a window (W05) and people dancing in a crowd
(W06). The low (L) and high (H) labels describe the intended
contrast between scenes. Every participant viewed both clips
in each pair. Participant scores came from the BFI-2.

Participants were asked to check the camera preview and watch
the sequence shown in \tref{tab:viewing-stimulus-timings}.

\subsection{Module 2. Open-Ended Self-Reflection}
\label{sec:reflection}

All participants saw the same five open-ended questions
(\tref{tab:prompts}) and chose which experiences to discuss~\citep{hickman2022automated,chou2026lifenarratives,hoehne2026autobiographical}.
The instructions emphasized that there were no right or wrong
answers and that responses would not be judged. We asked
participants to speak freely and describe their experiences
honestly and in detail.

\begin{table}[!htb]
\centering
\caption{Self-Reflection questions in presentation order,
translated from Chinese.}
\label{tab:prompts}
\footnotesize
\setlength{\tabcolsep}{3.5pt}
\renewcommand{\arraystretch}{1.00}
\begin{tabularx}{\columnwidth}{@{}lY@{}}
\toprule
Item & Question \\
\midrule
Q1 & What is your fondest memory or the best thing that has ever happened to you? Why? \\
\addlinespace[1pt]
Q2 & Do you have any unpleasant or sad memories from your past? Why? \\
\addlinespace[1pt]
Q3 & How have you been lately? What has happened, and how have you been feeling? \\
\addlinespace[1pt]
Q4 & How do you feel about what you are doing right now? \\
\addlinespace[1pt]
Q5 & Is there anything in your life that you would like to change? \\
\bottomrule
\end{tabularx}
\end{table}

\subsection{Module 3. Ambiguous Image Interpretation}
\label{sec:interpretation}

Participants described each inkblot in \fref{fig:inkblot-stimuli}
in their own words~\citep{s2Mihura2013Rorschach,bellemarepepin2022pareidolia}. The instructions invited them to describe
colors and shapes and to mention any objects, events, feelings,
or stories that came to mind.

Before R1, the interface displayed a separate demonstration
image and the sample description below. The demonstration
did not count as a trial.

\smallskip
\noindent\textbf{Sample description shown before R1.}\par\nobreak
\vspace{2pt}\nobreak
\begingroup\small
\noindent\textit{The middle of this image looks like a mask
to me, a bit like a theater mask. At the top I see shapes
like eyes. In the middle there is an inverted triangle
for a nose, and the upward curve seems to suggest a smile.
The sides remind me of an animal's wings, especially those
of a bat flying at night, because of their smooth, symmetrical
shape. In places the edges of the inkblot look as delicate
as feathers or fur. That gives it a natural texture. The
symmetry of the whole inkblot gives me a sense of a figure
seeking order through balance. Overall, the image feels
both mysterious and alive to me.}
\endgroup

\section{Personality Measures and Quality Control}
\label{sec:supp_personality_qc}\label{sec:quality}

\subsection{BFI-2 Administration and Scoring}
\label{sec:scoring}

After the three behavioral tasks, participants rate all 60 items
of the Chinese Big Five Inventory--2 (BFI-2)~\citep{soto2017bfi2,zhang2022bfi2china}
on a five-point agreement scale (Sec.~3.4 of the main text). We predict five
self-reported domains and examine 15 facets in a secondary
analysis. Openness (O) and Neuroticism (N) correspond to
Open-Mindedness and Negative Emotionality in the BFI-2.

We score each response $x\in\{1,2,3,4,5\}$ as $6-x$ for
reverse-keyed items and as $x$ otherwise
(Table~\ref{tab:bfi2_keying}). We average the valid keyed
items within each domain and facet, preserving the 1--5 scale.

\begin{table}[!htb]
\centering
\caption{BFI-2 scoring key. Superscript R denotes reverse scoring.}
\label{tab:bfi2_keying}
\footnotesize
\setlength{\tabcolsep}{1.1pt}
\renewcommand{\arraystretch}{0.96}
\begin{tabular*}{\columnwidth}{@{\extracolsep{\fill}}llcccc@{}}
\toprule
Domain & Facet & \multicolumn{4}{c@{}}{Item numbers} \\
\midrule
\multirow{3}{*}{Openness (O)}
 & Intellectual Curiosity & 10 & $25^{\mathrm{R}}$ & 40 & $55^{\mathrm{R}}$ \\
 & Aesthetic Sensitivity & $5^{\mathrm{R}}$ & 20 & 35 & $50^{\mathrm{R}}$ \\
 & Creative Imagination & 15 & $30^{\mathrm{R}}$ & $45^{\mathrm{R}}$ & 60 \\
\addlinespace[1pt]
\multirow{3}{*}{Conscientiousness (C)}
 & Organization & $3^{\mathrm{R}}$ & 18 & 33 & $48^{\mathrm{R}}$ \\
 & Productiveness & $8^{\mathrm{R}}$ & $23^{\mathrm{R}}$ & 38 & 53 \\
 & Responsibility & 13 & $28^{\mathrm{R}}$ & 43 & $58^{\mathrm{R}}$ \\
\addlinespace[1pt]
\multirow{3}{*}{Extraversion (E)}
 & Sociability & 1 & $16^{\mathrm{R}}$ & $31^{\mathrm{R}}$ & 46 \\
 & Assertiveness & 6 & 21 & $36^{\mathrm{R}}$ & $51^{\mathrm{R}}$ \\
 & Energy Level & $11^{\mathrm{R}}$ & $26^{\mathrm{R}}$ & 41 & 56 \\
\addlinespace[1pt]
\multirow{3}{*}{Agreeableness (A)}
 & Compassion & 2 & $17^{\mathrm{R}}$ & 32 & $47^{\mathrm{R}}$ \\
 & Respectfulness & 7 & $22^{\mathrm{R}}$ & $37^{\mathrm{R}}$ & 52 \\
 & Trust & $12^{\mathrm{R}}$ & 27 & $42^{\mathrm{R}}$ & 57 \\
\addlinespace[1pt]
\multirow{3}{*}{Neuroticism (N)}
 & Anxiety & $4^{\mathrm{R}}$ & 19 & 34 & $49^{\mathrm{R}}$ \\
 & Depression & $9^{\mathrm{R}}$ & $24^{\mathrm{R}}$ & 39 & 54 \\
 & Emotional Volatility & 14 & $29^{\mathrm{R}}$ & $44^{\mathrm{R}}$ & 59 \\
\bottomrule
\end{tabular*}
\end{table}

\subsection{Questionnaire Quality Control}
\label{sec:questionnaire-qc}

All 2,140 retained questionnaires contain 60 entries in the
expected order, each with one integer response from 1 to 5.
Seven participants select the same response for all 60 items.
We retain these records because uniform responding alone is
not an exclusion criterion~\citep{s3Meade2012Careless,ward2023careless}.

The final scoring procedure reverse-scores items~9 and~24,
correcting an error in an earlier implementation.
We recompute the 15 facet scores from raw responses and weight
each mean by its valid item count. The resulting
domain scores agree with the stored four-decimal
labels to within $5.1\times10^{-5}$.

Across all 2,140 participants, Cronbach's $\alpha$~\citep{s3Cronbach1951Alpha}
is 0.829 for O, 0.852 for C, 0.845 for E, 0.813 for A, and 0.869 for N,
consistent with published Chinese BFI-2 norms~\citep{zhang2022bfi2china}.
The estimate for C uses the 11 keyed items common to both
versions. For the 719 questionnaires with the intended
item~3, the 12-item C scale yields $\alpha=0.868$.

\subsection{Recording and Cross-Modal Quality Control}
\label{sec:recording-qc}

\noindent\textbf{Session screening.}
Automated checks identify duplicate participant identifiers and verify that
the source recordings, questionnaires, and timestamps are
present and readable. We match video, audio, transcripts, and features using participant
and prompt identifiers. We check five prompts each in open-ended
self-reflection (Module~2) and ambiguous image interpretation
(Module~3).

Reviewers manually inspect flagged sessions for missing or noisy audio,
unintelligible speech, speech dominated by another person,
inactivity, severe facial occlusion, and black or frozen video.
They also check unusually short recordings and failures in
decoding, transcoding, or segmentation. We retain at most one
eligible session per participant. Eligibility requires intelligible
audio and a verified matching transcript for at least five of
the ten prompts across Modules~2 and~3.

\noindent\textbf{Response-level screening.}
Text and audio share a prompt-level validity mask, so we pool both
modalities over the same responses within each retained session.
Visual validity depends separately on the availability of usable
facial frames. For each modality, we average only valid responses,
giving each equal weight even when pooling across modules
(Sec.~4.2.2 of the main text).

\subsection{Exclusions and Final Cohort}
\label{sec:exclusions}

Of 2,458 candidate records, 2,145 pass initial screening.
Final review excludes five more sessions with no usable video
for any of the ten spoken responses. One shows severe facial occlusion, one a locked-camera placeholder,
and one a black screen. The other two lack all ten clips
because the source video track is incomplete.
These five records are included in the 318 exclusions in
Table~\ref{tab:qc_exclusions}, leaving 2,140 unique participants
(87.1\%) with complete domain and facet scores.

\begin{table}[!htb]
\centering
\caption{Exclusions by primary reason. The eight categories group
28 audit codes. Each excluded record is counted once.}
\label{tab:qc_exclusions}\label{tab:screening}
\footnotesize
\renewcommand{\arraystretch}{0.98}
\begin{tabular*}{\columnwidth}{@{\extracolsep{\fill}}lr@{}}
\toprule
Reason for exclusion & Records \\
\midrule
Unusable audio or speech & 109 \\
Task noncompliance or inactivity & 41 \\
Unusable video & 47 \\
Insufficient or invalid recording duration & 24 \\
Missing questionnaire, metadata, or timestamps & 33 \\
Insufficient transcript or response coverage & 47 \\
Duplicate participation & 7 \\
Unspecified reason in earlier records & 10 \\
\midrule
Total excluded & 318 \\
\bottomrule
\end{tabular*}
\end{table}

We apply these exclusions consistently to the participant list,
split files, transcripts, and feature indices~\citep{s3Gebru2021Datasheets}.
The fixed participant-disjoint split assigns 1,560 participants
to training, 190 to validation, and 390 to testing. The primary
multimodal experiments and the Module~1 ViT-B/16 and FaceXFormer
baselines use the full cohort. In Module~1, insufficient face detections limit
the MER-CLIP and facial landmark baselines to 2,133 and 2,138
participants, respectively. These exclusions apply only to the
affected representation (Section~\ref{sec:m1-visual}).

\section{Extended Dataset Statistics}
\label{sec:statistics}

\subsection{Participant Demographics}
\label{sec:demographics}

\begin{figure*}[!tp]
  \centering
  \includegraphics[width=.90\textwidth]{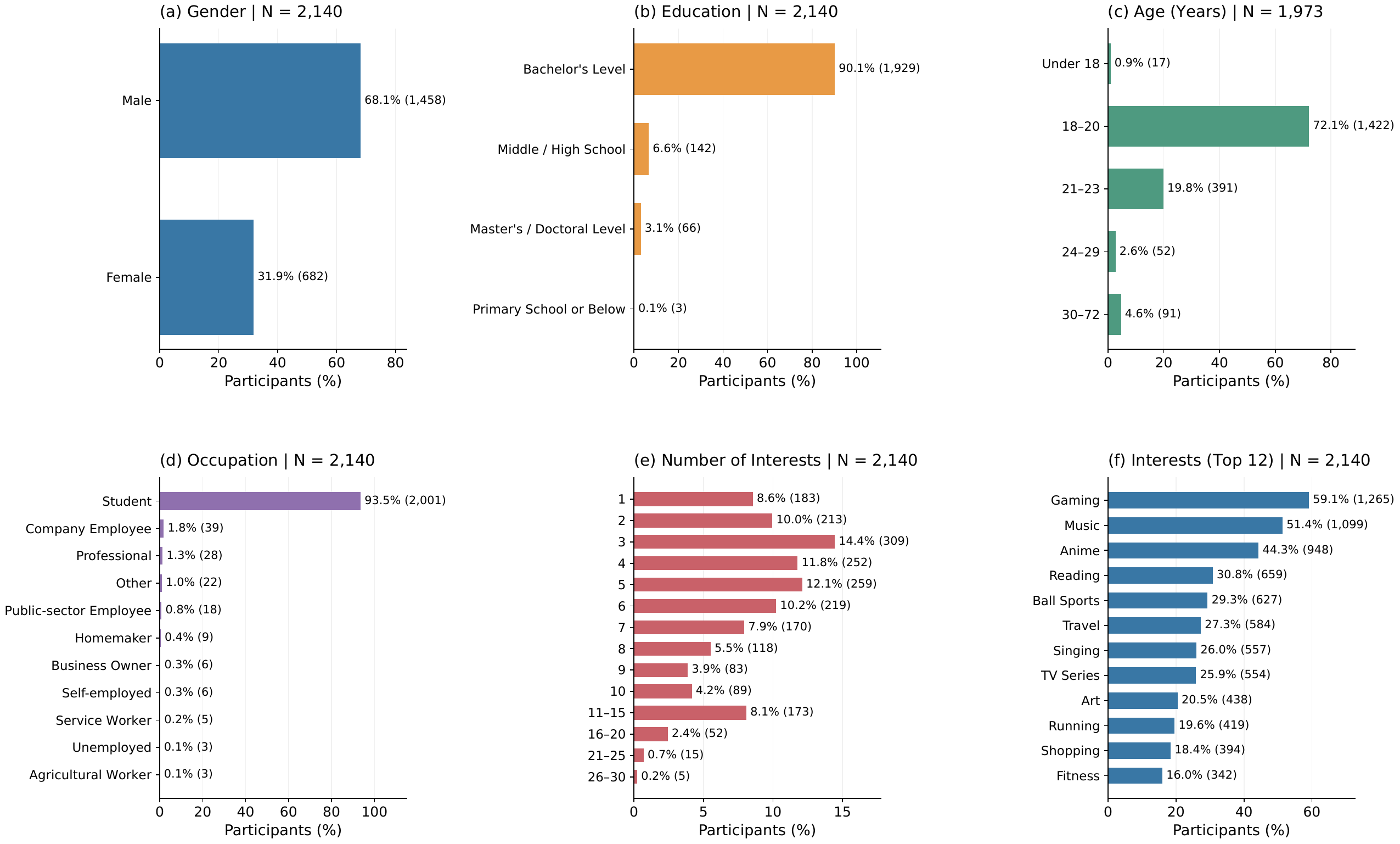}
  \caption{Gender, education, age, occupation, and interests.
  Age was missing for 167 participants ($n=1{,}973$).
  All other panels include the full cohort ($N=2{,}140$).
  Participants could select multiple interests in (f).}
  \label{fig:s4-demographics}
\end{figure*}

Table~\ref{tab:s4-splits} reports cohort demographics and
split sizes. Participants reported a median of five interests,
most often gaming (59.1\%), music (51.4\%), and anime
(44.3\%) (\fref{fig:s4-demographics})~\citep{s4Kuper2023Leisure}.

The prediction file (Sec.~\ref{metadata} of the main paper) includes
all 2,140 participants. Age is missing for 181 participants,
including nine with all five fields missing.

\smallskip
\noindent\begin{minipage}{\columnwidth}
  \centering
  \captionof{table}{Cohort demographics (top) and prediction file
  statistics by split before imputation (bottom). Age is recorded
  for 1,973 participants in the cohort summary and 1,959 in the
  prediction file.}
  \label{tab:s4-splits}
  \footnotesize
  \setlength{\tabcolsep}{3pt}
  \renewcommand{\arraystretch}{1.03}
  \begin{tabularx}{\linewidth}{@{}Yrrr@{}}
    \toprule
    Characteristic & Count & Denominator & \% \\
    \midrule
    Male & 1,458 & 2,140 & 68.1 \\
    Female & 682 & 2,140 & 31.9 \\
    Bachelor's level & 1,929 & 2,140 & 90.1 \\
    Students & 2,001 & 2,140 & 93.5 \\
    Age recorded & 1,973 & 2,140 & 92.2 \\
    Age 18--23 years & 1,813 & 1,973 & 91.9 \\
    Age 30--72 years & 91 & 1,973 & 4.6 \\
    \midrule
    Prediction file & Train & Val. & Test \\
    \midrule
    Participants & 1,560 & 190 & 390 \\
    Age recorded & 1,427 & 173 & 359 \\
    Age 18--23 years & 1,295 & 158 & 336 \\
    Missing age & 133 & 17 & 31 \\
    All five fields missing & 8 & 0 & 1 \\
    \bottomrule
  \end{tabularx}
\end{minipage}\par

\subsection{Domain and Facet Distributions}
\label{sec:distributions}
\begin{figure*}[!tp]
  \centering
  \includegraphics[width=.86\textwidth]{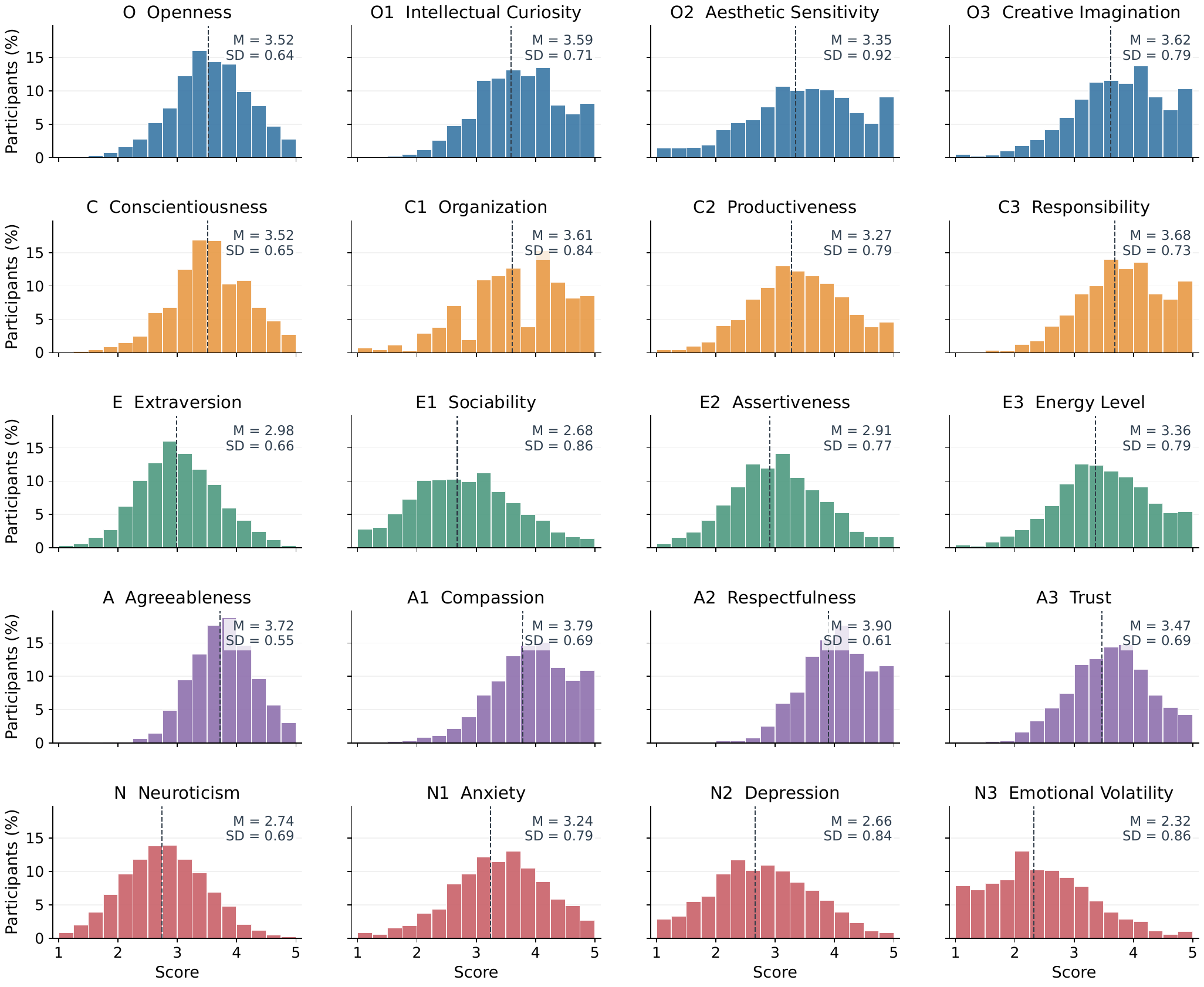}
  \caption{BFI-2 domains (left) and their three facets on the
  1--5 scale ($N=2{,}140$). Dashed lines mark sample means ($M$).
  SD denotes the sample standard deviation.}
  \label{fig:s4-distributions}
\end{figure*}

Mean BFI-2 scores ranged from 2.74 for Neuroticism to 3.72
for Agreeableness (\fref{fig:s4-distributions}). Facet means
varied most within Neuroticism.
Anxiety averaged 3.24, Depression 2.66, and Emotional
Volatility 2.32.
Each facet had a larger standard deviation than its
domain~\citep{soto2017bfi2,stewart2022finer}.
For Openness, the standard deviation was 0.64, compared with
0.71 for Intellectual Curiosity, 0.92 for Aesthetic
Sensitivity, and 0.79 for Creative Imagination.
\par

\begin{figure*}[!tp]
  \centering
  \includegraphics[width=\textwidth]{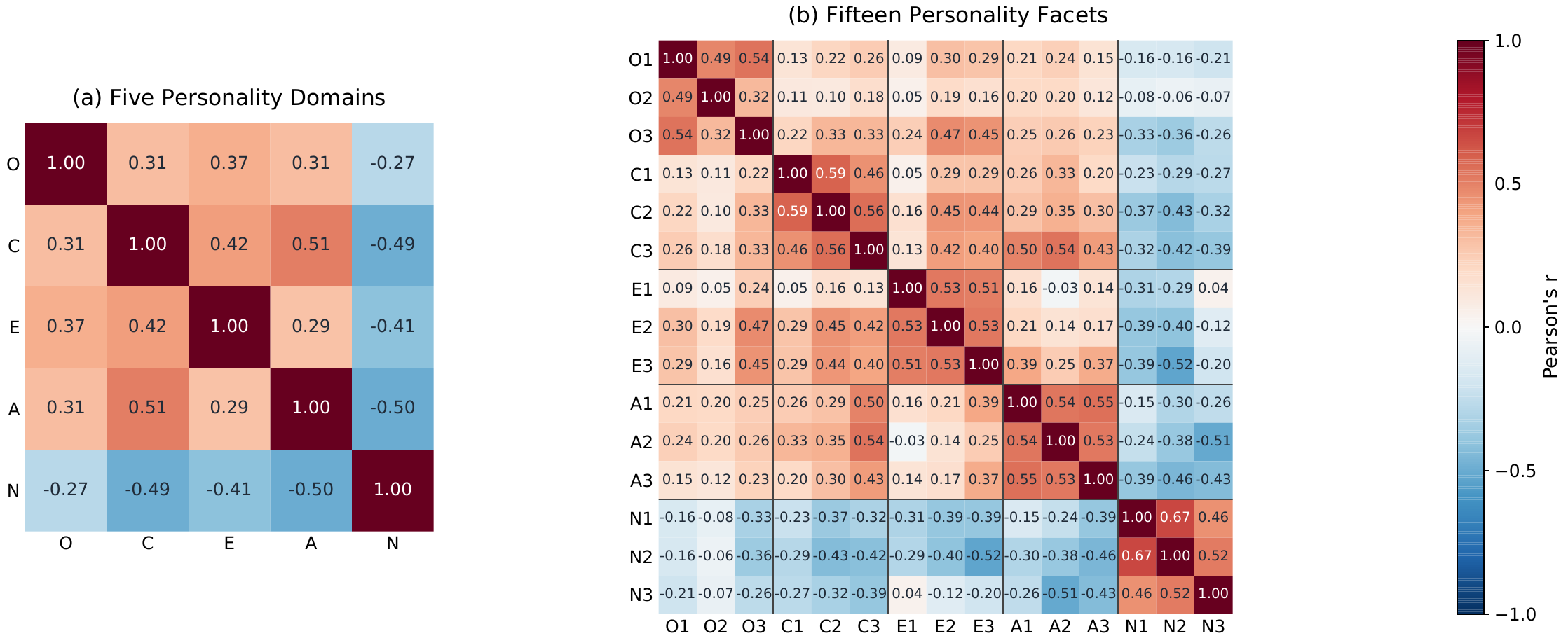}
  \caption{Pearson's $r$ among (a) the five BFI-2 domains
  and (b) the 15 facets ($N=2{,}140$). Lines in (b) group
  facets by domain. Facet codes follow \fref{fig:s4-distributions}.}
  \label{fig:s4-correlations}
\end{figure*}

\begin{figure*}[!tp]
  \centering
  \includegraphics[width=\textwidth]{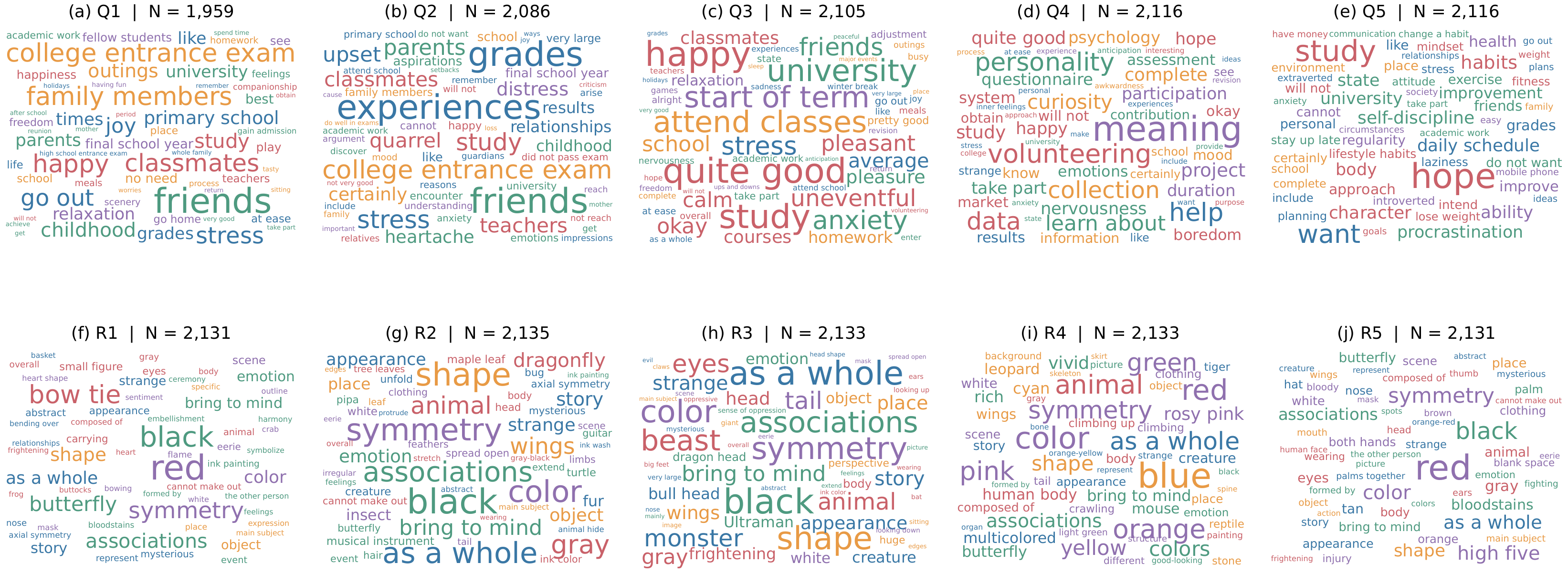}
  \caption{Self-Reflection (Q1--Q5) and Image Interpretation (R1--R5).
  Each panel shows 60 Chinese terms in translation. Font size scales
  with the square root of the participant count per term. $N$ counts
  non-empty transcripts.}
  \label{fig:s4-wordclouds}
\end{figure*}

\subsection{Correlations Among Personality Scores}
\label{sec:correlations}

All 2,140 participants had complete scores for the five
domains and 15 facets (\fref{fig:s4-correlations}), following the
hierarchical trait structure of the BFI-2~\citep{soto2017bfi2,zhang2022bfi2china}.
Conscientiousness and Agreeableness were the most strongly
correlated domains ($r=0.51$). Correlations of Neuroticism
with the other domains ranged from $r=-0.50$ for Agreeableness
to $r=-0.27$ for Openness.

Extraversion correlated with Neuroticism at $r=-0.41$.
Among their nine facet pairs, correlations ranged from
$-0.52$ for Energy Level and Depression to $0.04$ for
Sociability and Emotional Volatility.

\subsection{Language Use Across Tasks}
\label{sec:language}

Each spoken task comprises 10,700 recorded responses
(2,140 participants $\times$ five prompts). Of these,
10,382 (97.03\%) meet the quality criteria for Self-Reflection
and 10,633 (99.37\%) for Image Interpretation
(\tref{tab:s4-transcripts}). Median total response time per
participant is 2.87 minutes in M2 and 7.68 minutes in M3.

\smallskip
\noindent\begin{minipage}{\columnwidth}
  \centering
  \captionof{table}{Spoken responses and active recording time
  for Self-Reflection (M2) and Image Interpretation (M3),
  following Table~\ref{tab:dataset-statistics} of the main paper. Durations exclude
  instructions and preparation.}
  \label{tab:s4-transcripts}
  \small
  \setlength{\tabcolsep}{3pt}
  \renewcommand{\arraystretch}{1.10}
  \begin{tabularx}{\linewidth}{@{}Yrr@{}}
    \toprule
    Measure & M2 & M3 \\
    \midrule
    Recorded responses & 10,700 & 10,700 \\
    Usable responses & 10,382 & 10,633 \\
    Usable (\%) & 97.03 & 99.37 \\
    Median per participant (min) & 2.87 & 7.68 \\
    Total duration (h) & 109.90 & 279.30 \\
    \bottomrule
  \end{tabularx}
\end{minipage}\par
\medskip

The word clouds in \fref{fig:s4-wordclouds} use non-empty
transcripts, whereas \tref{tab:s4-transcripts} counts usable
recordings. We removed prompt words and selected fillers,
then counted each term once per participant per
prompt~\citep{koutsoumpis2022kernel}.

Friends and the college entrance exam came up in both
positive and negative memories (Q1 and Q2). Participants
discussed classes in Q3, volunteering and data collection
in Q4, and habits and self-discipline in Q5.

Descriptions of all five inkblots included references to
color, shape, and symmetry. Specific objects varied by image.
For example, participants used \emph{bow tie} and
\emph{butterfly} for R1 and \emph{beast} and \emph{monster}
for R3.

\section{Feature Extraction and Implementation Details}
\label{sec:supp_feature_implementation_v2}
\label{sec:supp_feature_implementation}

\subsection{Data split, targets, and evaluation}
The benchmark assigns 1,560 participants to training, 190 to validation,
and 390 to testing. All recordings from a participant remain in one split.
The number of participants with usable features can vary by
extractor within a split. The five targets are Openness (O), Conscientiousness
(C), Extraversion (E), Agreeableness (A), and Neuroticism (N). Openness
and Neuroticism correspond to Open-Mindedness and Negative Emotionality
in the BFI-2~\citep{soto2017bfi2}.

We estimate normalization statistics on the training set. We evaluate
all models on the original 1--5 scale, reversing target standardization
for models that predict standardized scores. We report Pearson's correlation coefficient ($r$)
per trait and its unweighted mean across traits. We also report macro
averages of the concordance correlation coefficient (CCC)~\citep{lawrence1989concordance}, mean squared
error (MSE), mean absolute error (MAE), and range-normalized accuracy,
expressed as a percentage,
\begin{equation}
 \mathrm{Acc.}\,(\%)=100\left(1-\frac{\mathrm{MAE}}{4}\right).
 \label{eq:s5_new_accuracy}
\end{equation}
We select hyperparameters and checkpoints on the validation set. The
trait-wise oracle in the main paper summarizes the highest observed test
correlations separately.

\subsection{Visual features for Video Viewing}
\label{sec:m1-visual}
Video Viewing (M1) provides one continuous recording per participant.
For ViT-B/16 (AugReg2)~\citep{s5ViT,s5AugReg}, we average 768-di\-mensional full-frame representations
sampled at approximately 1~fps. For MER-CLIP~\citep{liu2025merclip}, we average valid 512-dimensional
embeddings from 32 face-centered windows of 16 frames each. For FaceXFormer~\citep{narayan2024facexformer},
we average 40 facial-attribute probabilities over valid faces from 16 frames
sampled at the midpoints of equal time intervals.

MediaPipe Face Landmarker~\citep{s5MediaPipe,s5FaceLandmarker} provides 478 three-dimensional landmarks per
frame. After eye-axis alignment and normalization by inter-eye distance,
we compute six curves describing left and right eye opening, brow--eye
distance, and mouth-corner height. For each of the ten stimulus intervals,
we compute the median, standard deviation, and 90th-to-10th percentile
range of each curve. Averaging over valid intervals yields 18 features.

\noindent\textbf{Feature quality.}
In some M1 recordings, the extractor detects a face in too
few frames to yield usable participant-level features. We omit
these recordings only for the affected extractor (seven
participants for MER-CLIP and two for MediaPipe). All 2,140 participants have
usable ViT-B/16 and FaceXFormer features. We retain the original
split assignments and use ViT-B/16 across all three modules for
cross-task comparisons.

\subsection{Response features and input validity}
Module~2 (M2) contains five Self-Reflection prompts and Module~3 (M3)
contains five inkblots. Table~\ref{tab:s5_qr_extractors_v2} summarizes
feature extraction within each response. Pooled models average all
valid responses in the selected modules with equal weight per response
within each modality. An empty module has a masked zero representation
and contributes no response to the joint mean. We retain participants
for whom the required inputs can be formed.

\begin{table*}[!t]
\centering
\setlength{\abovecaptionskip}{4pt}
\setlength{\belowcaptionskip}{3pt}
\caption{Frozen encoders for M2 and M3. Dimensions refer to one response
before participant-level aggregation.}
\label{tab:s5_qr_extractors_v2}
\footnotesize
\setlength{\tabcolsep}{4pt}
\renewcommand{\arraystretch}{1.09}
\begin{tabular}{@{}>{\raggedright\arraybackslash}p{.325\linewidth}r>{\raggedright\arraybackslash}p{\dimexpr.675\linewidth-4\tabcolsep-3.1em\relax}@{}}
\toprule
Encoder & \makebox[3.1em][r]{Dim.} & Extraction and pooling \\
\midrule
\multicolumn{3}{@{}l}{\textit{Text}}\\
Chinese RoBERTa-wwm-ext Base~\citep{cui2021wwm}
& 768 & Sum of last four layers; 512-token windows with 128-token overlap;
mean over unique valid tokens \\
Chinese RoBERTa-wwm-ext Large~\citep{cui2021wwm}
& 1,024 & Same procedure as RoBERTa-wwm-ext Base \\
MacBERT Base~\citep{cui2020revisiting}
& 768 & Same procedure as RoBERTa-wwm-ext Base \\
BGE Large-zh-v1.5~\citep{bge_embedding}
& 1,024 & Sum of last four layers; overlapping 510-token windows; first
occurrence retained in overlaps; mean over unique valid tokens \\
Qwen3-Embedding-8B~\citep{zhang2025qwen3}
& 4,096 & Full answer; last valid token; $\ell_2$ normalization \\
\midrule
\multicolumn{3}{@{}l}{\textit{Audio}}\\
Whisper Base~\citep{radford2023robust}
& 512 & Mono 16-kHz audio; independent $\leq30$-s chunks; final encoder
layer; padded frames removed; frame-count-weighted mean \\
Whisper Large-v3~\citep{radford2023robust}
& 1,280 & Same Whisper extraction and valid-frame weighted mean \\
Chinese wav2vec 2.0 Base~\citep{baevski2020wav2vec}
& 768 & Mono 16-kHz audio; utterance normalization; independent $\leq10$-s
chunks; sum of last four layers; frame-count-weighted mean \\
Chinese wav2vec 2.0 Large~\citep{baevski2020wav2vec}
& 1,024 & Same wav2vec 2.0 extraction and weighted pooling \\
Chinese HuBERT Base~\citep{hsu2021hubert}
& 768 & Sum of last four layers over $\leq10$-s chunks; valid-frame weighted mean \\
\midrule
\multicolumn{3}{@{}l}{\textit{Video}}\\
ViT-B/16 (AugReg2)~\citep{s5ViT,s5AugReg}
& 768 & Full frames at approximately 1 fps; resize/center crop to
$224\times224$; temporal frame mean \\
CLAIP-Emo, visual branch~\citep{chen2026claip}
& 768 & 3.2-fps sampling; 16-frame windows; valid-window
duration-weighted mean \\
Qwen3-VL-Embedding-8B~\citep{li2026qwen3}
& 4,096 & 16-s windows at 1 fps, maximum side 336; equal mean over windows;
$\ell_2$ normalization \\
\bottomrule
\end{tabular}
\end{table*}

\paragraph{Validity masks.}
For text and audio, the unimodal comparison uses the MacBERT
response mask. For video, we check ViT-B/16 feature files
independently of the text mask. CLAIP-Emo and Qwen3-VL use
their own masks. We omit a response from pooling for a given
representation if its feature file is missing or its mask marks
it as invalid.

\paragraph{Encoder versions.}
Table~\ref{tab:s5_versions_v2} groups encoders by extraction environment.
The ViT-B/16 (AugReg2) checkpoint uses ImageNet-21K pretraining and
ImageNet-1K fine-tuning.
\begin{table*}[!t]
\centering
\setlength{\abovecaptionskip}{4pt}
\setlength{\belowcaptionskip}{3pt}
\caption{Software versions recorded for feature extraction. A dash
indicates that the extraction record does not specify a Transformers version.}
\label{tab:s5_versions_v2}
\small
\setlength{\tabcolsep}{4pt}
\renewcommand{\arraystretch}{1.15}
\begin{tabular*}{\linewidth}{@{\extracolsep{\fill}}>{\raggedright\arraybackslash}p{.53\linewidth}ll@{}}
\toprule
Encoders & PyTorch & Transformers\\
\midrule
MacBERT Base, RoBERTa-wwm-ext (Base and Large), BGE Large-zh-v1.5
& 2.3.0.post301 & 4.47.0.dev0\\
Qwen3-Embedding-8B, Qwen3-VL-Embedding-8B & 2.2.2 & 4.56.1\\
Whisper (Base and Large-v3), Chinese wav2vec 2.0 Base and Large,
Chinese HuBERT Base & 2.2.2 & ---\\
\bottomrule
\end{tabular*}
\end{table*}

\subsection{Unimodal regression}
\label{sec:unimodal-probe}
A single jointly trained MLP maps a standardized $D$-dimensional
participant vector $\mathbf{x}$ to five scores. The hidden layer has
256 units and dropout probability 0.30. The output is
\begin{equation}
 \widehat{\mathbf y}=1+4\,\sigma\!\left(
 W_2\,\mathrm{Dropout}\bigl(\mathrm{ReLU}(W_1\mathbf x+b_1)\bigr)+b_2
 \right).
\end{equation}
The sigmoid bounds each score to $[1,5]$. The loss uses predictions
and targets expressed in the same standardized coordinates with the
training mean and standard deviation of each trait,
\begin{equation}
 \mathcal{L}=0.5\,\mathrm{MSE}(\hat{\mathbf y}_z,\mathbf y_z)
 +0.5\,[1-\mathrm{CCC}_{\mathrm{macro}}
 (\hat{\mathbf y}_z,\mathbf y_z)],
 \label{eq:s5_joint_hybrid_loss}
\end{equation}
where macro CCC averages the five trait-wise coefficients.
For each candidate representation, we retain the checkpoint
with the highest validation macro CCC. Within each module and
modality, we then select the representation with the highest
mean Pearson's $r$ across the five traits on the validation set.

\subsection{Fusion on matched features}
For M2, M3, and M2+M3, we use MacBERT Base for text (T), Whisper Large-v3
for audio (A), and ViT-B/16 (AugReg2) for video (V). We standardize each
feature dimension using training participants only.

\paragraph{Concat-MLP.}
We concatenate the selected feature vectors directly. For all three modalities, the input has $768+1{,}280+768=2{,}816$ dimensions. Each of the
three hidden layers (1,024, 256, and 128 units) uses ReLU and dropout of
0.20. A final scalar logit $s$ gives the score $1+4\sigma(s)$, which we
standardize with training-set label statistics for the loss.

\paragraph{Token projection and gated fusion.}
Gated Fusion and both attention models project each standardized vector
$\mathbf{x}_m$ to a 64-dimensional token
$\mathbf{h}_m=\mathrm{Dropout}(\mathrm{ReLU}(W_m\mathbf{x}_m+b_m))$.
Gated Fusion uses a shared scorer
$s_m=\mathbf{w}_g^\top\mathbf{h}_m+b_g$ and forms a 64-dimensional weighted
sum $\sum_m\mathrm{softmax}(\mathbf{s})_m\mathbf{h}_m$.

\paragraph{Cross-attention.}
Both attention models add learned modality embeddings and use a
Transformer decoder~\citep{NIPS2017_atten} with two layers, four heads,
and a feed-forward width of 256. In Symmetric Multimodal
Cross-Attention, each modality queries the other two through a shared
decoder. Concatenating the three decoded states gives 192 dimensions.
In Text-Query Cross-Attention, the text token queries audio and video,
yielding a single 64-dimensional state.

The three token-based models use a 64-unit hidden layer, ReLU, dropout
of 0.40, and an unbounded linear output in standardized coordinates.
All four architectures train one model per trait and select the checkpoint with the
highest validation CCC for that trait. Each regressor minimizes
\begin{equation}
 \mathcal{L}=0.5\,\mathrm{MSE}(\hat y_z,y_z)
 +0.5\,[1-\mathrm{CCC}(\hat y_z,y_z)].
 \label{eq:hybrid_loss}
\end{equation}

\paragraph{Cross-task inputs.}
For M2+M3, we pool valid responses from both modules within each
modality. Only M2 and M3 contribute to the pooled response video.

\paragraph{Video-viewing reactions.}
We keep the 768-dimensional M1 visual vector separate from response
video. Appending it to the pooled M2+M3 features increases the input
width of Concat-MLP to 3,584. In symmetric cross-attention, the M1
projection forms a fourth token. Each token queries the other three,
and we concatenate the four decoded states into a 256-dimensional vector.
For M1 alone, the single visual token serves as both query and memory, so no
cross-modal interaction takes place.

\subsection{Alternative representations and response-level fusion}
\paragraph{Qwen3-CWP cross-attention.}
We combine 4,096-dimensional Qwen3 text and Qwen3-VL video embeddings
with 1,280-dimensional Whisper Large-v3 audio features. Chunk-wise projection~\citep{li2025traits} divides each modality vector into eight partitions.
Two-layer projectors map the partitions to outputs that concatenate into
one 128-dimensional token per modality. Cross-attention uses one decoder
layer, four heads, and dropout of 0.20.

\paragraph{Traits Run Deep AVT.}
We adapt the text-centric fusion network from \emph{Traits Run Deep}~\citep{li2025traits}
and use the same participant split as the other benchmark models.
We retain individual responses until the final pooling step. For each response, we standardize the three modality vectors
using statistics computed over valid training responses. We track
availability separately for text, audio, and video and require at least
one valid transcript per participant.

Each modality uses a two-layer chunk projector to produce 128 features.
Two four-head gated connectors combine text with audio and video
separately. Each connector normalizes query--context agreement across
heads. A branch contributes only when both inputs are valid. A masked
gate combines the two branches with the text residual. We add learned
question embeddings and apply masked attention pooling over responses.
Each trait has a separate regression head.

\paragraph{Qwen2.5-Omni.}
We extract a 2,048-dimensional representation from the final hidden
state of the last non-padding token of the frozen Qwen2.5-Omni-3B model~\citep{xu2025qwen25omni}.
We use the embedded audio track and sample video at 1~fps. We divide
each response into consecutive, non-overlapping windows of at most
10~s and average window vectors within each response. We then average
valid responses within the selected modules.

The selected MLP has a 32-unit ReLU hidden layer, dropout of 0.50,
and five bounded outputs using $1+4\sigma(\cdot)$. We train with
Eq.~\eqref{eq:s5_joint_hybrid_loss} and select the configuration by
validation macro CCC.

All-Mean Ridge fits a ridge regressor~\citep{s5Ridge} to the pooled 2,048-dimensional features. We compare
training-set standardization and mean centering, and search
$\alpha\in\{10^2,10^3,10^4,10^5,10^6\}$. Validation macro CCC
selects $\alpha=10^3$ for the joint AVT configuration. The fit is
deterministic. One training participant lacks cached features, leaving
1,559/190/390 participants for this Ridge experiment.

\subsection{Metadata baselines}
We use age at collection, gender, education, occupation, and hobbies.
We derive age from the collection and birth dates and treat values
outside 10--80 years as missing. We exclude names, identifiers, raw birth
dates, questionnaire responses, trait scores, collection batches, and
file paths from the predictors.

\paragraph{Text profiles.}
We use the following Chinese template to encode participant
profiles, with its English translation provided below.

\begin{quote}
\small
\raggedright
\begin{CJK*}{UTF8}{gbsn}
该受试者在采集时为[年龄]岁，性别为[性别]，\\
教育程度为[教育]，职业为[职业]，\\
爱好包括[爱好列表]。
\par\end{CJK*}

\smallskip

\textit{The participant was [age] years old at data
collection. Their gender is [gender], their education
level is [education], their occupation is [occupation],
and their hobbies include [list of hobbies].}
\end{quote}

We omit clauses with missing values and order hobbies
by their frequency in the training set.
If all fields are missing, we use the following sentence.

\begin{quote}
\small
\raggedright
\begin{CJK*}{UTF8}{gbsn}
该受试者的人口学信息缺失。
\par\end{CJK*}

\smallskip

\textit{The participant's demographic information
is missing.}
\end{quote}
\paragraph{Ridge regression.}
The structured representation contains age, a missing-age indicator,
one-hot encodings of gender, education, and occupation, multi-hot hobby
indicators, and a hobby count. We impute missing ages with the training
median, assign missing categories a separate level, and group occupations
observed fewer than five times in training under \emph{other}.
For each representation and trait, we fit Ridge with a double-precision
SVD solver. We select $\alpha$ by maximizing validation CCC over 25
logarithmically spaced values from $10^{-2}$ to $10^4$.

\paragraph{CatBoost.}
We use age, gender, education, occupation, hobby count, and binary hobby
indicators. CatBoost~\citep{prokhorenkova2018catboost} handles missing numerical ages natively. Missing
categorical values receive a dedicated token. We train five regressors
with RMSE loss and select the number of trees from 1 to 3,000 by
validation CCC for each trait. All vocabularies, imputation statistics,
category maps, and scalers use only the 1,560 training participants.
We clip metadata Ridge and CatBoost predictions to $[1,5]$ for evaluation.

\subsection{Implementation}
We use AdamW~\citep{loshchilov2019decoupled} for the neural models listed below. LR and WD denote
learning rate and weight decay. The Epochs column gives the maximum
number of training epochs. Patience counts consecutive epochs without
improvement in validation CCC.
We select checkpoints using either the mean CCC across the five traits
(Macro) or the CCC of each trait separately (Per trait), as described in Section~\ref{sec:implementation} of the main paper.

\begin{center}
\scriptsize
\setlength{\tabcolsep}{2pt}
\begin{adjustbox}{max width=\linewidth}
\begin{tabular}{@{}lcccccl@{}}
\toprule
Model & LR & WD & Batch & Epochs & Patience & Selection\\
\midrule
Unimodal MLP & $10^{-3}$ & $10^{-4}$ & 64 & 200 & 20 & Macro\\
Concat-MLP & $10^{-3}$ & $10^{-4}$ & 64 & 200 & 20 & Per trait\\
\shortstack[l]{Gated Fusion and both\\attention models$^{*}$} & $3\times10^{-4}$ & $10^{-3}$ & 128 & 200 & 10 & Per trait\\
Traits Run Deep AVT & $3\times10^{-4}$ & $10^{-4}$ & 64 & 200 & 20 & Per trait\\
Qwen2.5-Omni MLP & $3\times10^{-4}$ & $10^{-1}$ & 64 & 250 & 25 & Macro\\
\bottomrule
\end{tabular}
\end{adjustbox}
\par\smallskip
\raggedright $^{*}$Text-Query and Symmetric Multimodal Cross-Attention on matched features.
\end{center}

The main training environment uses PyTorch 2.2.2, scikit-learn 1.3.0,
NumPy 1.26.4, and NVIDIA RTX 4090 GPUs.

\section{Additional Experimental Results}
\label{sec:supp_additional_results}

\setlength{\dbltextfloatsep}{11pt plus 2pt minus 2pt}
\setlength{\dblfloatsep}{9pt plus 2pt minus 2pt}
\begin{table*}[!p]
\noindent\begin{minipage}{\textwidth}
\centering
\footnotesize
\setlength{\abovecaptionskip}{4pt}
\setlength{\belowcaptionskip}{4pt}
\captionof{table}{Unimodal test results by module and modality. O, C, E, A, and N
report Pearson's $r$ for each trait. The other columns give macro
averages. Boldface marks the highest test mean $r$ in each block.
We select features by mean $r$ on the validation set.}
\label{tab:supp_unimodal_full}
\setlength{\tabcolsep}{2.4pt}
\renewcommand{\arraystretch}{0.99}
\begin{tabular*}{\linewidth}{@{\extracolsep{\fill}}l*{10}{r}@{}}
\toprule
Encoder & O & C & E & A & N & Mean $r$ & CCC & MSE & MAE & Acc. (\%) \\
\midrule
\multicolumn{11}{@{}l}{\textbf{M1\enspace Video}} \\
ViT-B/16 (AugReg2) & 0.102 & 0.0166 & 0.0531 & $-0.0434$ & 0.0704 & 0.0396 & 0.0327 & 0.463 & 0.539 & 86.5 \\
MER-CLIP & 0.0813 & 0.0463 & 0.0700 & $-0.0343$ & 0.0591 & \textbf{0.0445} & 0.0365 & 0.451 & 0.531 & 86.7 \\
FaceXFormer & $-0.0320$ & 0.0665 & 0.0389 & 0.0140 & 0.0693 & 0.0314 & 0.00820 & 0.416 & 0.513 & 87.2 \\
MediaPipe Face Landmarker & $-0.0161$ & 0.0483 & 0.0225 & $-0.00310$ & 0.0120 & 0.0127 & 0.00520 & 0.429 & 0.519 & 87.0 \\
\midrule[.25pt]
\multicolumn{11}{@{}l}{\textbf{M2\enspace Text}} \\
RoBERTa-wwm-ext Base & 0.142 & 0.146 & 0.212 & 0.0748 & 0.245 & 0.164 & 0.148 & 0.421 & 0.515 & 87.1 \\
RoBERTa-wwm-ext Large & 0.141 & 0.159 & 0.203 & 0.0987 & 0.206 & 0.161 & 0.147 & 0.431 & 0.522 & 87.0 \\
MacBERT Base & 0.162 & 0.208 & 0.224 & 0.125 & 0.252 & \textbf{0.194} & 0.166 & 0.389 & 0.493 & 87.7 \\
BGE Large-zh-v1.5 & 0.152 & 0.132 & 0.206 & 0.0836 & 0.163 & 0.147 & 0.131 & 0.431 & 0.519 & 87.0 \\
Qwen3-Embedding-8B & 0.134 & 0.195 & 0.154 & 0.0897 & 0.226 & 0.160 & 0.149 & 0.435 & 0.527 & 86.8 \\
\midrule[.25pt]
\multicolumn{11}{@{}l}{\textbf{M2\enspace Audio}} \\
Whisper Base & 0.105 & 0.0659 & 0.161 & $-0.0247$ & 0.115 & 0.0843 & 0.0729 & 0.443 & 0.526 & 86.9 \\
Whisper Large-v3 & 0.134 & 0.128 & 0.270 & $-0.00130$ & 0.169 & \textbf{0.140} & 0.125 & 0.440 & 0.523 & 86.9 \\
Chinese wav2vec 2.0 Base & 0.0948 & 0.111 & 0.161 & 0.0375 & 0.0700 & 0.0948 & 0.0830 & 0.439 & 0.525 & 86.9 \\
Chinese wav2vec 2.0 Large & 0.0708 & 0.0672 & 0.140 & 0.0177 & 0.0466 & 0.0684 & 0.0641 & 0.496 & 0.562 & 86.0 \\
Chinese HuBERT Base & 0.113 & 0.144 & 0.229 & 0.0814 & 0.0988 & 0.133 & 0.123 & 0.446 & 0.532 & 86.7 \\
\midrule[.25pt]
\multicolumn{11}{@{}l}{\textbf{M2\enspace Video}} \\
ViT-B/16 (AugReg2) & 0.114 & 0.0999 & 0.0523 & $-0.00370$ & 0.101 & 0.0726 & 0.0559 & 0.408 & 0.507 & 87.3 \\
CLAIP-Emo (visual branch) & 0.0512 & 0.103 & 0.0125 & $-0.0109$ & 0.101 & 0.0513 & 0.0397 & 0.439 & 0.527 & 86.8 \\
Qwen3-VL-Embedding-8B & 0.00480 & 0.0675 & 0.0867 & 0.0721 & 0.146 & \textbf{0.0755} & 0.0711 & 0.517 & 0.566 & 85.9 \\
\midrule[.25pt]
\multicolumn{11}{@{}l}{\textbf{M3\enspace Text}} \\
RoBERTa-wwm-ext Base & 0.206 & 0.137 & 0.198 & 0.0226 & 0.0900 & 0.131 & 0.121 & 0.457 & 0.537 & 86.6 \\
RoBERTa-wwm-ext Large & 0.243 & 0.158 & 0.199 & 0.0236 & 0.0757 & 0.140 & 0.131 & 0.458 & 0.536 & 86.6 \\
MacBERT Base & 0.246 & 0.161 & 0.165 & 0.0570 & 0.0949 & \textbf{0.145} & 0.135 & 0.449 & 0.535 & 86.6 \\
BGE Large-zh-v1.5 & 0.211 & 0.114 & 0.157 & 0.0656 & 0.0728 & 0.124 & 0.112 & 0.457 & 0.537 & 86.6 \\
Qwen3-Embedding-8B & 0.232 & 0.0545 & 0.113 & $-0.0146$ & 0.0201 & 0.0810 & 0.0746 & 0.475 & 0.550 & 86.3 \\
\midrule[.25pt]
\multicolumn{11}{@{}l}{\textbf{M3\enspace Audio}} \\
Whisper Base & 0.184 & 0.167 & 0.291 & 0.0321 & 0.127 & 0.160 & 0.134 & 0.388 & 0.493 & 87.7 \\
Whisper Large-v3 & 0.258 & 0.193 & 0.277 & 0.0780 & 0.0906 & \textbf{0.179} & 0.168 & 0.438 & 0.524 & 86.9 \\
Chinese wav2vec 2.0 Base & 0.171 & 0.130 & 0.235 & $-0.00480$ & 0.0550 & 0.117 & 0.102 & 0.427 & 0.518 & 87.0 \\
Chinese wav2vec 2.0 Large & 0.145 & 0.104 & 0.222 & $-0.000400$ & 0.0205 & 0.0981 & 0.0922 & 0.477 & 0.547 & 86.3 \\
Chinese HuBERT Base & 0.222 & 0.161 & 0.260 & 0.0581 & 0.0333 & 0.147 & 0.130 & 0.418 & 0.513 & 87.2 \\
\midrule[.25pt]
\multicolumn{11}{@{}l}{\textbf{M3\enspace Video}} \\
ViT-B/16 (AugReg2) & 0.152 & 0.0783 & 0.0443 & $-0.0230$ & 0.107 & \textbf{0.0716} & 0.0548 & 0.406 & 0.507 & 87.3 \\
CLAIP-Emo (visual branch) & 0.0566 & 0.0422 & 0.0751 & $-0.0452$ & 0.0552 & 0.0368 & 0.0327 & 0.475 & 0.547 & 86.3 \\
Qwen3-VL-Embedding-8B & 0.0438 & 0.0669 & 0.102 & $-0.00590$ & 0.0982 & 0.0610 & 0.0566 & 0.506 & 0.562 & 86.0 \\
\bottomrule
\end{tabular*}\par

\vspace{4pt}
\begin{minipage}{\linewidth}
\footnotesize\raggedright
\textit{M1 video features.} We omit seven recordings for MER-CLIP and two for MediaPipe because too few frames yield valid face detections.\par
\smallskip
\textit{Participants (train/validation/test).}\enspace
ViT-B/16 and FaceXFormer (1,560/190/390),\enspace
MER-CLIP (1,554/189/390),\enspace MediaPipe (1,559/190/389).
\end{minipage}
\end{minipage}\par
\vspace{8pt}
\noindent\begin{minipage}{\textwidth}
\centering
\captionof{table}{Validation ($n=190$) and test ($n=390$) results for matched
fusion runs. $\Delta$ is test minus validation using the displayed scores.
Boldface marks the best setting for each method, metric, and split.}
\label{tab:main_qr_val}
\footnotesize
\setlength{\tabcolsep}{4pt}
\renewcommand{\arraystretch}{1.02}
\begin{tabular*}{\textwidth}{@{\extracolsep{\fill}}llrrrrrr@{}}
\toprule
 & & \multicolumn{3}{c}{Mean Pearson's $r$}
   & \multicolumn{3}{c}{Macro CCC} \\
\cmidrule(lr){3-5}\cmidrule(l){6-8}
Method & Setting & Val. & Test & $\Delta$ & Val. & Test & $\Delta$ \\
\midrule
\multirow{3}{*}{Concat-MLP} & M2 & 0.145 & 0.223 & $+0.078$ & 0.117 & 0.198 & $+0.081$ \\
  & M3 & 0.185 & 0.155 & $-0.030$ & 0.149 & 0.135 & $-0.014$ \\
  & M2+M3 & \textbf{0.189} & \textbf{0.236} & $+0.047$ & \textbf{0.153} & \textbf{0.212} & $+0.059$ \\
\midrule[0.25pt]
\multirow{3}{*}{Gated Fusion} & M2 & 0.165 & 0.238 & $+0.073$ & 0.129 & 0.208 & $+0.079$ \\
  & M3 & 0.197 & 0.193 & $-0.004$ & 0.145 & 0.154 & $+0.009$ \\
  & M2+M3 & \textbf{0.216} & \textbf{0.252} & $+0.036$ & \textbf{0.168} & \textbf{0.222} & $+0.054$ \\
\midrule[0.25pt]
\multirow{3}{*}{Text-Query Cross-Attention} & M2 & 0.184 & 0.245 & $+0.061$ & 0.170 & 0.239 & $+0.069$ \\
  & M3 & 0.225 & 0.216 & $-0.009$ & 0.203 & 0.205 & $+0.002$ \\
  & M2+M3 & \textbf{0.277} & \textbf{0.291} & $+0.014$ & \textbf{0.265} & \textbf{0.285} & $+0.020$ \\
\midrule[0.25pt]
\multirow{3}{*}{\shortstack[l]{Symmetric Multimodal\\Cross-Attention}} & M2 & 0.222 & 0.278 & $+0.056$ & 0.203 & 0.269 & $+0.066$ \\
  & M3 & 0.261 & 0.227 & $-0.034$ & 0.241 & 0.218 & $-0.023$ \\
  & M2+M3 & \textbf{0.272} & \textbf{0.298} & $+0.026$ & \textbf{0.256} & \textbf{0.289} & $+0.033$ \\
\bottomrule
\end{tabular*}
\end{minipage}\par
\end{table*}

\begin{table*}[!t]
\noindent\begin{minipage}{\textwidth}
\centering
\footnotesize
\setlength{\abovecaptionskip}{4pt}
\setlength{\belowcaptionskip}{4pt}
\captionof{table}{Multimodal test performance for M2, M3, and M2+M3.
O/C/E/A/N report Pearson's $r$ for each trait. Boldface marks the
highest mean $r$ across input settings for each method.}
\label{tab:supp_architecture_full}
\setlength{\tabcolsep}{2.15pt}
\renewcommand{\arraystretch}{1.135}
\begin{tabular*}{\linewidth}{@{\extracolsep{\fill}}ll*{10}{r}@{}}
\toprule
Method & Input & O & C & E & A & N & Mean $r$ & CCC & MSE & MAE & Acc. (\%) \\
\midrule
\multicolumn{12}{@{}l}{\textit{Matched features}} \\
\multirow{3}{*}{Concat-MLP} & M2 & 0.190 & 0.182 & 0.293 & 0.148 & 0.302 & 0.223 & 0.198 & 0.402 & 0.503 & 87.4 \\
 & M3 & 0.244 & 0.142 & 0.293 & $-0.009$ & 0.108 & 0.155 & 0.135 & 0.420 & 0.517 & 87.1 \\
 & M2+M3 & 0.258 & 0.173 & 0.355 & 0.116 & 0.279 & \textbf{0.236} & 0.212 & 0.393 & 0.498 & 87.5 \\
\addlinespace[4pt]
\multirow{3}{*}{Gated Fusion} & M2 & 0.227 & 0.265 & 0.298 & 0.135 & 0.266 & 0.238 & 0.208 & 0.373 & 0.484 & 87.9 \\
 & M3 & 0.239 & 0.194 & 0.293 & 0.0792 & 0.162 & 0.193 & 0.154 & 0.371 & 0.480 & 88.0 \\
 & M2+M3 & 0.259 & 0.278 & 0.349 & 0.105 & 0.267 & \textbf{0.252} & 0.222 & 0.364 & 0.481 & 88.0 \\
\addlinespace[4pt]
\multirow{3}{*}{\shortstack[l]{Text-Query\\Cross-Attention}} & M2 & 0.184 & 0.245 & 0.314 & 0.174 & 0.306 & 0.245 & 0.239 & 0.446 & 0.530 & 86.7 \\
 & M3 & 0.276 & 0.198 & 0.359 & 0.115 & 0.134 & 0.216 & 0.205 & 0.434 & 0.527 & 86.8 \\
 & M2+M3 & 0.300 & 0.303 & 0.369 & 0.192 & 0.292 & \textbf{0.291} & 0.285 & 0.426 & 0.521 & 87.0 \\
\addlinespace[4pt]
\multirow{3}{*}{\shortstack[l]{Symmetric Multimodal\\Cross-Attention}} & M2 & 0.216 & 0.296 & 0.350 & 0.207 & 0.319 & 0.278 & 0.269 & 0.424 & 0.513 & 87.2 \\
 & M3 & 0.227 & 0.210 & 0.363 & 0.179 & 0.155 & 0.227 & 0.218 & 0.441 & 0.530 & 86.8 \\
 & M2+M3 & 0.269 & 0.307 & 0.398 & 0.217 & 0.299 & \textbf{0.298} & 0.289 & 0.418 & 0.518 & 87.1 \\
\midrule
\multicolumn{12}{@{}l}{\textit{Alternative representations or response aggregation}} \\
\multirow{3}{*}{Traits Run Deep AVT} & M2 & 0.207 & 0.203 & 0.251 & 0.188 & 0.276 & 0.225 & 0.204 & 0.422 & 0.512 & 87.2 \\
 & M3 & 0.227 & 0.136 & 0.287 & 0.0401 & 0.145 & 0.167 & 0.156 & 0.448 & 0.532 & 86.7 \\
 & M2+M3 & 0.242 & 0.191 & 0.271 & 0.147 & 0.284 & \textbf{0.227} & 0.210 & 0.444 & 0.527 & 86.83 \\
\addlinespace[4pt]
\multirow{3}{*}{\shortstack[l]{Qwen3-CWP\\Cross-Attention}} & M2 & 0.0902 & 0.155 & 0.263 & 0.134 & 0.202 & 0.169 & 0.0539 & 0.340 & 0.460 & 88.5 \\
 & M3 & 0.103 & 0.129 & 0.189 & 0.0946 & 0.173 & 0.138 & 0.0427 & 0.344 & 0.463 & 88.4 \\
 & M2+M3 & 0.0981 & 0.170 & 0.238 & 0.105 & 0.244 & \textbf{0.171} & 0.0545 & 0.340 & 0.462 & 88.4 \\
\addlinespace[4pt]
\multirow{3}{*}{Qwen2.5-Omni MLP} & M2 & 0.224 & 0.203 & 0.284 & 0.186 & 0.330 & 0.246 & 0.193 & 0.349 & 0.469 & 88.3 \\
 & M3 & 0.223 & 0.210 & 0.293 & 0.138 & 0.179 & 0.209 & 0.129 & 0.339 & 0.462 & 88.4 \\
 & M2+M3 & 0.269 & 0.240 & 0.354 & 0.147 & 0.308 & \textbf{0.264} & 0.198 & 0.335 & 0.458 & 88.5 \\
\addlinespace[4pt]
\multirow{3}{*}{\shortstack[l]{Qwen2.5-Omni\\All-Mean Ridge}} & M2 & 0.180 & 0.227 & 0.276 & 0.157 & 0.296 & 0.227 & 0.194 & 0.367 & 0.484 & 87.9 \\
 & M3 & 0.212 & 0.177 & 0.280 & 0.123 & 0.198 & 0.198 & 0.111 & 0.338 & 0.462 & 88.5 \\
 & M2+M3 & 0.300 & 0.266 & 0.399 & 0.201 & 0.341 & \textbf{0.301} & 0.171 & 0.315 & 0.446 & 88.9 \\
\bottomrule
\end{tabular*}
\end{minipage}\par
\vspace{10pt}
\noindent\begin{minipage}{\textwidth}
\centering
\footnotesize
\setlength{\abovecaptionskip}{4pt}
\setlength{\belowcaptionskip}{4pt}
\captionof{table}{Test results for seven task combinations using Concat-MLP.}
\label{tab:supp_task_ablation}
\setlength{\tabcolsep}{2.75pt}
\renewcommand{\arraystretch}{1.16}
\begin{tabular*}{\linewidth}{@{\extracolsep{\fill}}l*{10}{r}@{}}
\toprule
Modules & O & C & E & A & N & Mean $r$ & CCC & MSE & MAE & Acc. (\%) \\
\midrule
M1 & 0.0652 & 0.0103 & 0.0704 & 0.0164 & 0.0429 & 0.0410 & 0.0371 & 0.4802 & 0.5506 & 86.24 \\
M2 & 0.1900 & 0.1824 & 0.2930 & 0.1481 & 0.3024 & 0.2232 & 0.1977 & 0.4025 & 0.5027 & 87.43 \\
M3 & 0.2436 & 0.1422 & 0.2929 & $-0.0091$ & 0.1076 & 0.1554 & 0.1349 & 0.4199 & 0.5166 & 87.09 \\
M1+M2 & 0.1856 & 0.1570 & 0.2809 & 0.1452 & 0.2458 & 0.2029 & 0.1812 & 0.4103 & 0.5058 & 87.36 \\
M1+M3 & 0.2315 & 0.0886 & 0.3036 & 0.0006 & 0.1317 & 0.1512 & 0.1367 & 0.4287 & 0.5201 & 87.00 \\
M2+M3 & 0.2579 & 0.1735 & 0.3547 & 0.1159 & 0.2792 & 0.2362 & 0.2118 & 0.3928 & 0.4985 & 87.54 \\
M1+M2+M3 & 0.2239 & 0.1882 & 0.3301 & 0.0744 & 0.2619 & 0.2157 & 0.1983 & 0.4059 & 0.5070 & 87.32 \\
\bottomrule
\end{tabular*}
\end{minipage}\par
\end{table*}

\subsection{Unimodal representation comparison}
Using the same MLP probe (\sref{sec:unimodal-probe}), we select
each module's encoder for each modality by the highest validation
mean $r$~\citep{s6Cawley2010Selection}. \tref{tab:supp_unimodal_full} reports test results.

MER-CLIP~\citep{liu2025merclip} has the highest test mean $r$ in M1 ($0.0445$).
In self-reflection (M2) and image interpretation (M3),
MacBERT Base leads the text encoders
and Whisper Large-v3 leads the audio encoders. The highest
visual mean $r$ comes from Qwen3-VL-Embedding-8B~\citep{li2026qwen3} in M2
($0.0755$) and ViT-B/16 in M3 ($0.0716$).

\subsection{Validation and test performance}
\label{sec:val_test_fusion}

The four architectures share frozen MacBERT Base~\citep{cui2020revisiting},
Whisper Large-v3~\citep{radford2023robust}, and ViT-B/16 (AugReg2)~\citep{s5ViT,s5AugReg}
features. We select each trait's checkpoint by validation CCC~\citep{lawrence1989concordance}.

M2+M3 leads on both splits for all four architectures
(\tref{tab:main_qr_val}), with test scores exceeding validation
scores by $0.014$--$0.047$ in mean $r$ and $0.020$--$0.059$ in macro
CCC. Test mean $r$ is also higher for M2 alone but lower for M3 alone.

\begin{samepage}
Of those with recorded ages in the prediction file
(\tref{tab:s4-splits}), 8.7\% of validation participants and 6.4\%
of test participants fall outside the predominant 18--23 age range.
Since participants choose which experiences to recount in M2,
correlations may be more sensitive to the mix of personal narratives
in the smaller validation sample ($n=190$ vs.\ $390$).
\par\end{samepage}

\subsection{Multimodal fusion across the two spoken tasks}
Table~\ref{tab:supp_architecture_full} compares Self-Reflection (M2),
Image Interpretation (M3), and their combination. The first four methods use the same
encoders. The two attention models differ in the direction of
cross-modal attention~\citep{tsai2019multimodal}. Text-Query uses only
text as the query, whereas the symmetric model uses each modality
in turn. The remaining methods include an adaptation
of \emph{Traits Run Deep}~\citep{li2025traits}, a variant with
Qwen3 embeddings~\citep{zhang2025qwen3,li2026qwen3}, and two
regressors on Qwen2.5-Omni features~\citep{xu2025qwen25omni}.

All eight methods achieve a higher mean $r$ with M2+M3 than
with either task alone. Among the four matched-feature models,
the largest increase over the stronger single task occurs for
Text-Query Cross-Attention ($0.245$ to $0.291$). Symmetric Multimodal
Cross-Attention achieves the highest CCC ($0.289$) and the highest
mean $r$ among these four models ($0.298$).

Among the other methods, Qwen2.5-Omni All-Mean Ridge reaches the highest
mean $r$ ($0.301$) and the lowest MSE ($0.315$) and MAE ($0.446$)
with M2+M3. Its CCC falls from $0.194$ for M2 to $0.171$ for M2+M3.
Adding M3 to M2 raises mean $r$ by $0.002$ for both Qwen3-CWP
($0.169$ to $0.171$) and Traits Run Deep AVT ($0.225$ to $0.227$).
For Traits Run Deep AVT, CCC also rises from $0.204$ to $0.210$.

\paragraph{Adding Video Viewing.}
In the task comparison in Table~\ref{tab:watch_fusion_ca_mlp} of the main paper, adding M1 to
M2+M3 lowers mean $r$ from $0.236$ to $0.216$ for Concat-MLP and from
$0.298$ to $0.257$ for symmetric multimodal cross-attention.
CCC also decreases in both models.

\begin{table*}[!t]
\noindent\begin{minipage}{\textwidth}
\centering
\footnotesize
\setlength{\abovecaptionskip}{4pt}
\setlength{\belowcaptionskip}{4pt}
\captionof{table}{Test results for seven modality combinations on M2+M3. T, A, and V denote transcripts, audio, and response video.}
\label{tab:supp_modality_ablation}
\setlength{\tabcolsep}{2.75pt}
\renewcommand{\arraystretch}{1.16}
\begin{tabular*}{\linewidth}{@{\extracolsep{\fill}}l*{10}{r}@{}}
\toprule
Inputs & O & C & E & A & N & Mean $r$ & CCC & MSE & MAE & Acc. (\%) \\
\midrule
T & 0.2592 & 0.2103 & 0.2736 & 0.1288 & 0.2247 & 0.2193 & 0.2005 & 0.4211 & 0.5136 & 87.16 \\
A & 0.1690 & 0.1522 & 0.2666 & 0.1058 & 0.1753 & 0.1738 & 0.1435 & 0.4128 & 0.5088 & 87.28 \\
V & 0.0939 & 0.0592 & 0.0632 & 0.0387 & 0.1061 & 0.0722 & 0.0581 & 0.4256 & 0.5135 & 87.16 \\
T+A & 0.2701 & 0.1794 & 0.3627 & 0.1022 & 0.2616 & 0.2352 & 0.2100 & 0.3995 & 0.5036 & 87.41 \\
T+V & 0.2451 & 0.2187 & 0.2579 & 0.1018 & 0.2385 & 0.2124 & 0.1947 & 0.4137 & 0.5155 & 87.11 \\
A+V & 0.1887 & 0.1261 & 0.2705 & 0.0637 & 0.1696 & 0.1637 & 0.1425 & 0.4270 & 0.5179 & 87.05 \\
T+A+V & 0.2579 & 0.1735 & 0.3547 & 0.1159 & 0.2792 & 0.2362 & 0.2118 & 0.3928 & 0.4985 & 87.54 \\
\bottomrule
\end{tabular*}
\end{minipage}\par
\vspace{10pt}
\noindent\begin{minipage}{\textwidth}
\centering
\footnotesize
\setlength{\abovecaptionskip}{4pt}
\setlength{\belowcaptionskip}{4pt}
\captionof{table}{Mean paired changes in test Pearson's $r$.
Each row adds one input to the baseline in the first column.}
\label{tab:supp_paired_gains}
\setlength{\tabcolsep}{6pt}
\renewcommand{\arraystretch}{1.24}
\begin{tabular*}{\linewidth}{@{\extracolsep{\fill}}ll*{6}{r}@{}}
\toprule
Baseline & Add & O & C & E & A & N & Macro \\
\midrule
M2+M3 & M1 & $-0.0340$ & $0.0147$ & $-0.0246$ & $-0.0415$ & $-0.0173$ & $-0.0205$ \\
M3 & M2 & $0.0143$ & $0.0313$ & $0.0619$ & $0.1250$ & $0.1716$ & $0.0808$ \\
M2 & M3 & $0.0679$ & $-0.0089$ & $0.0618$ & $-0.0322$ & $-0.0233$ & $0.0130$ \\
M2 & M1 & $-0.0044$ & $-0.0254$ & $-0.0121$ & $-0.0029$ & $-0.0566$ & $-0.0202$ \\
M3 & M1 & $-0.0121$ & $-0.0536$ & $0.0107$ & $0.0097$ & $0.0241$ & $-0.0042$ \\
\midrule
A+V & T & $0.0693$ & $0.0473$ & $0.0842$ & $0.0522$ & $0.1096$ & $0.0725$ \\
T+V & A & $0.0128$ & $-0.0453$ & $0.0968$ & $0.0141$ & $0.0407$ & $0.0238$ \\
T+A & V & $-0.0122$ & $-0.0060$ & $-0.0079$ & $0.0137$ & $0.0176$ & $0.0010$ \\
\bottomrule
\end{tabular*}
\end{minipage}\par
\end{table*}

\subsection{Task and modality ablations}
Tables~\ref{tab:supp_task_ablation} and~\ref{tab:supp_modality_ablation}
report the results in Fig.~\ref{fig:trait_specific} of the main paper. In MuPTA, the
effect of speech type on personality prediction varies by
modality~\citep{ryumina2023mupta}. We use Concat-MLP to examine
task and modality combinations separately. M1 contributes only
video recorded during viewing.

\paragraph{Paired changes.}
Table~\ref{tab:supp_paired_gains} reports the change in Pearson's $r$
when we add one input to each baseline. We subtract the baseline
correlation from the new correlation for each trait and average
the five differences in the macro column.

Adding M2 to M3 yields the largest mean gain across tasks
($\Delta r=0.0808$). Adding text to audio and video improves the mean
correlation for every trait. Adding audio to text and video yields its
largest gain for Extraversion ($\Delta r=0.0968$). Adding response video
to text and audio changes mean $r$ by $0.0010$ across traits.

\subsection{Auxiliary supervision and facet-level results}
We use Symmetric Multimodal Cross-Attention on M2+M3 with MacBERT Base, Whisper
Large-v3, and ViT-B/16. The control and auxiliary models use the same
encoders and participant-disjoint split. We use multitask learning~\citep{s6Caruana1997MTL}
to predict each parent domain jointly with its three BFI-2
facets~\citep{soto2017bfi2}. We select checkpoints by validation
CCC for the parent domain.

The 64-dimensional model uses equal weights for MSE and $1-\mathrm{CCC}$ in each loss, with
\begin{equation}
 \mathcal L_{\mathrm{total}}=\mathcal L_{\mathrm{parent}}
 +\lambda_f\mathcal L_{\mathrm{facet}}.
\end{equation}
After five warm-up epochs, the facet weight increases linearly over ten
epochs to $\lambda_f=0.20$. The selected configuration assigns zero
weight to the consistency loss.

\medskip
\noindent\begin{minipage}{\columnwidth}
\centering
\footnotesize
\setlength{\abovecaptionskip}{4pt}
\setlength{\belowcaptionskip}{6pt}
\captionof{table}{Mean parent-domain scores with and without auxiliary supervision.
The last row shows changes relative to the control, with range-normalized accuracy changes
in percentage points.}
\label{tab:supp_facet_auxiliary}
\setlength{\tabcolsep}{2.5pt}
\renewcommand{\arraystretch}{1.36}
\begin{tabular*}{\linewidth}{@{\extracolsep{\fill}}lrrrrr@{}}
\toprule
Model & Mean $r$ & CCC & MSE & MAE & Acc. (\%) \\
\midrule
Control & $0.2814$ & $0.2777$ & $0.4471$ & $0.5351$ & $86.62$ \\
With facets & $0.2856$ & $0.2816$ & $0.4391$ & $0.5315$ & $86.71$ \\
Change & $+0.0042$ & $+0.0040$ & $-0.0079$ & $-0.0036$ & $+0.09$ \\
\bottomrule
\end{tabular*}
\end{minipage}\par
\medskip
\noindent Auxiliary supervision increases mean domain $r$ from $0.2814$ to
$0.2856$ (Table~\ref{tab:supp_facet_auxiliary}). The largest change
occurs for Extraversion ($+0.0235$). The changes for Openness,
Conscientiousness, Agreeableness, and Neuroticism are $-0.0070$,
$-0.0004$, $+0.0054$, and $-0.0003$, respectively.

\medskip
\noindent\begin{minipage}{\columnwidth}
\centering
\footnotesize
\setlength{\abovecaptionskip}{4pt}
\setlength{\belowcaptionskip}{6pt}
\captionof{table}{Facet and parent-domain test correlations for the models in
Fig.~\ref{fig:15-facet-level} of the main paper ($n=390$). The final column gives the difference
between the mean facet correlation and its parent-domain correlation.}
\label{tab:supp_15_facets}
\setlength{\tabcolsep}{1.9pt}
\renewcommand{\arraystretch}{1.24}
\begin{adjustbox}{max width=\linewidth}
\begin{tabular}{@{}llrrr@{}}
\toprule
Domain & Facet & Facet $r$ & Parent $r$ & $\Delta r$ \\
\midrule
\multirow{3}{*}{Openness}
& Intellectual Curiosity & $0.2341$ & 0.3012 & $-0.0671$ \\
& Aesthetic Sensitivity & $0.2833$ & 0.3012 & $-0.0178$ \\
& Creative Imagination & $0.1677$ & 0.3012 & $-0.1335$ \\
\midrule
\multirow{3}{*}{Conscientiousness}
& Organization & $0.1912$ & 0.3004 & $-0.1092$ \\
& Productiveness & $0.2457$ & 0.3004 & $-0.0548$ \\
& Responsibility & $0.2754$ & 0.3004 & $-0.0250$ \\
\midrule
\multirow{3}{*}{Extraversion}
& Sociability & $0.2998$ & 0.3744 & $-0.0746$ \\
& Assertiveness & $0.2750$ & 0.3744 & $-0.0995$ \\
& Energy Level & $0.3149$ & 0.3744 & $-0.0595$ \\
\midrule
\multirow{3}{*}{Agreeableness}
& Compassion & $0.1058$ & 0.1543 & $-0.0485$ \\
& Respectfulness & $0.0830$ & 0.1543 & $-0.0713$ \\
& Trust & $0.1476$ & 0.1543 & $-0.0067$ \\
\midrule
\multirow{3}{*}{Neuroticism}
& Anxiety & $0.2225$ & 0.2977 & $-0.0752$ \\
& Depression & $0.2637$ & 0.2977 & $-0.0340$ \\
& Emotional Volatility & $0.2366$ & 0.2977 & $-0.0611$ \\
\midrule
\multicolumn{2}{@{}l}{Macro average} & 0.2231 & 0.2856 & --- \\
\bottomrule
\end{tabular}
\end{adjustbox}
\end{minipage}\par
\medskip
\noindent All 15 facets have lower mean correlations than their corresponding
domains (Table~\ref{tab:supp_15_facets}). Openness shows the widest
spread, from $0.1677$ for Creative Imagination to $0.2833$ for Aesthetic
Sensitivity. Energy Level ($0.3149$) and Sociability ($0.2998$) rank
highest across facets. Respectfulness has the lowest mean ($0.0830$).

\section{Ethics and Data Access}
\label{sec:supp_ethics_access}

\subsection{Ethics Approval and Informed Consent}
The Biomedical Ethics Committee of Hefei University of Technology
approved the study protocol on 11~October~2024
(approval no.\ HFUT20241014001). Participants gave informed consent
before data collection. We recorded facial video during all three tasks and speech during
Self-Reflection and Image Interpretation. Participants then completed
the BFI-2 questionnaire and a demographic and interest profile.

\subsection{Privacy Protection and Data Processing}
We use participant codes to link recordings, transcripts, and BFI-2
scores across tasks. Prompt identifiers and timestamps align each
spoken response with its audio, video, and transcript. We generate
transcripts with FunASR and manually check a sample for recognition
errors. Even with coded identifiers, faces and voices can reveal a participant's
identity. Transcripts of Self-Reflection responses may also reveal
personal details about participants or others. To prevent visual
re-identification in published materials, we pixelate all faces in the
illustrative frames shown in \fref{fig:recording-environments}.

\subsection{Data Availability and Access Procedure}
We plan to release visual features extracted from facial recordings
publicly and update them periodically. We also plan to release baseline
code, experimental configurations, and evaluation scripts.

Access to raw data, including audio and video recordings, will be
restricted to research institutions whose applications are approved
and that sign a data privacy agreement. These institutions may use
the data solely for research. We will publish application instructions
and access conditions for the resources in \tref{tab:supp_resource_access}
in the project repository at\par
\noindent\url{https://github.com/MSA-LMC/CampusTraits-2K}.

\medskip
\noindent\begin{minipage}{\linewidth}
\centering
\captionof{table}{CampusTraits-2K resources and planned access arrangements.
Section numbers prefixed with S refer to this supplement.}
\label{tab:supp_resource_access}
\fontsize{8.5}{10.2}\selectfont
\setlength{\tabcolsep}{4pt}
\renewcommand{\arraystretch}{1.05}
\begin{tabular}{@{}>{\raggedright\arraybackslash}p{0.30\linewidth}
                   >{\raggedright\arraybackslash}p{0.29\linewidth}
                   >{\raggedright\arraybackslash}p{\dimexpr0.41\linewidth-4\tabcolsep\relax}@{}}
\toprule
Resource & Documentation & Planned repository information \\
\midrule
Dataset documentation & Secs.~3 and~S5 & Dataset versions and updates \\
Participant splits & Sec.~S5.1 & Access to split assignments \\
Extracted features & Secs.~S5.2 and~S5.3 & Public facial features and updates \\
BFI-2 scores & Sec.~3.4 and Fig.~3 & Access to individual scores \\
Participant metadata & Secs.~3.5 and~S5.7 & Available fields and access conditions \\
Transcripts & Sec.~3.2 & Conditions for access to response text \\
Raw audio and video & Secs.~3.2 and~3.3 & Institutional application procedure \\
Training and evaluation code & Secs.~S5 and~S6 & Code availability and licensing \\
\bottomrule
\end{tabular}
\end{minipage}\par

\subsection{Licensing and Responsible Use}
We will publish licensing terms for the data and code, including
conditions on reuse and redistribution, in the project repository.
Third-party software and pretrained models retain
their original licenses. CampusTraits-2K supports research on how
elicitation tasks and response modalities affect the prediction of
self-reported personality. The benchmark evaluates agreement with
\mbox{BFI-2} scores and does not establish the validity of model predictions
for clinical assessment, hiring, or admissions.

\phantomsection
\pdfbookmark[0]{References}{combinedreferences}
\setlength{\bibsep}{0.32em}


\begin{thebibliography}{}
\renewcommand{\doi}[1]{\url{https://doi.org/#1}}
\bibcommenthead

\bibitem [\protect \citeauthoryear {%
Ashton%
\ \BBA {} Lee%
}{%
Ashton%
\ \BBA {} Lee%
}{%
{\protect \APACyear {2025}}%
}]{%
ashton2025self}
\APACinsertmetastar {%
ashton2025self}%
\begin{APACrefauthors}%
Ashton, M.C.%
\BCBT {}\ \BBA {} Lee, K.%
\end{APACrefauthors}%
\unskip\
\newblock
\APACrefYearMonthDay{2025}{}{}.
\newblock
{\BBOQ}\APACrefatitle {Self- and Observer Reports of Personality} {Self- and
  observer reports of personality}.{\BBCQ}
\newblock
\APACjournalVolNumPages{Annual Review of Psychology}{76}{}{771--795}.
\newblock
\begin{APACrefDOI} \doi{10.1146/annurev-psych-020124-115044} \end{APACrefDOI}
\newblock

\newblock

\PrintBackRefs{\CurrentBib}

\bibitem [\protect \citeauthoryear {%
Baevski%
, Zhou%
, Mohamed%
\BCBL {}\ \BBA {} Auli%
}{%
Baevski%
\ \protect \BOthers {.}}{%
{\protect \APACyear {2020}}%
}]{%
baevski2020wav2vec}
\APACinsertmetastar {%
baevski2020wav2vec}%
\begin{APACrefauthors}%
Baevski, A.%
, Zhou, Y.%
, Mohamed, A.%
\BCBL {}\ \BBA {} Auli, M.%
\end{APACrefauthors}%
\unskip\
\newblock
\APACrefYearMonthDay{2020}{}{}.
\newblock
{\BBOQ}\APACrefatitle {wav2vec 2.0: A framework for self-supervised learning of
  speech representations} {wav2vec 2.0: A framework for self-supervised
  learning of speech representations}.{\BBCQ}
\newblock
\APACjournalVolNumPages{Advances in Neural Information Processing
  Systems}{33}{}{12449--12460}.
\newblock

\newblock

\PrintBackRefs{\CurrentBib}

\bibitem [\protect \citeauthoryear {%
Bellemare-Pepin%
\ \protect \BOthers {.}}{%
Bellemare-Pepin%
\ \protect \BOthers {.}}{%
{\protect \APACyear {2022}}%
}]{%
bellemarepepin2022pareidolia}
\APACinsertmetastar {%
bellemarepepin2022pareidolia}%
\begin{APACrefauthors}%
Bellemare-Pepin, A.%
, Harel, Y.%
, O'Byrne, J.%
, Mageau, G.A.%
, Dietrich, A.%
\BCBL {}\ \BBA {} Jerbi, K.%
\end{APACrefauthors}%
\unskip\
\newblock
\APACrefYearMonthDay{2022}{}{}.
\newblock
{\BBOQ}\APACrefatitle {Processing Visual Ambiguity in Fractal Patterns:
  Pareidolia as a Sign of Creativity} {Processing visual ambiguity in fractal
  patterns: Pareidolia as a sign of creativity}.{\BBCQ}
\newblock
\APACjournalVolNumPages{iScience}{25}{10}{105103}.
\newblock
\begin{APACrefDOI} \doi{10.1016/j.isci.2022.105103} \end{APACrefDOI}
\newblock

\newblock

\PrintBackRefs{\CurrentBib}

\bibitem [\protect \citeauthoryear {%
Bellemare-Pepin%
\ \BBA {} Jerbi%
}{%
Bellemare-Pepin%
\ \BBA {} Jerbi%
}{%
{\protect \APACyear {2025}}%
}]{%
bellemarepepin2025divergent}
\APACinsertmetastar {%
bellemarepepin2025divergent}%
\begin{APACrefauthors}%
Bellemare-Pepin, A.%
\BCBT {}\ \BBA {} Jerbi, K.%
\end{APACrefauthors}%
\unskip\
\newblock
\APACrefYearMonthDay{2025}{}{}.
\newblock
{\BBOQ}\APACrefatitle {Divergent Perception: Framing Creative Cognition Through
  the Lens of Sensory Flexibility} {Divergent perception: Framing creative
  cognition through the lens of sensory flexibility}.{\BBCQ}
\newblock
\APACjournalVolNumPages{The Journal of Creative Behavior}{59}{3}{e1525}.
\newblock
\begin{APACrefDOI} \doi{10.1002/jocb.1525} \end{APACrefDOI}
\newblock

\newblock

\PrintBackRefs{\CurrentBib}

\bibitem [\protect \citeauthoryear {%
Biel%
, Aran%
\BCBL {}\ \BBA {} Gatica-Perez%
}{%
Biel%
\ \protect \BOthers {.}}{%
{\protect \APACyear {2011}}%
}]{%
biel2011you}
\APACinsertmetastar {%
biel2011you}%
\begin{APACrefauthors}%
Biel, J\BHBI I.%
, Aran, O.%
\BCBL {}\ \BBA {} Gatica-Perez, D.%
\end{APACrefauthors}%
\unskip\
\newblock
\APACrefYearMonthDay{2011}{}{}.
\newblock
{\BBOQ}\APACrefatitle {You are known by how you vlog: Personality impressions
  and nonverbal behavior in youtube} {You are known by how you vlog:
  Personality impressions and nonverbal behavior in youtube}.{\BBCQ}
\newblock
 \APACrefbtitle {Proceedings of the International AAAI Conference on Web and
  Social Media} {Proceedings of the international aaai conference on web and
  social media}\ (\BVOL~5, \BPGS\ 446--449).
\newblock
\begin{APACrefDOI} \doi{10.1609/icwsm.v5i1.14160} \end{APACrefDOI}
\PrintBackRefs{\CurrentBib}

\bibitem [\protect \citeauthoryear {%
Caruana%
}{%
Caruana%
}{%
{\protect \APACyear {1997}}%
}]{%
s6Caruana1997MTL}
\APACinsertmetastar {%
s6Caruana1997MTL}%
\begin{APACrefauthors}%
Caruana, R.%
\end{APACrefauthors}%
\unskip\
\newblock
\APACrefYearMonthDay{1997}{}{}.
\newblock
{\BBOQ}\APACrefatitle {{Multitask Learning}} {{Multitask Learning}}.{\BBCQ}
\newblock
\APACjournalVolNumPages{Machine Learning}{28}{1}{41--75}.
\newblock
\begin{APACrefDOI} \doi{10.1023/A:1007379606734} \end{APACrefDOI}
\newblock
\begin{APACrefURL} \url{https://doi.org/10.1023/A:1007379606734}
  \end{APACrefURL}
\newblock

\newblock

\PrintBackRefs{\CurrentBib}

\bibitem [\protect \citeauthoryear {%
Cawley%
\ \BBA {} Talbot%
}{%
Cawley%
\ \BBA {} Talbot%
}{%
{\protect \APACyear {2010}}%
}]{%
s6Cawley2010Selection}
\APACinsertmetastar {%
s6Cawley2010Selection}%
\begin{APACrefauthors}%
Cawley, G.C.%
\BCBT {}\ \BBA {} Talbot, N.L.C.%
\end{APACrefauthors}%
\unskip\
\newblock
\APACrefYearMonthDay{2010}{}{}.
\newblock
{\BBOQ}\APACrefatitle {{On Over-fitting in Model Selection and Subsequent
  Selection Bias in Performance Evaluation}} {{On Over-fitting in Model
  Selection and Subsequent Selection Bias in Performance Evaluation}}.{\BBCQ}
\newblock
\APACjournalVolNumPages{Journal of Machine Learning
  Research}{11}{70}{2079--2107}.
\newblock
\begin{APACrefURL} \url{https://www.jmlr.org/papers/v11/cawley10a.html}
  \end{APACrefURL}
\newblock

\newblock

\PrintBackRefs{\CurrentBib}

\bibitem [\protect \citeauthoryear {%
Chen%
, Li%
, Hu%
, Hu%
\BCBL {}\ \BBA {} Hong%
}{%
Chen%
\ \protect \BOthers {.}}{%
{\protect \APACyear {2026}}%
}]{%
chen2026claip}
\APACinsertmetastar {%
chen2026claip}%
\begin{APACrefauthors}%
Chen, Y.%
, Li, J.%
, Hu, J.%
, Hu, Z.%
\BCBL {}\ \BBA {} Hong, R.%
\end{APACrefauthors}%
\unskip\
\newblock
\APACrefYearMonthDay{2026}{}{}.
\newblock
{\BBOQ}\APACrefatitle {{CLAIP-Emo}: Parameter-Efficient Adaptation of
  Language-Supervised Models for In-the-Wild Audiovisual Emotion Recognition}
  {{CLAIP-Emo}: Parameter-efficient adaptation of language-supervised models
  for in-the-wild audiovisual emotion recognition}.{\BBCQ}
\newblock
\APACjournalVolNumPages{IEEE Signal Processing Letters}{}{}{}.
\newblock
\begin{APACrefDOI} \doi{10.1109/lsp.2026.3713124} \end{APACrefDOI}
\newblock

\newblock

\PrintBackRefs{\CurrentBib}

\bibitem [\protect \citeauthoryear {%
Chou%
\ \protect \BOthers {.}}{%
Chou%
\ \protect \BOthers {.}}{%
{\protect \APACyear {2026}}%
}]{%
chou2026lifenarratives}
\APACinsertmetastar {%
chou2026lifenarratives}%
\begin{APACrefauthors}%
Chou, E.%
, Dittmer, N.I.%
, Westberg, D.W.%
, Udochi, A.L.%
, Rogers, M.A.%
, Holtzman, N.S.%
, Syed, M.%
\BCBL {}\ \BBA {} DeYoung, C.G.%
\end{APACrefauthors}%
\unskip\
\newblock
\APACrefYearMonthDay{2026}{}{}.
\newblock
{\BBOQ}\APACrefatitle {Life Narratives and the Ten Aspects of the {Big Five}
  Across Open-Ended and Targeted Prompts} {Life narratives and the ten aspects
  of the {Big Five} across open-ended and targeted prompts}.{\BBCQ}
\newblock
\APACjournalVolNumPages{Journal of Personality}{}{}{}.
\newblock
\begin{APACrefDOI} \doi{10.1111/jopy.70080} \end{APACrefDOI}
\newblock
\APACrefnote{Advance online publication}
\newblock

\newblock

\PrintBackRefs{\CurrentBib}

\bibitem [\protect \citeauthoryear {%
Cronbach%
}{%
Cronbach%
}{%
{\protect \APACyear {1951}}%
}]{%
s3Cronbach1951Alpha}
\APACinsertmetastar {%
s3Cronbach1951Alpha}%
\begin{APACrefauthors}%
Cronbach, L.J.%
\end{APACrefauthors}%
\unskip\
\newblock
\APACrefYearMonthDay{1951}{}{}.
\newblock
{\BBOQ}\APACrefatitle {{Coefficient Alpha and the Internal Structure of Tests}}
  {{Coefficient Alpha and the Internal Structure of Tests}}.{\BBCQ}
\newblock
\APACjournalVolNumPages{Psychometrika}{16}{3}{297--334}.
\newblock
\begin{APACrefDOI} \doi{10.1007/BF02310555} \end{APACrefDOI}
\newblock

\newblock

\PrintBackRefs{\CurrentBib}

\bibitem [\protect \citeauthoryear {%
F\BHBI Q.~Cui%
\ \protect \BOthers {.}}{%
F\BHBI Q.~Cui%
\ \protect \BOthers {.}}{%
{\protect \APACyear {2026}}%
}]{%
cui2026persomoni}
\APACinsertmetastar {%
cui2026persomoni}%
\begin{APACrefauthors}%
Cui, F\BHBI Q.%
, Huang, J.%
, Zhao, S.%
, Li, K.%
, Liu, Z.%
, Li, M.%
, Jia, Z.%
, Guo, D.%
\BCBL {}\ \BBA {} Wang, M.%
\end{APACrefauthors}%
\unskip\
\newblock
\APACrefYearMonthDay{2026}{}{}.
\newblock
{\BBOQ}\APACrefatitle {{PersoMoni}: A Comprehensive Video-Based Benchmark
  Dataset for Fine-Grained Personality Assessment With 15 Trait Dimensions}
  {{PersoMoni}: A comprehensive video-based benchmark dataset for fine-grained
  personality assessment with 15 trait dimensions}.{\BBCQ}
\newblock
\APACjournalVolNumPages{IEEE Transactions on Affective
  Computing}{17}{3}{2579--2593}.
\newblock
\begin{APACrefDOI} \doi{10.1109/taffc.2026.3698795} \end{APACrefDOI}
\newblock

\newblock

\PrintBackRefs{\CurrentBib}

\bibitem [\protect \citeauthoryear {%
Y.~Cui%
\ \protect \BOthers {.}}{%
Y.~Cui%
\ \protect \BOthers {.}}{%
{\protect \APACyear {2020}}%
}]{%
cui2020revisiting}
\APACinsertmetastar {%
cui2020revisiting}%
\begin{APACrefauthors}%
Cui, Y.%
, Che, W.%
, Liu, T.%
, Qin, B.%
, Wang, S.%
\BCBL {}\ \BBA {} Hu, G.%
\end{APACrefauthors}%
\unskip\
\newblock
\APACrefYearMonthDay{2020}{}{}.
\newblock
{\BBOQ}\APACrefatitle {Revisiting pre-trained models for {Chinese} natural
  language processing} {Revisiting pre-trained models for {Chinese} natural
  language processing}.{\BBCQ}
\newblock
 \APACrefbtitle {Findings of the Association for Computational Linguistics:
  EMNLP 2020} {Findings of the association for computational linguistics: Emnlp
  2020}\ (\BPGS\ 657--668).
\newblock
\begin{APACrefDOI} \doi{10.18653/v1/2020.findings-emnlp.58} \end{APACrefDOI}
\PrintBackRefs{\CurrentBib}

\bibitem [\protect \citeauthoryear {%
Y.~Cui%
, Che%
, Liu%
, Qin%
\BCBL {}\ \BBA {} Yang%
}{%
Y.~Cui%
\ \protect \BOthers {.}}{%
{\protect \APACyear {2021}}%
}]{%
cui2021wwm}
\APACinsertmetastar {%
cui2021wwm}%
\begin{APACrefauthors}%
Cui, Y.%
, Che, W.%
, Liu, T.%
, Qin, B.%
\BCBL {}\ \BBA {} Yang, Z.%
\end{APACrefauthors}%
\unskip\
\newblock
\APACrefYearMonthDay{2021}{}{}.
\newblock
{\BBOQ}\APACrefatitle {Pre-training with whole word masking for {Chinese BERT}}
  {Pre-training with whole word masking for {Chinese BERT}}.{\BBCQ}
\newblock
\APACjournalVolNumPages{IEEE/ACM Transactions on Audio, Speech, and Language
  Processing}{29}{}{3504--3514}.
\newblock
\begin{APACrefDOI} \doi{10.1109/taslp.2021.3124365} \end{APACrefDOI}
\newblock

\newblock

\PrintBackRefs{\CurrentBib}

\bibitem [\protect \citeauthoryear {%
Dosovitskiy%
\ \protect \BOthers {.}}{%
Dosovitskiy%
\ \protect \BOthers {.}}{%
{\protect \APACyear {2020}}%
}]{%
dosovitskiy2020image}
\APACinsertmetastar {%
dosovitskiy2020image}%
\begin{APACrefauthors}%
Dosovitskiy, A.%
, Beyer, L.%
, Kolesnikov, A.%
, Weissenborn, D.%
, Zhai, X.%
, Unterthiner, T.%
, Dehghani, M.%
, Minderer, M.%
, Heigold, G.%
, Gelly, S.%
\BCBL {}\ \BOthersPeriod {.}\end{APACrefauthors}%
\unskip\
\newblock
\APACrefYearMonthDay{2020}{}{}.
\newblock
{\BBOQ}\APACrefatitle {An image is worth 16x16 words: Transformers for image
  recognition at scale} {An image is worth 16x16 words: Transformers for image
  recognition at scale}.{\BBCQ}
\newblock
\APACjournalVolNumPages{arXiv preprint arXiv:2010.11929}{}{}{}.
\newblock
\begin{APACrefDOI} \doi{10.48550/arXiv.2010.11929} \end{APACrefDOI}
\newblock

\newblock

\PrintBackRefs{\CurrentBib}

\bibitem [\protect \citeauthoryear {%
Dosovitskiy%
\ \protect \BOthers {.}}{%
Dosovitskiy%
\ \protect \BOthers {.}}{%
{\protect \APACyear {2021}}%
}]{%
s5ViT}
\APACinsertmetastar {%
s5ViT}%
\begin{APACrefauthors}%
Dosovitskiy, A.%
, Beyer, L.%
, Kolesnikov, A.%
, Weissenborn, D.%
, Zhai, X.%
, Unterthiner, T.%
, Dehghani, M.%
, Minderer, M.%
, Heigold, G.%
, Gelly, S.%
, Uszkoreit, J.%
\BCBL {}\ \BBA {} Houlsby, N.%
\end{APACrefauthors}%
\unskip\
\newblock
\APACrefYearMonthDay{2021}{}{}.
\newblock
{\BBOQ}\APACrefatitle {{An Image is Worth 16x16 Words: Transformers for Image
  Recognition at Scale}} {{An Image is Worth 16x16 Words: Transformers for
  Image Recognition at Scale}}.{\BBCQ}
\newblock
 \APACrefbtitle {International Conference on Learning Representations.}
  {International conference on learning representations.}
\newblock
\begin{APACrefURL} \url{https://openreview.net/forum?id=YicbFdNTTy}
  \end{APACrefURL}
\PrintBackRefs{\CurrentBib}

\bibitem [\protect \citeauthoryear {%
Gao%
\ \protect \BOthers {.}}{%
Gao%
\ \protect \BOthers {.}}{%
{\protect \APACyear {2023}}%
}]{%
gao2023funasr}
\APACinsertmetastar {%
gao2023funasr}%
\begin{APACrefauthors}%
Gao, Z.%
, Li, Z.%
, Wang, J.%
, Luo, H.%
, Shi, X.%
, Chen, M.%
, Li, Y.%
, Zuo, L.%
, Du, Z.%
\BCBL {}\ \BBA {} Zhang, S.%
\end{APACrefauthors}%
\unskip\
\newblock
\APACrefYearMonthDay{2023}{}{}.
\newblock
{\BBOQ}\APACrefatitle {{FunASR}: A Fundamental End-to-End Speech Recognition
  Toolkit} {{FunASR}: A fundamental end-to-end speech recognition
  toolkit}.{\BBCQ}
\newblock
 \APACrefbtitle {Interspeech 2023} {Interspeech 2023}\ (\BPGS\ 1593--1597).
\newblock
\begin{APACrefDOI} \doi{10.21437/Interspeech.2023-1428} \end{APACrefDOI}
\PrintBackRefs{\CurrentBib}

\bibitem [\protect \citeauthoryear {%
Gebru%
\ \protect \BOthers {.}}{%
Gebru%
\ \protect \BOthers {.}}{%
{\protect \APACyear {2021}}%
}]{%
s3Gebru2021Datasheets}
\APACinsertmetastar {%
s3Gebru2021Datasheets}%
\begin{APACrefauthors}%
Gebru, T.%
, Morgenstern, J.%
, Vecchione, B.%
, Vaughan, J.W.%
, Wallach, H.%
, {Daum{\'e} III}, H.%
\BCBL {}\ \BBA {} Crawford, K.%
\end{APACrefauthors}%
\unskip\
\newblock
\APACrefYearMonthDay{2021}{}{}.
\newblock
{\BBOQ}\APACrefatitle {{Datasheets for Datasets}} {{Datasheets for
  Datasets}}.{\BBCQ}
\newblock
\APACjournalVolNumPages{Communications of the ACM}{64}{12}{86--92}.
\newblock
\begin{APACrefDOI} \doi{10.1145/3458723} \end{APACrefDOI}
\newblock

\newblock

\PrintBackRefs{\CurrentBib}

\bibitem [\protect \citeauthoryear {%
Gloor%
\ \protect \BOthers {.}}{%
Gloor%
\ \protect \BOthers {.}}{%
{\protect \APACyear {2021}}%
}]{%
gloor2021your}
\APACinsertmetastar {%
gloor2021your}%
\begin{APACrefauthors}%
Gloor, P.A.%
, Fronzetti~Colladon, A.%
, Altuntas, E.%
, Cetinkaya, C.%
, Kaiser, M.F.%
, Ripperger, L.%
\BCBL {}\ \BBA {} Schaefer, T.%
\end{APACrefauthors}%
\unskip\
\newblock
\APACrefYearMonthDay{2021}{}{}.
\newblock
{\BBOQ}\APACrefatitle {Your face mirrors your deepest beliefs—predicting
  personality and morals through facial emotion recognition} {Your face mirrors
  your deepest beliefs—predicting personality and morals through facial
  emotion recognition}.{\BBCQ}
\newblock
\APACjournalVolNumPages{Future Internet}{14}{1}{5}.
\newblock
\begin{APACrefDOI} \doi{10.3390/fi14010005} \end{APACrefDOI}
\newblock

\newblock

\PrintBackRefs{\CurrentBib}

\bibitem [\protect \citeauthoryear {%
{Google AI Edge}%
}{%
{Google AI Edge}%
}{%
{\protect \APACyear {{\protect \bibnodate {}}}}%
}]{%
s5FaceLandmarker}
\APACinsertmetastar {%
s5FaceLandmarker}%
\begin{APACrefauthors}%
{Google AI Edge}%
\end{APACrefauthors}%
\unskip\
\newblock
\APACrefYearMonthDay{{\protect \bibnodate {}}}{}{}.
\newblock
\APACrefbtitle {{MediaPipe Face Landmarker}.} {{MediaPipe Face Landmarker}.}
\newblock
\APAChowpublished
  {\url{https://ai.google.dev/edge/mediapipe/solutions/vision/face_landmarker}}.
\newblock
\APACrefnote{Accessed 14 December 2026}
\PrintBackRefs{\CurrentBib}

\bibitem [\protect \citeauthoryear {%
Gross%
\ \BBA {} Levenson%
}{%
Gross%
\ \BBA {} Levenson%
}{%
{\protect \APACyear {1995}}%
}]{%
gross1995emotion}
\APACinsertmetastar {%
gross1995emotion}%
\begin{APACrefauthors}%
Gross, J.J.%
\BCBT {}\ \BBA {} Levenson, R.W.%
\end{APACrefauthors}%
\unskip\
\newblock
\APACrefYearMonthDay{1995}{}{}.
\newblock
{\BBOQ}\APACrefatitle {Emotion Elicitation Using Films} {Emotion elicitation
  using films}.{\BBCQ}
\newblock
\APACjournalVolNumPages{Cognition and Emotion}{9}{1}{87--108}.
\newblock
\begin{APACrefDOI} \doi{10.1080/02699939508408966} \end{APACrefDOI}
\newblock

\newblock

\PrintBackRefs{\CurrentBib}

\bibitem [\protect \citeauthoryear {%
G{\"u}{\c{c}}l{\"u}t{\"u}rk%
, G{\"u}{\c{c}}l{\"u}%
, van Gerven%
\BCBL {}\ \BBA {} van Lier%
}{%
G{\"u}{\c{c}}l{\"u}t{\"u}rk%
\ \protect \BOthers {.}}{%
{\protect \APACyear {2016}}%
}]{%
guccluturk2016deep}
\APACinsertmetastar {%
guccluturk2016deep}%
\begin{APACrefauthors}%
G{\"u}{\c{c}}l{\"u}t{\"u}rk, Y.%
, G{\"u}{\c{c}}l{\"u}, U.%
, van Gerven, M.A.%
\BCBL {}\ \BBA {} van Lier, R.%
\end{APACrefauthors}%
\unskip\
\newblock
\APACrefYearMonthDay{2016}{}{}.
\newblock
{\BBOQ}\APACrefatitle {Deep impression: Audiovisual deep residual networks for
  multimodal apparent personality trait recognition} {Deep impression:
  Audiovisual deep residual networks for multimodal apparent personality trait
  recognition}.{\BBCQ}
\newblock
 \APACrefbtitle {European conference on computer vision} {European conference
  on computer vision}\ (\BPGS\ 349--358).
\newblock
\begin{APACrefDOI} \doi{10.1007/978-3-319-49409-8_28} \end{APACrefDOI}
\PrintBackRefs{\CurrentBib}

\bibitem [\protect \citeauthoryear {%
Hickman%
\ \protect \BOthers {.}}{%
Hickman%
\ \protect \BOthers {.}}{%
{\protect \APACyear {2022}}%
}]{%
hickman2022automated}
\APACinsertmetastar {%
hickman2022automated}%
\begin{APACrefauthors}%
Hickman, L.%
, Bosch, N.%
, Ng, V.%
, Saef, R.%
, Tay, L.%
\BCBL {}\ \BBA {} Woo, S.E.%
\end{APACrefauthors}%
\unskip\
\newblock
\APACrefYearMonthDay{2022}{}{}.
\newblock
{\BBOQ}\APACrefatitle {Automated Video Interview Personality Assessments:
  Reliability, Validity, and Generalizability Investigations} {Automated video
  interview personality assessments: Reliability, validity, and
  generalizability investigations}.{\BBCQ}
\newblock
\APACjournalVolNumPages{Journal of Applied Psychology}{107}{8}{1323--1351}.
\newblock
\begin{APACrefDOI} \doi{10.1037/apl0000695} \end{APACrefDOI}
\newblock

\newblock

\PrintBackRefs{\CurrentBib}

\bibitem [\protect \citeauthoryear {%
Hirsh%
\ \BBA {} Peterson%
}{%
Hirsh%
\ \BBA {} Peterson%
}{%
{\protect \APACyear {2009}}%
}]{%
hirsh2009selfnarratives}
\APACinsertmetastar {%
hirsh2009selfnarratives}%
\begin{APACrefauthors}%
Hirsh, J.B.%
\BCBT {}\ \BBA {} Peterson, J.B.%
\end{APACrefauthors}%
\unskip\
\newblock
\APACrefYearMonthDay{2009}{}{}.
\newblock
{\BBOQ}\APACrefatitle {Personality and Language Use in Self-Narratives}
  {Personality and language use in self-narratives}.{\BBCQ}
\newblock
\APACjournalVolNumPages{Journal of Research in Personality}{43}{3}{524--527}.
\newblock
\begin{APACrefDOI} \doi{10.1016/j.jrp.2009.01.006} \end{APACrefDOI}
\newblock

\newblock

\PrintBackRefs{\CurrentBib}

\bibitem [\protect \citeauthoryear {%
Hoehne%
}{%
Hoehne%
}{%
{\protect \APACyear {2026}}%
}]{%
hoehne2026autobiographical}
\APACinsertmetastar {%
hoehne2026autobiographical}%
\begin{APACrefauthors}%
Hoehne, S.%
\end{APACrefauthors}%
\unskip\
\newblock
\APACrefYearMonthDay{2026}{}{}.
\newblock
{\BBOQ}\APACrefatitle {{Big Five} Personality Factors Differentially Related to
  Positive and Negative Affect Intensity of Autobiographical Memories} {{Big
  Five} personality factors differentially related to positive and negative
  affect intensity of autobiographical memories}.{\BBCQ}
\newblock
\APACjournalVolNumPages{Scandinavian Journal of Psychology}{67}{2}{413--425}.
\newblock
\begin{APACrefDOI} \doi{10.1111/sjop.70039} \end{APACrefDOI}
\newblock

\newblock

\PrintBackRefs{\CurrentBib}

\bibitem [\protect \citeauthoryear {%
Hoerl%
\ \BBA {} Kennard%
}{%
Hoerl%
\ \BBA {} Kennard%
}{%
{\protect \APACyear {1970}}%
}]{%
s5Ridge}
\APACinsertmetastar {%
s5Ridge}%
\begin{APACrefauthors}%
Hoerl, A.E.%
\BCBT {}\ \BBA {} Kennard, R.W.%
\end{APACrefauthors}%
\unskip\
\newblock
\APACrefYearMonthDay{1970}{}{}.
\newblock
{\BBOQ}\APACrefatitle {{Ridge Regression: Biased Estimation for Nonorthogonal
  Problems}} {{Ridge Regression: Biased Estimation for Nonorthogonal
  Problems}}.{\BBCQ}
\newblock
\APACjournalVolNumPages{Technometrics}{12}{1}{55--67}.
\newblock
\begin{APACrefDOI} \doi{10.1080/00401706.1970.10488634} \end{APACrefDOI}
\newblock

\newblock

\PrintBackRefs{\CurrentBib}

\bibitem [\protect \citeauthoryear {%
Hsu%
\ \protect \BOthers {.}}{%
Hsu%
\ \protect \BOthers {.}}{%
{\protect \APACyear {2021}}%
}]{%
hsu2021hubert}
\APACinsertmetastar {%
hsu2021hubert}%
\begin{APACrefauthors}%
Hsu, W\BHBI N.%
, Bolte, B.%
, Tsai, Y\BHBI H.H.%
, Lakhotia, K.%
, Salakhutdinov, R.%
\BCBL {}\ \BBA {} Mohamed, A.%
\end{APACrefauthors}%
\unskip\
\newblock
\APACrefYearMonthDay{2021}{}{}.
\newblock
{\BBOQ}\APACrefatitle {{HuBERT}: Self-supervised speech representation learning
  by masked prediction of hidden units} {{HuBERT}: Self-supervised speech
  representation learning by masked prediction of hidden units}.{\BBCQ}
\newblock
\APACjournalVolNumPages{IEEE/ACM Transactions on Audio, Speech, and Language
  Processing}{29}{}{3451--3460}.
\newblock
\begin{APACrefDOI} \doi{10.1109/taslp.2021.3122291} \end{APACrefDOI}
\newblock

\newblock

\PrintBackRefs{\CurrentBib}

\bibitem [\protect \citeauthoryear {%
Inoue%
, Wang%
\BCBL {}\ \BBA {} Li%
}{%
Inoue%
\ \protect \BOthers {.}}{%
{\protect \APACyear {2025}}%
}]{%
inoue2025personatab}
\APACinsertmetastar {%
inoue2025personatab}%
\begin{APACrefauthors}%
Inoue, S.%
, Wang, S.%
\BCBL {}\ \BBA {} Li, H.%
\end{APACrefauthors}%
\unskip\
\newblock
\APACrefYearMonthDay{2025}{}{}.
\newblock
{\BBOQ}\APACrefatitle {{PersonaTAB}: Predicting Personality Traits Using
  Textual, Acoustic, and Behavioral Cues in Fully-Duplex Speech Dialogs}
  {{PersonaTAB}: Predicting personality traits using textual, acoustic, and
  behavioral cues in fully-duplex speech dialogs}.{\BBCQ}
\newblock
 \APACrefbtitle {Proceedings of Interspeech.} {Proceedings of interspeech.}
\newblock
\begin{APACrefDOI} \doi{10.21437/interspeech.2025-80} \end{APACrefDOI}
\PrintBackRefs{\CurrentBib}

\bibitem [\protect \citeauthoryear {%
Jacques~Junior%
\ \protect \BOthers {.}}{%
Jacques~Junior%
\ \protect \BOthers {.}}{%
{\protect \APACyear {2022}}%
}]{%
junior2022first}
\APACinsertmetastar {%
junior2022first}%
\begin{APACrefauthors}%
Jacques~Junior, J.C.S.%
, G{\"u}{\c{c}}l{\"u}t{\"u}rk, Y.%
, P{\'e}rez, M.%
, G{\"u}{\c{c}}l{\"u}, U.%
, Andujar, C.%
, Bar{\'o}, X.%
, Escalante, H.J.%
, Guyon, I.%
, van Gerven, M.A.J.%
, van Lier, R.%
\BCBL {}\ \BBA {} Escalera, S.%
\end{APACrefauthors}%
\unskip\
\newblock
\APACrefYearMonthDay{2022}{}{}.
\newblock
{\BBOQ}\APACrefatitle {First Impressions: A Survey on Vision-Based Apparent
  Personality Trait Analysis} {First impressions: A survey on vision-based
  apparent personality trait analysis}.{\BBCQ}
\newblock
\APACjournalVolNumPages{IEEE Transactions on Affective
  Computing}{13}{1}{75--95}.
\newblock
\begin{APACrefDOI} \doi{10.1109/taffc.2019.2930058} \end{APACrefDOI}
\newblock

\newblock

\PrintBackRefs{\CurrentBib}

\bibitem [\protect \citeauthoryear {%
Koutsoumpis%
\ \protect \BOthers {.}}{%
Koutsoumpis%
\ \protect \BOthers {.}}{%
{\protect \APACyear {2024}}%
}]{%
koutsoumpis2024beyond}
\APACinsertmetastar {%
koutsoumpis2024beyond}%
\begin{APACrefauthors}%
Koutsoumpis, A.%
, Ghassemi, S.%
, Oostrom, J.K.%
, Holtrop, D.%
, van Breda, W.%
, Zhang, T.%
\BCBL {}\ \BBA {} de Vries, R.E.%
\end{APACrefauthors}%
\unskip\
\newblock
\APACrefYearMonthDay{2024}{}{}.
\newblock
{\BBOQ}\APACrefatitle {Beyond Traditional Interviews: Psychometric Analysis of
  Asynchronous Video Interviews for Personality and Interview Performance
  Evaluation Using Machine Learning} {Beyond traditional interviews:
  Psychometric analysis of asynchronous video interviews for personality and
  interview performance evaluation using machine learning}.{\BBCQ}
\newblock
\APACjournalVolNumPages{Computers in Human Behavior}{154}{}{108128}.
\newblock
\begin{APACrefDOI} \doi{10.1016/j.chb.2023.108128} \end{APACrefDOI}
\newblock

\newblock

\PrintBackRefs{\CurrentBib}

\bibitem [\protect \citeauthoryear {%
Koutsoumpis%
\ \protect \BOthers {.}}{%
Koutsoumpis%
\ \protect \BOthers {.}}{%
{\protect \APACyear {2022}}%
}]{%
koutsoumpis2022kernel}
\APACinsertmetastar {%
koutsoumpis2022kernel}%
\begin{APACrefauthors}%
Koutsoumpis, A.%
, Oostrom, J.K.%
, Holtrop, D.%
, van Breda, W.%
, Ghassemi, S.%
\BCBL {}\ \BBA {} de Vries, R.E.%
\end{APACrefauthors}%
\unskip\
\newblock
\APACrefYearMonthDay{2022}{}{}.
\newblock
{\BBOQ}\APACrefatitle {The Kernel of Truth in Text-Based Personality
  Assessment: A Meta-Analysis of the Relations Between the {Big Five} and the
  {Linguistic Inquiry and Word Count} ({LIWC})} {The kernel of truth in
  text-based personality assessment: A meta-analysis of the relations between
  the {Big Five} and the {Linguistic Inquiry and Word Count} ({LIWC})}.{\BBCQ}
\newblock
\APACjournalVolNumPages{Psychological Bulletin}{148}{11-12}{843--868}.
\newblock
\begin{APACrefDOI} \doi{10.1037/bul0000381} \end{APACrefDOI}
\newblock

\newblock

\PrintBackRefs{\CurrentBib}

\bibitem [\protect \citeauthoryear {%
Kuper%
, Kroencke%
, Harari%
\BCBL {}\ \BBA {} Denissen%
}{%
Kuper%
\ \protect \BOthers {.}}{%
{\protect \APACyear {2023}}%
}]{%
s4Kuper2023Leisure}
\APACinsertmetastar {%
s4Kuper2023Leisure}%
\begin{APACrefauthors}%
Kuper, N.%
, Kroencke, L.%
, Harari, G.M.%
\BCBL {}\ \BBA {} Denissen, J.J.A.%
\end{APACrefauthors}%
\unskip\
\newblock
\APACrefYearMonthDay{2023}{}{}.
\newblock
{\BBOQ}\APACrefatitle {{Who Benefits From Which Activity? On the Relations
  Between Personality Traits, Leisure Activities, and Well-Being}} {{Who
  Benefits From Which Activity? On the Relations Between Personality Traits,
  Leisure Activities, and Well-Being}}.{\BBCQ}
\newblock
\APACjournalVolNumPages{Journal of Personality and Social
  Psychology}{125}{1}{141--172}.
\newblock
\begin{APACrefDOI} \doi{10.1037/pspp0000438} \end{APACrefDOI}
\newblock

\newblock

\PrintBackRefs{\CurrentBib}

\bibitem [\protect \citeauthoryear {%
J.~Li%
\ \protect \BOthers {.}}{%
J.~Li%
\ \protect \BOthers {.}}{%
{\protect \APACyear {2026}}%
}]{%
li2026traitsdeeper}
\APACinsertmetastar {%
li2026traitsdeeper}%
\begin{APACrefauthors}%
Li, J.%
, Chen, Q.%
, Wang, W.%
, Li, X.%
, Hu, Z.%
, Shao, D.%
, Hong, R.%
\BCBL {}\ \BBA {} Wang, M.%
\end{APACrefauthors}%
\unskip\
\newblock
\APACrefYearMonthDay{2026}{}{}.
\newblock
{\BBOQ}\APACrefatitle {Traits Run Deeper: Trait-Specific Asymmetric Fusion for
  Multimodal Personality Assessment} {Traits run deeper: Trait-specific
  asymmetric fusion for multimodal personality assessment}.{\BBCQ}
\newblock
\APACjournalVolNumPages{arXiv preprint arXiv:2606.11269}{}{}{}.
\newblock
\begin{APACrefDOI} \doi{10.48550/arXiv.2606.11269} \end{APACrefDOI}
\newblock

\newblock

\PrintBackRefs{\CurrentBib}

\bibitem [\protect \citeauthoryear {%
J.~Li%
, He%
\BCBL {}\ \protect \BOthers {.}}{%
J.~Li%
, He%
\BCBL {}\ \protect \BOthers {.}}{%
{\protect \APACyear {2025}}%
}]{%
li2025traits}
\APACinsertmetastar {%
li2025traits}%
\begin{APACrefauthors}%
Li, J.%
, He, Y.%
, Xu, J.%
, Luo, T.%
, Hu, Z.%
, Hong, R.%
\BCBL {}\ \BBA {} Wang, M.%
\end{APACrefauthors}%
\unskip\
\newblock
\APACrefYearMonthDay{2025}{}{}.
\newblock
{\BBOQ}\APACrefatitle {Traits Run Deep: Enhancing Personality Assessment via
  Psychology-Guided {LLM} Representations and Multimodal Apparent Behaviors}
  {Traits run deep: Enhancing personality assessment via psychology-guided
  {LLM} representations and multimodal apparent behaviors}.{\BBCQ}
\newblock
 \APACrefbtitle {Proceedings of the 33rd ACM International Conference on
  Multimedia} {Proceedings of the 33rd acm international conference on
  multimedia}\ (\BPGS\ 13901--13908).
\newblock
\begin{APACrefDOI} \doi{10.1145/3746027.3762017} \end{APACrefDOI}
\PrintBackRefs{\CurrentBib}

\bibitem [\protect \citeauthoryear {%
J.~Li%
, Zhang%
\BCBL {}\ \protect \BOthers {.}}{%
J.~Li%
, Zhang%
\BCBL {}\ \protect \BOthers {.}}{%
{\protect \APACyear {2025}}%
}]{%
li2025mprnet}
\APACinsertmetastar {%
li2025mprnet}%
\begin{APACrefauthors}%
Li, J.%
, Zhang, H.%
, Chen, J.%
, Gong, J.%
, Wang, Y.%
, Wang, S.%
\BCBL {}\ \BBA {} Zhao, Y.%
\end{APACrefauthors}%
\unskip\
\newblock
\APACrefYearMonthDay{2025}{}{}.
\newblock
{\BBOQ}\APACrefatitle {{MPRNet}: A Temporal-Aware Cross-Modal Encoding
  Framework for Personality Recognition} {{MPRNet}: A temporal-aware
  cross-modal encoding framework for personality recognition}.{\BBCQ}
\newblock
\APACjournalVolNumPages{IEEE Transactions on Affective
  Computing}{16}{4}{3342--3353}.
\newblock
\begin{APACrefDOI} \doi{10.1109/taffc.2025.3601134} \end{APACrefDOI}
\newblock

\newblock

\PrintBackRefs{\CurrentBib}

\bibitem [\protect \citeauthoryear {%
M.~Li%
\ \protect \BOthers {.}}{%
M.~Li%
\ \protect \BOthers {.}}{%
{\protect \APACyear {2026}}%
}]{%
li2026qwen3}
\APACinsertmetastar {%
li2026qwen3}%
\begin{APACrefauthors}%
Li, M.%
, Zhang, Y.%
, Long, D.%
, Chen, K.%
, Song, S.%
, Bai, S.%
, Yang, Z.%
, Xie, P.%
, Yang, A.%
, Liu, D.%
\BCBL {}\ \BOthersPeriod {.}\end{APACrefauthors}%
\unskip\
\newblock
\APACrefYearMonthDay{2026}{}{}.
\newblock
{\BBOQ}\APACrefatitle {{Qwen3-VL-Embedding} and {Qwen3-VL-Reranker}: A unified
  framework for state-of-the-art multimodal retrieval and ranking}
  {{Qwen3-VL-Embedding} and {Qwen3-VL-Reranker}: A unified framework for
  state-of-the-art multimodal retrieval and ranking}.{\BBCQ}
\newblock
\APACjournalVolNumPages{arXiv preprint arXiv:2601.04720}{}{}{}.
\newblock
\begin{APACrefDOI} \doi{10.48550/arXiv.2601.04720} \end{APACrefDOI}
\newblock

\newblock

\PrintBackRefs{\CurrentBib}

\bibitem [\protect \citeauthoryear {%
R.~Li%
\ \BBA {} Wilt%
}{%
R.~Li%
\ \BBA {} Wilt%
}{%
{\protect \APACyear {2025}}%
}]{%
li2025situated}
\APACinsertmetastar {%
li2025situated}%
\begin{APACrefauthors}%
Li, R.%
\BCBT {}\ \BBA {} Wilt, J.A.%
\end{APACrefauthors}%
\unskip\
\newblock
\APACrefYearMonthDay{2025}{}{}.
\newblock
{\BBOQ}\APACrefatitle {Situated Selves: A Cyclical Model of Personality
  Expression in Context} {Situated selves: A cyclical model of personality
  expression in context}.{\BBCQ}
\newblock
\APACjournalVolNumPages{Current Opinion in Psychology}{65}{}{102104}.
\newblock
\begin{APACrefDOI} \doi{10.1016/j.copsyc.2025.102104} \end{APACrefDOI}
\newblock

\newblock

\PrintBackRefs{\CurrentBib}

\bibitem [\protect \citeauthoryear {%
Liao%
, Song%
\BCBL {}\ \BBA {} Gunes%
}{%
Liao%
\ \protect \BOthers {.}}{%
{\protect \APACyear {2024}}%
}]{%
liao2024open}
\APACinsertmetastar {%
liao2024open}%
\begin{APACrefauthors}%
Liao, R.%
, Song, S.%
\BCBL {}\ \BBA {} Gunes, H.%
\end{APACrefauthors}%
\unskip\
\newblock
\APACrefYearMonthDay{2024}{}{}.
\newblock
{\BBOQ}\APACrefatitle {An Open-Source Benchmark of Deep Learning Models for
  Audio-Visual Apparent and Self-Reported Personality Recognition} {An
  open-source benchmark of deep learning models for audio-visual apparent and
  self-reported personality recognition}.{\BBCQ}
\newblock
\APACjournalVolNumPages{IEEE Transactions on Affective
  Computing}{15}{3}{1590--1607}.
\newblock
\begin{APACrefDOI} \doi{10.1109/taffc.2024.3363710} \end{APACrefDOI}
\newblock

\newblock

\PrintBackRefs{\CurrentBib}

\bibitem [\protect \citeauthoryear {%
Lin%
}{%
Lin%
}{%
{\protect \APACyear {1989}}%
}]{%
lawrence1989concordance}
\APACinsertmetastar {%
lawrence1989concordance}%
\begin{APACrefauthors}%
Lin, L.I\BHBI K.%
\end{APACrefauthors}%
\unskip\
\newblock
\APACrefYearMonthDay{1989}{}{}.
\newblock
{\BBOQ}\APACrefatitle {A concordance correlation coefficient to evaluate
  reproducibility} {A concordance correlation coefficient to evaluate
  reproducibility}.{\BBCQ}
\newblock
\APACjournalVolNumPages{Biometrics}{45}{1}{255--268}.
\newblock
\begin{APACrefDOI} \doi{10.2307/2532051} \end{APACrefDOI}
\newblock

\newblock

\PrintBackRefs{\CurrentBib}

\bibitem [\protect \citeauthoryear {%
Liu%
\ \protect \BOthers {.}}{%
Liu%
\ \protect \BOthers {.}}{%
{\protect \APACyear {2025}}%
}]{%
liu2025merclip}
\APACinsertmetastar {%
liu2025merclip}%
\begin{APACrefauthors}%
Liu, S.%
, Mao, X.%
, Zhao, S.%
, Li, P.%
, Xu, T.%
\BCBL {}\ \BBA {} Chen, E.%
\end{APACrefauthors}%
\unskip\
\newblock
\APACrefYearMonthDay{2025}{}{}.
\newblock
{\BBOQ}\APACrefatitle {{MER-CLIP: AU-Guided Vision-Language Alignment for
  Micro-Expression Recognition}} {{MER-CLIP: AU-Guided Vision-Language
  Alignment for Micro-Expression Recognition}}.{\BBCQ}
\newblock
\APACjournalVolNumPages{IEEE Transactions on Affective
  Computing}{16}{4}{3028--3042}.
\newblock
\begin{APACrefDOI} \doi{10.1109/TAFFC.2025.3584918} \end{APACrefDOI}
\newblock

\newblock

\PrintBackRefs{\CurrentBib}

\bibitem [\protect \citeauthoryear {%
Loshchilov%
\ \BBA {} Hutter%
}{%
Loshchilov%
\ \BBA {} Hutter%
}{%
{\protect \APACyear {2019}}%
}]{%
loshchilov2019decoupled}
\APACinsertmetastar {%
loshchilov2019decoupled}%
\begin{APACrefauthors}%
Loshchilov, I.%
\BCBT {}\ \BBA {} Hutter, F.%
\end{APACrefauthors}%
\unskip\
\newblock
\APACrefYearMonthDay{2019}{}{}.
\newblock
{\BBOQ}\APACrefatitle {Decoupled Weight Decay Regularization} {Decoupled weight
  decay regularization}.{\BBCQ}
\newblock
 \APACrefbtitle {International Conference on Learning Representations.}
  {International conference on learning representations.}
\newblock
\begin{APACrefURL} \url{https://openreview.net/forum?id=Bkg6RiCqY7}
  \end{APACrefURL}
\PrintBackRefs{\CurrentBib}

\bibitem [\protect \citeauthoryear {%
Lugaresi%
\ \protect \BOthers {.}}{%
Lugaresi%
\ \protect \BOthers {.}}{%
{\protect \APACyear {2019}}%
{\protect \APACexlab {{\protect \BCnt {1}}}}}]{%
s5MediaPipe}
\APACinsertmetastar {%
s5MediaPipe}%
\begin{APACrefauthors}%
Lugaresi, C.%
, Tang, J.%
, Nash, H.%
, McClanahan, C.%
, Uboweja, E.%
, Hays, M.%
, Zhang, F.%
, Chang, C\BHBI L.%
, Yong, M.G.%
, Lee, J.%
, Chang, W\BHBI T.%
, Hua, W.%
, Georg, M.%
\BCBL {}\ \BBA {} Grundmann, M.%
\end{APACrefauthors}%
\unskip\
\newblock
\APACrefYearMonthDay{2019{\protect \BCnt {1}}}{}{}.
\newblock
{\BBOQ}\APACrefatitle {{MediaPipe: A Framework for Building Perception
  Pipelines}} {{MediaPipe: A Framework for Building Perception
  Pipelines}}.{\BBCQ}
\newblock
\APACjournalVolNumPages{arXiv preprint arXiv:1906.08172}{}{}{}.
\newblock
\begin{APACrefDOI} \doi{10.48550/arXiv.1906.08172} \end{APACrefDOI}
\newblock
\begin{APACrefURL} \url{https://arxiv.org/abs/1906.08172} \end{APACrefURL}
\newblock

\newblock

\PrintBackRefs{\CurrentBib}

\bibitem [\protect \citeauthoryear {%
Lugaresi%
\ \protect \BOthers {.}}{%
Lugaresi%
\ \protect \BOthers {.}}{%
{\protect \APACyear {2019}}%
{\protect \APACexlab {{\protect \BCnt {2}}}}}]{%
lugaresi2019mediapipe}
\APACinsertmetastar {%
lugaresi2019mediapipe}%
\begin{APACrefauthors}%
Lugaresi, C.%
, Tang, J.%
, Nash, H.%
, McClanahan, C.%
, Uboweja, E.%
, Hays, M.%
, Zhang, F.%
, Chang, C\BHBI L.%
, Yong, M.%
, Lee, J.%
, Chang, W\BHBI T.%
, Hua, W.%
, Georg, M.%
\BCBL {}\ \BBA {} Grundmann, M.%
\end{APACrefauthors}%
\unskip\
\newblock
\APACrefYearMonthDay{2019{\protect \BCnt {2}}}{}{}.
\newblock
{\BBOQ}\APACrefatitle {{MediaPipe}: A Framework for Perceiving and Processing
  Reality} {{MediaPipe}: A framework for perceiving and processing
  reality}.{\BBCQ}
\newblock
 \APACrefbtitle {Proceedings of the Third Workshop on Computer Vision for AR/VR
  at CVPR.} {Proceedings of the third workshop on computer vision for ar/vr at
  cvpr.}
\PrintBackRefs{\CurrentBib}

\bibitem [\protect \citeauthoryear {%
Mairesse%
, Walker%
, Mehl%
\BCBL {}\ \BBA {} Moore%
}{%
Mairesse%
\ \protect \BOthers {.}}{%
{\protect \APACyear {2007}}%
}]{%
mairesse2007using}
\APACinsertmetastar {%
mairesse2007using}%
\begin{APACrefauthors}%
Mairesse, F.%
, Walker, M.A.%
, Mehl, M.R.%
\BCBL {}\ \BBA {} Moore, R.K.%
\end{APACrefauthors}%
\unskip\
\newblock
\APACrefYearMonthDay{2007}{}{}.
\newblock
{\BBOQ}\APACrefatitle {Using linguistic cues for the automatic recognition of
  personality in conversation and text} {Using linguistic cues for the
  automatic recognition of personality in conversation and text}.{\BBCQ}
\newblock
\APACjournalVolNumPages{Journal of artificial intelligence
  research}{30}{}{457--500}.
\newblock
\begin{APACrefDOI} \doi{10.1613/jair.2349} \end{APACrefDOI}
\newblock

\newblock

\PrintBackRefs{\CurrentBib}

\bibitem [\protect \citeauthoryear {%
McAdams%
\ \protect \BOthers {.}}{%
McAdams%
\ \protect \BOthers {.}}{%
{\protect \APACyear {2004}}%
}]{%
mcadams2004traits}
\APACinsertmetastar {%
mcadams2004traits}%
\begin{APACrefauthors}%
McAdams, D.P.%
, Anyidoho, N.A.%
, Brown, C.%
, Huang, Y.T.%
, Kaplan, B.%
\BCBL {}\ \BBA {} Machado, M.A.%
\end{APACrefauthors}%
\unskip\
\newblock
\APACrefYearMonthDay{2004}{}{}.
\newblock
{\BBOQ}\APACrefatitle {Traits and Stories: Links Between Dispositional and
  Narrative Features of Personality} {Traits and stories: Links between
  dispositional and narrative features of personality}.{\BBCQ}
\newblock
\APACjournalVolNumPages{Journal of Personality}{72}{4}{761--784}.
\newblock
\begin{APACrefDOI} \doi{10.1111/j.0022-3506.2004.00279.x} \end{APACrefDOI}
\newblock

\newblock

\PrintBackRefs{\CurrentBib}

\bibitem [\protect \citeauthoryear {%
Meade%
\ \BBA {} Craig%
}{%
Meade%
\ \BBA {} Craig%
}{%
{\protect \APACyear {2012}}%
}]{%
s3Meade2012Careless}
\APACinsertmetastar {%
s3Meade2012Careless}%
\begin{APACrefauthors}%
Meade, A.W.%
\BCBT {}\ \BBA {} Craig, S.B.%
\end{APACrefauthors}%
\unskip\
\newblock
\APACrefYearMonthDay{2012}{}{}.
\newblock
{\BBOQ}\APACrefatitle {{Identifying Careless Responses in Survey Data}}
  {{Identifying Careless Responses in Survey Data}}.{\BBCQ}
\newblock
\APACjournalVolNumPages{Psychological Methods}{17}{3}{437--455}.
\newblock
\begin{APACrefDOI} \doi{10.1037/a0028085} \end{APACrefDOI}
\newblock

\newblock

\PrintBackRefs{\CurrentBib}

\bibitem [\protect \citeauthoryear {%
Mihura%
, Meyer%
, Dumitrascu%
\BCBL {}\ \BBA {} Bombel%
}{%
Mihura%
\ \protect \BOthers {.}}{%
{\protect \APACyear {2013}}%
}]{%
s2Mihura2013Rorschach}
\APACinsertmetastar {%
s2Mihura2013Rorschach}%
\begin{APACrefauthors}%
Mihura, J.L.%
, Meyer, G.J.%
, Dumitrascu, N.%
\BCBL {}\ \BBA {} Bombel, G.%
\end{APACrefauthors}%
\unskip\
\newblock
\APACrefYearMonthDay{2013}{}{}.
\newblock
{\BBOQ}\APACrefatitle {{The Validity of Individual Rorschach Variables:
  Systematic Reviews and Meta-Analyses of the Comprehensive System}} {{The
  Validity of Individual Rorschach Variables: Systematic Reviews and
  Meta-Analyses of the Comprehensive System}}.{\BBCQ}
\newblock
\APACjournalVolNumPages{Psychological Bulletin}{139}{3}{548--605}.
\newblock
\begin{APACrefDOI} \doi{10.1037/a0029406} \end{APACrefDOI}
\newblock

\newblock

\PrintBackRefs{\CurrentBib}

\bibitem [\protect \citeauthoryear {%
Miranda-Correa%
, Abadi%
, Sebe%
\BCBL {}\ \BBA {} Patras%
}{%
Miranda-Correa%
\ \protect \BOthers {.}}{%
{\protect \APACyear {2021}}%
}]{%
miranda2017amigos}
\APACinsertmetastar {%
miranda2017amigos}%
\begin{APACrefauthors}%
Miranda-Correa, J.A.%
, Abadi, M.K.%
, Sebe, N.%
\BCBL {}\ \BBA {} Patras, I.%
\end{APACrefauthors}%
\unskip\
\newblock
\APACrefYearMonthDay{2021}{}{}.
\newblock
{\BBOQ}\APACrefatitle {{AMIGOS}: A Dataset for Affect, Personality and Mood
  Research on Individuals and Groups} {{AMIGOS}: A dataset for affect,
  personality and mood research on individuals and groups}.{\BBCQ}
\newblock
\APACjournalVolNumPages{IEEE Transactions on Affective
  Computing}{12}{2}{479--493}.
\newblock
\begin{APACrefDOI} \doi{10.1109/taffc.2018.2884461} \end{APACrefDOI}
\newblock

\newblock

\PrintBackRefs{\CurrentBib}

\bibitem [\protect \citeauthoryear {%
Mohammadi%
\ \BBA {} Vinciarelli%
}{%
Mohammadi%
\ \BBA {} Vinciarelli%
}{%
{\protect \APACyear {2012}}%
}]{%
mohammadi2012automatic}
\APACinsertmetastar {%
mohammadi2012automatic}%
\begin{APACrefauthors}%
Mohammadi, G.%
\BCBT {}\ \BBA {} Vinciarelli, A.%
\end{APACrefauthors}%
\unskip\
\newblock
\APACrefYearMonthDay{2012}{}{}.
\newblock
{\BBOQ}\APACrefatitle {Automatic personality perception: Prediction of trait
  attribution based on prosodic features} {Automatic personality perception:
  Prediction of trait attribution based on prosodic features}.{\BBCQ}
\newblock
\APACjournalVolNumPages{IEEE Transactions on Affective
  Computing}{3}{3}{273--284}.
\newblock
\begin{APACrefDOI} \doi{10.1109/t-affc.2012.5} \end{APACrefDOI}
\newblock

\newblock

\PrintBackRefs{\CurrentBib}

\bibitem [\protect \citeauthoryear {%
Narayan%
, VS%
, Chellappa%
\BCBL {}\ \BBA {} Patel%
}{%
Narayan%
\ \protect \BOthers {.}}{%
{\protect \APACyear {2025}}%
}]{%
narayan2024facexformer}
\APACinsertmetastar {%
narayan2024facexformer}%
\begin{APACrefauthors}%
Narayan, K.%
, VS, V.%
, Chellappa, R.%
\BCBL {}\ \BBA {} Patel, V.M.%
\end{APACrefauthors}%
\unskip\
\newblock
\APACrefYearMonthDay{2025}{}{}.
\newblock
{\BBOQ}\APACrefatitle {{FaceXFormer: A Unified Transformer for Facial
  Analysis}} {{FaceXFormer: A Unified Transformer for Facial Analysis}}.{\BBCQ}
\newblock
 \APACrefbtitle {Proceedings of the IEEE/CVF International Conference on
  Computer Vision} {Proceedings of the ieee/cvf international conference on
  computer vision}\ (\BPGS\ 11369--11382).
\newblock
\begin{APACrefDOI} \doi{10.1109/ICCV51701.2025.01058} \end{APACrefDOI}
\PrintBackRefs{\CurrentBib}

\bibitem [\protect \citeauthoryear {%
Palmero%
\ \protect \BOthers {.}}{%
Palmero%
\ \protect \BOthers {.}}{%
{\protect \APACyear {2021}}%
}]{%
palmero2021udiva}
\APACinsertmetastar {%
palmero2021udiva}%
\begin{APACrefauthors}%
Palmero, C.%
, Selva, J.%
, Smeureanu, S.%
, Jacques~Junior, J.C.S.%
, Clap{\'e}s, A.%
, Mosegu{\'i}, A.%
, Zhang, Z.%
, Gallardo, D.%
, Guilera, G.%
, Leiva, D.%
\BCBL {}\ \BBA {} Escalera, S.%
\end{APACrefauthors}%
\unskip\
\newblock
\APACrefYearMonthDay{2021}{}{}.
\newblock
{\BBOQ}\APACrefatitle {Context-Aware Personality Inference in Dyadic Scenarios:
  Introducing the {UDIVA} Dataset} {Context-aware personality inference in
  dyadic scenarios: Introducing the {UDIVA} dataset}.{\BBCQ}
\newblock
 \APACrefbtitle {Proceedings of the IEEE/CVF Winter Conference on Applications
  of Computer Vision Workshops} {Proceedings of the ieee/cvf winter conference
  on applications of computer vision workshops}\ (\BPGS\ 1--12).
\newblock
\begin{APACrefDOI} \doi{10.1109/wacvw52041.2021.00005} \end{APACrefDOI}
\PrintBackRefs{\CurrentBib}

\bibitem [\protect \citeauthoryear {%
Ponce-L{\'o}pez%
\ \protect \BOthers {.}}{%
Ponce-L{\'o}pez%
\ \protect \BOthers {.}}{%
{\protect \APACyear {2016}}%
}]{%
ponce2016chalearn}
\APACinsertmetastar {%
ponce2016chalearn}%
\begin{APACrefauthors}%
Ponce-L{\'o}pez, V.%
, Chen, B.%
, Oliu, M.%
, Corneanu, C.%
, Clap{\'e}s, A.%
, Guyon, I.%
, Bar{\'o}, X.%
, Escalante, H.J.%
\BCBL {}\ \BBA {} Escalera, S.%
\end{APACrefauthors}%
\unskip\
\newblock
\APACrefYearMonthDay{2016}{}{}.
\newblock
{\BBOQ}\APACrefatitle {Chalearn lap 2016: First round challenge on first
  impressions-dataset and results} {Chalearn lap 2016: First round challenge on
  first impressions-dataset and results}.{\BBCQ}
\newblock
 \APACrefbtitle {European conference on computer vision} {European conference
  on computer vision}\ (\BPGS\ 400--418).
\newblock
\begin{APACrefDOI} \doi{10.1007/978-3-319-49409-8_32} \end{APACrefDOI}
\PrintBackRefs{\CurrentBib}

\bibitem [\protect \citeauthoryear {%
Popp%
, Weiss%
, Faskowitz%
\BCBL {}\ \BBA {} Hilger%
}{%
Popp%
\ \protect \BOthers {.}}{%
{\protect \APACyear {2026}}%
}]{%
popp2026traitmovies}
\APACinsertmetastar {%
popp2026traitmovies}%
\begin{APACrefauthors}%
Popp, J.L.%
, Weiss, M.H.%
, Faskowitz, J.%
\BCBL {}\ \BBA {} Hilger, K.%
\end{APACrefauthors}%
\unskip\
\newblock
\APACrefYearMonthDay{2026}{}{}.
\newblock
{\BBOQ}\APACrefatitle {Trait-Relevant Movies Amplify Neuroticism-Associated
  Brain Responses} {Trait-relevant movies amplify neuroticism-associated brain
  responses}.{\BBCQ}
\newblock
\APACjournalVolNumPages{Communications Psychology}{4}{1}{134}.
\newblock
\begin{APACrefDOI} \doi{10.1038/s44271-026-00541-5} \end{APACrefDOI}
\newblock

\newblock

\PrintBackRefs{\CurrentBib}

\bibitem [\protect \citeauthoryear {%
Prokhorenkova%
, Gusev%
, Vorobev%
, Dorogush%
\BCBL {}\ \BBA {} Gulin%
}{%
Prokhorenkova%
\ \protect \BOthers {.}}{%
{\protect \APACyear {2018}}%
}]{%
prokhorenkova2018catboost}
\APACinsertmetastar {%
prokhorenkova2018catboost}%
\begin{APACrefauthors}%
Prokhorenkova, L.%
, Gusev, G.%
, Vorobev, A.%
, Dorogush, A.V.%
\BCBL {}\ \BBA {} Gulin, A.%
\end{APACrefauthors}%
\unskip\
\newblock
\APACrefYearMonthDay{2018}{}{}.
\newblock
{\BBOQ}\APACrefatitle {{CatBoost}: Unbiased Boosting with Categorical Features}
  {{CatBoost}: Unbiased boosting with categorical features}.{\BBCQ}
\newblock
 \APACrefbtitle {Advances in Neural Information Processing Systems} {Advances
  in neural information processing systems}\ (\BVOL~31).
\newblock
\begin{APACrefURL}
  \url{https://proceedings.neurips.cc/paper_files/paper/2018/hash/14491b756b3a51daac41c24863285549-Abstract.html}
  \end{APACrefURL}
\PrintBackRefs{\CurrentBib}

\bibitem [\protect \citeauthoryear {%
Radford%
\ \protect \BOthers {.}}{%
Radford%
\ \protect \BOthers {.}}{%
{\protect \APACyear {2023}}%
}]{%
radford2023robust}
\APACinsertmetastar {%
radford2023robust}%
\begin{APACrefauthors}%
Radford, A.%
, Kim, J.W.%
, Xu, T.%
, Brockman, G.%
, McLeavey, C.%
\BCBL {}\ \BBA {} Sutskever, I.%
\end{APACrefauthors}%
\unskip\
\newblock
\APACrefYearMonthDay{2023}{}{}.
\newblock
{\BBOQ}\APACrefatitle {Robust speech recognition via large-scale weak
  supervision} {Robust speech recognition via large-scale weak
  supervision}.{\BBCQ}
\newblock
 \APACrefbtitle {International Conference on Machine Learning} {International
  conference on machine learning}\ (\BPGS\ 28492--28518).
\PrintBackRefs{\CurrentBib}

\bibitem [\protect \citeauthoryear {%
Reece%
\ \protect \BOthers {.}}{%
Reece%
\ \protect \BOthers {.}}{%
{\protect \APACyear {2023}}%
}]{%
reece2023candor}
\APACinsertmetastar {%
reece2023candor}%
\begin{APACrefauthors}%
Reece, A.%
, Cooney, G.%
, Bull, P.%
, Chung, C.%
, Dawson, B.%
, Fitzpatrick, C.%
, Glazer, T.%
, Knox, D.%
, Liebscher, A.%
\BCBL {}\ \BBA {} Marin, S.%
\end{APACrefauthors}%
\unskip\
\newblock
\APACrefYearMonthDay{2023}{}{}.
\newblock
{\BBOQ}\APACrefatitle {The {CANDOR} Corpus: Insights From a Large Multimodal
  Dataset of Naturalistic Conversation} {The {CANDOR} corpus: Insights from a
  large multimodal dataset of naturalistic conversation}.{\BBCQ}
\newblock
\APACjournalVolNumPages{Science Advances}{9}{13}{eadf3197}.
\newblock
\begin{APACrefDOI} \doi{10.1126/sciadv.adf3197} \end{APACrefDOI}
\newblock

\newblock

\PrintBackRefs{\CurrentBib}

\bibitem [\protect \citeauthoryear {%
Ryumina%
, Ryumin%
, Markitantov%
, Kaya%
\BCBL {}\ \BBA {} Karpov%
}{%
Ryumina%
\ \protect \BOthers {.}}{%
{\protect \APACyear {2023}}%
}]{%
ryumina2023mupta}
\APACinsertmetastar {%
ryumina2023mupta}%
\begin{APACrefauthors}%
Ryumina, E.%
, Ryumin, D.%
, Markitantov, M.%
, Kaya, H.%
\BCBL {}\ \BBA {} Karpov, A.%
\end{APACrefauthors}%
\unskip\
\newblock
\APACrefYearMonthDay{2023}{}{}.
\newblock
{\BBOQ}\APACrefatitle {Multimodal Personality Traits Assessment ({MuPTA})
  Corpus: The Impact of Spontaneous and Read Speech} {Multimodal personality
  traits assessment ({MuPTA}) corpus: The impact of spontaneous and read
  speech}.{\BBCQ}
\newblock
 \APACrefbtitle {Proceedings of Interspeech} {Proceedings of interspeech}\
  (\BPGS\ 4049--4053).
\newblock
\begin{APACrefDOI} \doi{10.21437/interspeech.2023-1686} \end{APACrefDOI}
\PrintBackRefs{\CurrentBib}

\bibitem [\protect \citeauthoryear {%
Saganowski%
\ \protect \BOthers {.}}{%
Saganowski%
\ \protect \BOthers {.}}{%
{\protect \APACyear {2022}}%
}]{%
saganowski2022emognition}
\APACinsertmetastar {%
saganowski2022emognition}%
\begin{APACrefauthors}%
Saganowski, S.%
, Komoszy{\'n}ska, J.%
, Behnke, M.%
, Perz, B.%
, Kunc, D.%
, Klich, B.%
, Kaczmarek, L.D.%
\BCBL {}\ \BBA {} Kazienko, P.%
\end{APACrefauthors}%
\unskip\
\newblock
\APACrefYearMonthDay{2022}{}{}.
\newblock
{\BBOQ}\APACrefatitle {Emognition Dataset: Emotion Recognition With
  Self-Reports, Facial Expressions, and Physiology Using Wearables} {Emognition
  dataset: Emotion recognition with self-reports, facial expressions, and
  physiology using wearables}.{\BBCQ}
\newblock
\APACjournalVolNumPages{Scientific Data}{9}{1}{158}.
\newblock
\begin{APACrefDOI} \doi{10.1038/s41597-022-01262-0} \end{APACrefDOI}
\newblock

\newblock

\PrintBackRefs{\CurrentBib}

\bibitem [\protect \citeauthoryear {%
Song%
\ \protect \BOthers {.}}{%
Song%
\ \protect \BOthers {.}}{%
{\protect \APACyear {2023}}%
}]{%
song2023personality}
\APACinsertmetastar {%
song2023personality}%
\begin{APACrefauthors}%
Song, S.%
, Shao, Z.%
, Jaiswal, S.%
, Shen, L.%
, Valstar, M.%
\BCBL {}\ \BBA {} Gunes, H.%
\end{APACrefauthors}%
\unskip\
\newblock
\APACrefYearMonthDay{2023}{}{}.
\newblock
{\BBOQ}\APACrefatitle {Learning Person-Specific Cognition from Facial Reactions
  for Automatic Personality Recognition} {Learning person-specific cognition
  from facial reactions for automatic personality recognition}.{\BBCQ}
\newblock
\APACjournalVolNumPages{IEEE Transactions on Affective
  Computing}{14}{4}{3048--3065}.
\newblock
\begin{APACrefDOI} \doi{10.1109/taffc.2022.3230672} \end{APACrefDOI}
\newblock

\newblock

\PrintBackRefs{\CurrentBib}

\bibitem [\protect \citeauthoryear {%
Soto%
\ \BBA {} John%
}{%
Soto%
\ \BBA {} John%
}{%
{\protect \APACyear {2017}}%
}]{%
soto2017bfi2}
\APACinsertmetastar {%
soto2017bfi2}%
\begin{APACrefauthors}%
Soto, C.J.%
\BCBT {}\ \BBA {} John, O.P.%
\end{APACrefauthors}%
\unskip\
\newblock
\APACrefYearMonthDay{2017}{}{}.
\newblock
{\BBOQ}\APACrefatitle {The Next {Big Five Inventory} ({BFI-2}): Developing and
  Assessing a Hierarchical Model With 15 Facets to Enhance Bandwidth, Fidelity,
  and Predictive Power} {The next {Big Five Inventory} ({BFI-2}): Developing
  and assessing a hierarchical model with 15 facets to enhance bandwidth,
  fidelity, and predictive power}.{\BBCQ}
\newblock
\APACjournalVolNumPages{Journal of Personality and Social
  Psychology}{113}{1}{117--143}.
\newblock
\begin{APACrefDOI} \doi{10.1037/pspp0000096} \end{APACrefDOI}
\newblock

\newblock

\PrintBackRefs{\CurrentBib}

\bibitem [\protect \citeauthoryear {%
Steiner%
\ \protect \BOthers {.}}{%
Steiner%
\ \protect \BOthers {.}}{%
{\protect \APACyear {2022}}%
}]{%
s5AugReg}
\APACinsertmetastar {%
s5AugReg}%
\begin{APACrefauthors}%
Steiner, A.%
, Kolesnikov, A.%
, Zhai, X.%
, Wightman, R.%
, Uszkoreit, J.%
\BCBL {}\ \BBA {} Beyer, L.%
\end{APACrefauthors}%
\unskip\
\newblock
\APACrefYearMonthDay{2022}{}{}.
\newblock
{\BBOQ}\APACrefatitle {{How to Train Your ViT? Data, Augmentation, and
  Regularization in Vision Transformers}} {{How to Train Your ViT? Data,
  Augmentation, and Regularization in Vision Transformers}}.{\BBCQ}
\newblock
\APACjournalVolNumPages{Transactions on Machine Learning Research}{}{}{}.
\newblock
\begin{APACrefURL} \url{https://openreview.net/forum?id=4nPswr1KcP}
  \end{APACrefURL}
\newblock

\newblock

\PrintBackRefs{\CurrentBib}

\bibitem [\protect \citeauthoryear {%
Stewart%
, M{\~o}ttus%
, Seeboth%
, Soto%
\BCBL {}\ \BBA {} Johnson%
}{%
Stewart%
\ \protect \BOthers {.}}{%
{\protect \APACyear {2022}}%
}]{%
stewart2022finer}
\APACinsertmetastar {%
stewart2022finer}%
\begin{APACrefauthors}%
Stewart, R.D.%
, M{\~o}ttus, R.%
, Seeboth, A.%
, Soto, C.J.%
\BCBL {}\ \BBA {} Johnson, W.%
\end{APACrefauthors}%
\unskip\
\newblock
\APACrefYearMonthDay{2022}{}{}.
\newblock
{\BBOQ}\APACrefatitle {The Finer Details? {T}he Predictability of Life Outcomes
  From {Big Five} Domains, Facets, and Nuances} {The finer details? {T}he
  predictability of life outcomes from {Big Five} domains, facets, and
  nuances}.{\BBCQ}
\newblock
\APACjournalVolNumPages{Journal of Personality}{90}{2}{167--182}.
\newblock
\begin{APACrefDOI} \doi{10.1111/jopy.12660} \end{APACrefDOI}
\newblock

\newblock

\PrintBackRefs{\CurrentBib}

\bibitem [\protect \citeauthoryear {%
Tang%
\ \protect \BOthers {.}}{%
Tang%
\ \protect \BOthers {.}}{%
{\protect \APACyear {2025}}%
}]{%
tang2025pose}
\APACinsertmetastar {%
tang2025pose}%
\begin{APACrefauthors}%
Tang, B.%
, Pan, K\BHBI Q.%
, Zheng, M.%
, Zhou, N.%
, Sui, J\BHBI L.%
, Zhu, D.%
, Deng, C\BHBI L.%
\BCBL {}\ \BBA {} Kuai, S\BHBI G.%
\end{APACrefauthors}%
\unskip\
\newblock
\APACrefYearMonthDay{2025}{}{}.
\newblock
{\BBOQ}\APACrefatitle {Pose as a Modality: A Psychology-Inspired Network for
  Personality Recognition with a New Multimodal Dataset} {Pose as a modality: A
  psychology-inspired network for personality recognition with a new multimodal
  dataset}.{\BBCQ}
\newblock
 \APACrefbtitle {Proceedings of the AAAI Conference on Artificial Intelligence}
  {Proceedings of the aaai conference on artificial intelligence}\ (\BVOL~39,
  \BPGS\ 1538--1546).
\newblock
\begin{APACrefDOI} \doi{10.1609/aaai.v39i2.32145} \end{APACrefDOI}
\PrintBackRefs{\CurrentBib}

\bibitem [\protect \citeauthoryear {%
Taylor%
\ \protect \BOthers {.}}{%
Taylor%
\ \protect \BOthers {.}}{%
{\protect \APACyear {2017}}%
}]{%
taylor2017seeing}
\APACinsertmetastar {%
taylor2017seeing}%
\begin{APACrefauthors}%
Taylor, R.P.%
, Martin, T.P.%
, Montgomery, R.D.%
, Smith, J.H.%
, Micolich, A.P.%
, Boydston, C.%
, Scannell, B.C.%
, Fairbanks, M.S.%
\BCBL {}\ \BBA {} Spehar, B.%
\end{APACrefauthors}%
\unskip\
\newblock
\APACrefYearMonthDay{2017}{}{}.
\newblock
{\BBOQ}\APACrefatitle {Seeing Shapes in Seemingly Random Spatial Patterns:
  Fractal Analysis of {Rorschach} Inkblots} {Seeing shapes in seemingly random
  spatial patterns: Fractal analysis of {Rorschach} inkblots}.{\BBCQ}
\newblock
\APACjournalVolNumPages{PLOS ONE}{12}{2}{e0171289}.
\newblock
\begin{APACrefDOI} \doi{10.1371/journal.pone.0171289} \end{APACrefDOI}
\newblock

\newblock

\PrintBackRefs{\CurrentBib}

\bibitem [\protect \citeauthoryear {%
Tett%
\ \BBA {} Guterman%
}{%
Tett%
\ \BBA {} Guterman%
}{%
{\protect \APACyear {2000}}%
}]{%
tett2000situation}
\APACinsertmetastar {%
tett2000situation}%
\begin{APACrefauthors}%
Tett, R.P.%
\BCBT {}\ \BBA {} Guterman, H.A.%
\end{APACrefauthors}%
\unskip\
\newblock
\APACrefYearMonthDay{2000}{}{}.
\newblock
{\BBOQ}\APACrefatitle {Situation Trait Relevance, Trait Expression, and
  Cross-Situational Consistency: Testing a Principle of Trait Activation}
  {Situation trait relevance, trait expression, and cross-situational
  consistency: Testing a principle of trait activation}.{\BBCQ}
\newblock
\APACjournalVolNumPages{Journal of Research in Personality}{34}{4}{397--423}.
\newblock
\begin{APACrefDOI} \doi{10.1006/jrpe.2000.2292} \end{APACrefDOI}
\newblock

\newblock

\PrintBackRefs{\CurrentBib}

\bibitem [\protect \citeauthoryear {%
Tett%
, Toich%
\BCBL {}\ \BBA {} Ozkum%
}{%
Tett%
\ \protect \BOthers {.}}{%
{\protect \APACyear {2021}}%
}]{%
tett2021trait}
\APACinsertmetastar {%
tett2021trait}%
\begin{APACrefauthors}%
Tett, R.P.%
, Toich, M.J.%
\BCBL {}\ \BBA {} Ozkum, S.B.%
\end{APACrefauthors}%
\unskip\
\newblock
\APACrefYearMonthDay{2021}{}{}.
\newblock
{\BBOQ}\APACrefatitle {Trait Activation Theory: A Review of the Literature and
  Applications to Five Lines of Personality Dynamics Research} {Trait
  activation theory: A review of the literature and applications to five lines
  of personality dynamics research}.{\BBCQ}
\newblock
\APACjournalVolNumPages{Annual Review of Organizational Psychology and
  Organizational Behavior}{8}{}{199--233}.
\newblock
\begin{APACrefDOI} \doi{10.1146/annurev-orgpsych-012420-062228}
  \end{APACrefDOI}
\newblock

\newblock

\PrintBackRefs{\CurrentBib}

\bibitem [\protect \citeauthoryear {%
Tsai%
\ \protect \BOthers {.}}{%
Tsai%
\ \protect \BOthers {.}}{%
{\protect \APACyear {2019}}%
}]{%
tsai2019multimodal}
\APACinsertmetastar {%
tsai2019multimodal}%
\begin{APACrefauthors}%
Tsai, Y\BHBI H.H.%
, Bai, S.%
, Liang, P.P.%
, Kolter, J.Z.%
, Morency, L\BHBI P.%
\BCBL {}\ \BBA {} Salakhutdinov, R.%
\end{APACrefauthors}%
\unskip\
\newblock
\APACrefYearMonthDay{2019}{}{}.
\newblock
{\BBOQ}\APACrefatitle {Multimodal transformer for unaligned multimodal language
  sequences} {Multimodal transformer for unaligned multimodal language
  sequences}.{\BBCQ}
\newblock
 \APACrefbtitle {Proceedings of the 57th annual meeting of the association for
  computational linguistics} {Proceedings of the 57th annual meeting of the
  association for computational linguistics}\ (\BPGS\ 6558--6569).
\newblock
\begin{APACrefDOI} \doi{10.18653/v1/p19-1656} \end{APACrefDOI}
\PrintBackRefs{\CurrentBib}

\bibitem [\protect \citeauthoryear {%
Vaswani%
\ \protect \BOthers {.}}{%
Vaswani%
\ \protect \BOthers {.}}{%
{\protect \APACyear {2017}}%
}]{%
NIPS2017_atten}
\APACinsertmetastar {%
NIPS2017_atten}%
\begin{APACrefauthors}%
Vaswani, A.%
, Shazeer, N.%
, Parmar, N.%
, Uszkoreit, J.%
, Jones, L.%
, Gomez, A.N.%
, Kaiser, {\L}.%
\BCBL {}\ \BBA {} Polosukhin, I.%
\end{APACrefauthors}%
\unskip\
\newblock
\APACrefYearMonthDay{2017}{}{}.
\newblock
{\BBOQ}\APACrefatitle {Attention is All You Need} {Attention is all you
  need}.{\BBCQ}
\newblock
 \APACrefbtitle {Advances in Neural Information Processing Systems} {Advances
  in neural information processing systems}\ (\BVOL~30).
\PrintBackRefs{\CurrentBib}

\bibitem [\protect \citeauthoryear {%
Vazire%
}{%
Vazire%
}{%
{\protect \APACyear {2010}}%
}]{%
vazire2010knows}
\APACinsertmetastar {%
vazire2010knows}%
\begin{APACrefauthors}%
Vazire, S.%
\end{APACrefauthors}%
\unskip\
\newblock
\APACrefYearMonthDay{2010}{}{}.
\newblock
{\BBOQ}\APACrefatitle {Who knows what about a person? The self--other knowledge
  asymmetry (SOKA) model.} {Who knows what about a person? the self--other
  knowledge asymmetry (soka) model.}{\BBCQ}
\newblock
\APACjournalVolNumPages{Journal of personality and social
  psychology}{98}{2}{281}.
\newblock
\begin{APACrefDOI} \doi{10.1037/a0017908} \end{APACrefDOI}
\newblock

\newblock

\PrintBackRefs{\CurrentBib}

\bibitem [\protect \citeauthoryear {%
Ward%
\ \BBA {} Meade%
}{%
Ward%
\ \BBA {} Meade%
}{%
{\protect \APACyear {2023}}%
}]{%
ward2023careless}
\APACinsertmetastar {%
ward2023careless}%
\begin{APACrefauthors}%
Ward, M.K.%
\BCBT {}\ \BBA {} Meade, A.W.%
\end{APACrefauthors}%
\unskip\
\newblock
\APACrefYearMonthDay{2023}{}{}.
\newblock
{\BBOQ}\APACrefatitle {Dealing with Careless Responding in Survey Data:
  Prevention, Identification, and Recommended Best Practices} {Dealing with
  careless responding in survey data: Prevention, identification, and
  recommended best practices}.{\BBCQ}
\newblock
\APACjournalVolNumPages{Annual Review of Psychology}{74}{1}{577--596}.
\newblock
\begin{APACrefDOI} \doi{10.1146/annurev-psych-040422-045007} \end{APACrefDOI}
\newblock

\newblock

\PrintBackRefs{\CurrentBib}

\bibitem [\protect \citeauthoryear {%
Wright%
\ \protect \BOthers {.}}{%
Wright%
\ \protect \BOthers {.}}{%
{\protect \APACyear {2026}}%
}]{%
wright2026assessing}
\APACinsertmetastar {%
wright2026assessing}%
\begin{APACrefauthors}%
Wright, A.G.C.%
, Ringwald, W.R.%
, Vize, C.%
, Eichstaedt, J.C.%
, Angstadt, M.%
, Taxali, A.%
\BCBL {}\ \BBA {} Sripada, C.%
\end{APACrefauthors}%
\unskip\
\newblock
\APACrefYearMonthDay{2026}{}{}.
\newblock
{\BBOQ}\APACrefatitle {Assessing Personality Using Zero-Shot Generative {AI}
  Scoring of Brief Open-Ended Text} {Assessing personality using zero-shot
  generative {AI} scoring of brief open-ended text}.{\BBCQ}
\newblock
\APACjournalVolNumPages{Nature Human Behaviour}{}{}{}.
\newblock
\begin{APACrefDOI} \doi{10.1038/s41562-025-02389-x} \end{APACrefDOI}
\newblock

\newblock

\PrintBackRefs{\CurrentBib}

\bibitem [\protect \citeauthoryear {%
Xiao%
\ \protect \BOthers {.}}{%
Xiao%
\ \protect \BOthers {.}}{%
{\protect \APACyear {2024}}%
}]{%
bge_embedding}
\APACinsertmetastar {%
bge_embedding}%
\begin{APACrefauthors}%
Xiao, S.%
, Liu, Z.%
, Zhang, P.%
, Muennighoff, N.%
, Lian, D.%
\BCBL {}\ \BBA {} Nie, J\BHBI Y.%
\end{APACrefauthors}%
\unskip\
\newblock
\APACrefYearMonthDay{2024}{}{}.
\newblock
{\BBOQ}\APACrefatitle {{C-Pack: Packed Resources For General Chinese
  Embeddings}} {{C-Pack: Packed Resources For General Chinese
  Embeddings}}.{\BBCQ}
\newblock
 \APACrefbtitle {Proceedings of the 47th International ACM SIGIR Conference on
  Research and Development in Information Retrieval} {Proceedings of the 47th
  international acm sigir conference on research and development in information
  retrieval}\ (\BPGS\ 641--649).
\newblock
\begin{APACrefDOI} \doi{10.1145/3626772.3657878} \end{APACrefDOI}
\PrintBackRefs{\CurrentBib}

\bibitem [\protect \citeauthoryear {%
Xu%
\ \protect \BOthers {.}}{%
Xu%
\ \protect \BOthers {.}}{%
{\protect \APACyear {2025}}%
}]{%
xu2025qwen25omni}
\APACinsertmetastar {%
xu2025qwen25omni}%
\begin{APACrefauthors}%
Xu, J.%
, Guo, Z.%
, He, J.%
, Hu, H.%
, He, T.%
, Bai, S.%
, Chen, K.%
, Wang, J.%
, Fan, Y.%
, Dang, K.%
, Zhang, B.%
, Wang, X.%
, Chu, Y.%
\BCBL {}\ \BBA {} Lin, J.%
\end{APACrefauthors}%
\unskip\
\newblock
\APACrefYearMonthDay{2025}{}{}.
\newblock
{\BBOQ}\APACrefatitle {{Qwen2.5-Omni} Technical Report} {{Qwen2.5-Omni}
  technical report}.{\BBCQ}
\newblock
\APACjournalVolNumPages{arXiv preprint arXiv:2503.20215}{}{}{}.
\newblock
\begin{APACrefDOI} \doi{10.48550/arXiv.2503.20215} \end{APACrefDOI}
\newblock
\begin{APACrefURL} \url{https://arxiv.org/abs/2503.20215} \end{APACrefURL}
\newblock

\newblock

\PrintBackRefs{\CurrentBib}

\bibitem [\protect \citeauthoryear {%
Yang%
\ \BBA {} Li%
}{%
Yang%
\ \BBA {} Li%
}{%
{\protect \APACyear {2026}}%
}]{%
yang2026direct}
\APACinsertmetastar {%
yang2026direct}%
\begin{APACrefauthors}%
Yang, Q.%
\BCBT {}\ \BBA {} Li, J.%
\end{APACrefauthors}%
\unskip\
\newblock
\APACrefYearMonthDay{2026}{}{}.
\newblock
{\BBOQ}\APACrefatitle {From direct scoring to cue integration: big five
  prediction from spoken responses to a picture-based self-projection task}
  {From direct scoring to cue integration: big five prediction from spoken
  responses to a picture-based self-projection task}.{\BBCQ}
\newblock
\APACjournalVolNumPages{Frontiers in Psychology}{17}{}{1930314}.
\newblock
\begin{APACrefDOI} \doi{10.3389/fpsyg.2026.1930314} \end{APACrefDOI}
\newblock

\newblock

\PrintBackRefs{\CurrentBib}

\bibitem [\protect \citeauthoryear {%
B.~Zhang%
\ \protect \BOthers {.}}{%
B.~Zhang%
\ \protect \BOthers {.}}{%
{\protect \APACyear {2022}}%
}]{%
zhang2022bfi2china}
\APACinsertmetastar {%
zhang2022bfi2china}%
\begin{APACrefauthors}%
Zhang, B.%
, Li, Y.M.%
, Li, J.%
, Luo, J.%
, Ye, Y.%
, Yin, L.%
, Chen, Z.%
, Soto, C.J.%
\BCBL {}\ \BBA {} John, O.P.%
\end{APACrefauthors}%
\unskip\
\newblock
\APACrefYearMonthDay{2022}{}{}.
\newblock
{\BBOQ}\APACrefatitle {The {Big Five Inventory--2} in {China}: A Comprehensive
  Psychometric Evaluation in Four Diverse Samples} {The {Big Five Inventory--2}
  in {China}: A comprehensive psychometric evaluation in four diverse
  samples}.{\BBCQ}
\newblock
\APACjournalVolNumPages{Assessment}{29}{6}{1262--1284}.
\newblock
\begin{APACrefDOI} \doi{10.1177/10731911211008245} \end{APACrefDOI}
\newblock

\newblock

\PrintBackRefs{\CurrentBib}

\bibitem [\protect \citeauthoryear {%
C\BHBI L.~Zhang%
, Zhang%
, Wei%
\BCBL {}\ \BBA {} Wu%
}{%
C\BHBI L.~Zhang%
\ \protect \BOthers {.}}{%
{\protect \APACyear {2016}}%
}]{%
zhang2016deep}
\APACinsertmetastar {%
zhang2016deep}%
\begin{APACrefauthors}%
Zhang, C\BHBI L.%
, Zhang, H.%
, Wei, X\BHBI S.%
\BCBL {}\ \BBA {} Wu, J.%
\end{APACrefauthors}%
\unskip\
\newblock
\APACrefYearMonthDay{2016}{}{}.
\newblock
{\BBOQ}\APACrefatitle {Deep bimodal regression for apparent personality
  analysis} {Deep bimodal regression for apparent personality analysis}.{\BBCQ}
\newblock
 \APACrefbtitle {European conference on computer vision} {European conference
  on computer vision}\ (\BPGS\ 311--324).
\newblock
\begin{APACrefDOI} \doi{10.1007/978-3-319-49409-8_25} \end{APACrefDOI}
\PrintBackRefs{\CurrentBib}

\bibitem [\protect \citeauthoryear {%
T.~Zhang%
, Hu%
\BCBL {}\ \protect \BOthers {.}}{%
T.~Zhang%
, Hu%
\BCBL {}\ \protect \BOthers {.}}{%
{\protect \APACyear {2026}}%
}]{%
zhang2026personalityllm}
\APACinsertmetastar {%
zhang2026personalityllm}%
\begin{APACrefauthors}%
Zhang, T.%
, Hu, D.%
, Zhan, X\BHBI x.%
, Liang, S.%
, Zong, Y.%
, Li, Y.%
, Liu, C.%
\BCBL {}\ \BBA {} Zheng, W.%
\end{APACrefauthors}%
\unskip\
\newblock
\APACrefYearMonthDay{2026}{}{}.
\newblock
{\BBOQ}\APACrefatitle {{PersonalityLLM}: Fine-Tuning Large Language Models for
  Personality Assessment From Asynchronous Video Interviews} {{PersonalityLLM}:
  Fine-tuning large language models for personality assessment from
  asynchronous video interviews}.{\BBCQ}
\newblock
\APACjournalVolNumPages{IEEE Transactions on Affective
  Computing}{17}{3}{3640--3655}.
\newblock
\begin{APACrefDOI} \doi{10.1109/taffc.2026.3684073} \end{APACrefDOI}
\newblock

\newblock

\PrintBackRefs{\CurrentBib}

\bibitem [\protect \citeauthoryear {%
T.~Zhang%
\ \protect \BOthers {.}}{%
T.~Zhang%
\ \protect \BOthers {.}}{%
{\protect \APACyear {2024}}%
}]{%
zhang2024avi_taffc}
\APACinsertmetastar {%
zhang2024avi_taffc}%
\begin{APACrefauthors}%
Zhang, T.%
, Koutsoumpis, A.%
, Oostrom, J.K.%
, Holtrop, D.%
, Ghassemi, S.%
\BCBL {}\ \BBA {} de Vries, R.E.%
\end{APACrefauthors}%
\unskip\
\newblock
\APACrefYearMonthDay{2024}{}{}.
\newblock
{\BBOQ}\APACrefatitle {Can Large Language Models Assess Personality From
  Asynchronous Video Interviews? {A} Comprehensive Evaluation of Validity,
  Reliability, Fairness, and Rating Patterns} {Can large language models assess
  personality from asynchronous video interviews? {A} comprehensive evaluation
  of validity, reliability, fairness, and rating patterns}.{\BBCQ}
\newblock
\APACjournalVolNumPages{IEEE Transactions on Affective
  Computing}{15}{3}{1769--1785}.
\newblock
\begin{APACrefDOI} \doi{10.1109/TAFFC.2024.3374875} \end{APACrefDOI}
\newblock

\newblock

\PrintBackRefs{\CurrentBib}

\bibitem [\protect \citeauthoryear {%
T.~Zhang%
, Liang%
\BCBL {}\ \protect \BOthers {.}}{%
T.~Zhang%
, Liang%
\BCBL {}\ \protect \BOthers {.}}{%
{\protect \APACyear {2026}}%
}]{%
zhang2026mixture}
\APACinsertmetastar {%
zhang2026mixture}%
\begin{APACrefauthors}%
Zhang, T.%
, Liang, S.%
, Zheng, W.%
, Koutsoumpis, A.%
, Oostrom, J.K.%
\BCBL {}\ \BBA {} de Vries, R.E.%
\end{APACrefauthors}%
\unskip\
\newblock
\APACrefYearMonthDay{2026}{}{}.
\newblock
{\BBOQ}\APACrefatitle {Mixture-of-Expert Large Language Models for text-based
  Personality Assessment from Asynchronous Video Interviews} {Mixture-of-expert
  large language models for text-based personality assessment from asynchronous
  video interviews}.{\BBCQ}
\newblock
\APACjournalVolNumPages{IEEE Transactions on Affective Computing}{}{}{}.
\newblock
\begin{APACrefDOI} \doi{10.1109/taffc.2026.3667846} \end{APACrefDOI}
\newblock

\newblock

\PrintBackRefs{\CurrentBib}

\bibitem [\protect \citeauthoryear {%
T.~Zhang%
, Shang%
\BCBL {}\ \protect \BOthers {.}}{%
T.~Zhang%
, Shang%
\BCBL {}\ \protect \BOthers {.}}{%
{\protect \APACyear {2026}}%
}]{%
zhang2026avi}
\APACinsertmetastar {%
zhang2026avi}%
\begin{APACrefauthors}%
Zhang, T.%
, Shang, J.%
, Koutsoumpis, A.%
, Zong, Y.%
, de Vries, R.E.%
\BCBL {}\ \BBA {} Zheng, W.%
\end{APACrefauthors}%
\unskip\
\newblock
\APACrefYearMonthDay{2026}{}{}.
\newblock
{\BBOQ}\APACrefatitle {{AVI-Personality}: A Trait-Activated Multimodal Dataset
  for Personality and Competency Assessment in Asynchronous Video Interviews}
  {{AVI-Personality}: A trait-activated multimodal dataset for personality and
  competency assessment in asynchronous video interviews}.{\BBCQ}
\newblock
\APACjournalVolNumPages{arXiv preprint arXiv:2608.25316}{}{}{}.
\newblock
\begin{APACrefDOI} \doi{10.48550/arXiv.2608.25316} \end{APACrefDOI}
\newblock

\newblock

\PrintBackRefs{\CurrentBib}

\bibitem [\protect \citeauthoryear {%
Y.~Zhang%
\ \protect \BOthers {.}}{%
Y.~Zhang%
\ \protect \BOthers {.}}{%
{\protect \APACyear {2025}}%
}]{%
zhang2025qwen3}
\APACinsertmetastar {%
zhang2025qwen3}%
\begin{APACrefauthors}%
Zhang, Y.%
, Li, M.%
, Long, D.%
, Zhang, X.%
, Lin, H.%
, Yang, B.%
, Xie, P.%
, Yang, A.%
, Liu, D.%
, Lin, J.%
\BCBL {}\ \BOthersPeriod {.}\end{APACrefauthors}%
\unskip\
\newblock
\APACrefYearMonthDay{2025}{}{}.
\newblock
{\BBOQ}\APACrefatitle {{Qwen3} embedding: Advancing text embedding and
  reranking through foundation models} {{Qwen3} embedding: Advancing text
  embedding and reranking through foundation models}.{\BBCQ}
\newblock
\APACjournalVolNumPages{arXiv preprint arXiv:2506.05176}{}{}{}.
\newblock
\begin{APACrefDOI} \doi{10.48550/arXiv.2506.05176} \end{APACrefDOI}
\newblock

\newblock

\PrintBackRefs{\CurrentBib}

\end{thebibliography}
\end{document}